\pdfoutput=1
\documentclass[11pt]{article}
\usepackage[margin=1in]{geometry}
\usepackage[T1]{fontenc}
\usepackage{lmodern}
\usepackage{microtype}
\usepackage{amsmath,amssymb,amsthm}
\usepackage{graphicx}
\usepackage{booktabs}
\usepackage{placeins}
\usepackage{enumitem}
\usepackage{xcolor}
\usepackage[authoryear,round]{natbib}
\usepackage[algo2e,ruled]{algorithm2e}
\usepackage[noend]{algorithmic}
\renewcommand{\algorithmicdo}{}
\usepackage[colorlinks=true,citecolor=blue!55!black,linkcolor=blue!55!black,urlcolor=blue!55!black]{hyperref}

\allowdisplaybreaks[1]

\theoremstyle{plain}
\newtheorem{theorem}{Theorem}
\newtheorem{lemma}{Lemma}
\newtheorem{proposition}{Proposition}
\newtheorem{corollary}{Corollary}

\theoremstyle{definition}
\newtheorem{definition}{Definition}

\theoremstyle{remark}

\makeatletter
\providecommand{\theHALC@line}{}
\renewcommand{\theHALC@line}{\thealgocf.\arabic{ALC@line}}
\providecommand{\theHALC@rem}{}
\renewcommand{\theHALC@rem}{\thealgocf.\arabic{ALC@line}.\arabic{ALC@rem}}
\makeatother

\newcommand{\cA}{\ensuremath{\mathcal{A}}}
\newcommand{\cD}{\ensuremath{\mathcal{D}}}
\newcommand{\cE}{\ensuremath{\mathcal{E}}}
\newcommand{\cF}{\ensuremath{\mathcal{F}}}
\newcommand{\cI}{\ensuremath{\mathcal{I}}}
\newcommand{\cS}{\ensuremath{\mathcal{S}}}
\newcommand{\cU}{\ensuremath{\mathcal{U}}}
\newcommand{\cX}{\ensuremath{\mathcal{X}}}

\renewcommand{\P}{\ensuremath{\mathbb{P}}}
\DeclareMathOperator{\E}{\mathbb{E}}
\newcommand{\I}{\ensuremath{\mathbb{I}}}

\DeclareMathOperator*{\argmin}{arg\,min}
\newcommand{\inner}[2]{\ensuremath{\left\langle #1, #2 \right\rangle}}
\newcommand{\order}{\mathcal{O}}
\newcommand{\torder}{\widetilde{\mathcal{O}}}
\newcommand{\coloneqq}{\mathrel{\vcenter{\baselineskip0.5ex \lineskiplimit0pt \hbox{.}\hbox{.}}}=}
\newcommand{\eqqcolon}{=\mathrel{\vcenter{\baselineskip0.5ex \lineskiplimit0pt \hbox{.}\hbox{.}}}}

\newcommand{\cDx}{\ensuremath{\mathcal{D}_{\mathcal{X}}}}
\newcommand{\lbar}{\ensuremath{\bar{\ell}}}
\newcommand{\Ocsc}{\ensuremath{\mathcal{O}_{\mathrm{CSC}}}}
\newcommand{\Reg}{\ensuremath{\mathrm{Reg}}}
\newcommand{\Calls}{\ensuremath{\mathrm{Calls}}}
\newcommand{\Ber}{\ensuremath{\mathrm{Ber}}}
\newcommand{\Unif}{\ensuremath{\mathrm{Unif}}}
\newcommand{\Bin}{\ensuremath{\mathrm{Binomial}}}
\newcommand{\pplay}{\ensuremath{p_{\mathrm{play}}}}
\newcommand{\Psireg}{\ensuremath{\Psi_{\lbar}}}
\newcommand{\Psilog}{\ensuremath{\Psi_{\mathrm{log}}}}
\newcommand{\tZ}{\ensuremath{\tilde{Z}}}
\newcommand{\hG}{\ensuremath{\widehat{G}}}
\newcommand{\qhyp}{\ensuremath{q_{\mathrm{hyp}}}}
\newcommand{\fhyp}{\ensuremath{f_{\mathrm{hyp}}}}
\newcommand{\hfhyp}{\ensuremath{\hat{f}_{\mathrm{hyp}}}}

\renewcommand\algorithmicrequire{\textbf{Input:}}
\renewcommand\algorithmicensure{\textbf{Output:}}

\makeatletter
\newenvironment{algorithm}[1][htbp]{%
  \begin{algocf}[#1]%
  \hrule height 0.8pt depth 0pt\kern 3pt%
  \renewcommand\@makecaption[2]{%
    \hskip\AlCapHSkip
    \parbox[t]{\dimexpr\linewidth-\AlCapHSkip}{\algocf@captiontext{##1}{##2}}%
    \vskip 3pt\hrule height 0.5pt depth 0pt\kern 4pt%
  }%
}{%
  \kern 3pt\hrule height 0.8pt depth 0pt\kern 2pt%
  \end{algocf}%
}
\makeatother

\title{\textbf{Oracle-Efficient First-Order Regret Bounds for General Agnostic Contextual Bandits}}
\author{%
  Teodor V.\ Marinov \\
  Google Research \\
  \texttt{tvmarinov@google.com}%
}
\date{}

\begin{document}
\maketitle
\addtocontents{toc}{\protect\setcounter{tocdepth}{-1}}

\begin{abstract}
We resolve the COLT 2017 open problem of \citet{agarwal2017open} on oracle-efficient first-order regret bounds for i.i.d.\ agnostic contextual bandits with $K \ge 2$ actions and a finite policy class $\Pi$. Without knowing the horizon $T$ or the optimal policy's cumulative expected loss $L^*$, our algorithm achieves expected regret $\order((\ln(KT))^{3/2}\sqrt{K(\ln|\Pi| + \ln T)\, L^*} + K(\ln|\Pi| + \ln(KT))(\ln(KT))^2)$ using a sublinear expected number of purely nonnegative weighted calls to an offline cost-sensitive classification oracle $\Ocsc$. First, we prove an unconditional lower bound showing that every \emph{proper} contextual bandit algorithm, even with unlimited computation, suffers $\Omega(\min\{|\Pi|, \sqrt{T}\})$ regret when $L^* = 0$, establishing that an improper post-context playing rule downweighting small-probability actions is strictly necessary and ruling out standard inverse-propensity weighting for the expected loss. To overcome this obstruction, we minimize a convex potential defined directly in terms of the unobserved conditional expected losses. Pairing this loss-weighted potential with a smooth improper playing rule cancels unobservable losses in its gradient, yielding a bounded, nonnegative importance-weighted gradient estimator that we optimize via online Frank--Wolfe.
\end{abstract}

\section{Introduction}
\label{sec:introduction}

In contextual bandits with a finite policy class $\Pi$, a learner interacts over $T$ rounds: in each round $t \in \{1, \dots, T\}$, the learner observes a context $x_t$, selects one of $K \ge 2$ actions $a_t \in [K]$, and observes only the loss $\ell_t(a_t) \in [0, 1]$ of the chosen action. Standard worst-case algorithms such as \textsc{Exp4} \citep{auer2002nonstochastic} and oracle-efficient reductions \citep{agarwal2014taming} achieve $\torder(\sqrt{K T \ln|\Pi|})$ regret against the best policy $\pi^* \in \Pi$ in hindsight, where $\torder(\cdot)$ suppresses polylogarithmic factors in problem parameters while all formal results keep logarithmic factors explicit. When the best policy incurs small cumulative expected loss $L^* \ll T$, one instead seeks a \emph{first-order} regret bound of the form
\[
\E[\Reg_T] \;=\; \torder\!\Big(\sqrt{K L^* \ln|\Pi|} + K \ln|\Pi|\Big).
\]
At COLT 2017, \citet{agarwal2017open} posed two fundamental open questions for i.i.d.\ agnostic contextual bandits: first, whether first-order regret bounds of order $\torder(\sqrt{K L^* \ln|\Pi|} + K\ln|\Pi|)$ are achievable at all, and second, whether they can be achieved by a computationally efficient algorithm interacting with $\Pi$ only through an offline cost-sensitive classification oracle $\Ocsc$. \citet{allenzhu2018make} resolved the first question affirmatively via a computationally inefficient exponential-weights algorithm over all of $\Pi$, leaving the oracle-efficient question open.

In this paper, we resolve the oracle-efficient question unconditionally for all $K \ge 2$ and arbitrary agnostic loss distributions using only \emph{purely nonnegative weighted} calls to $\Ocsc$.

\subsection{Problem Formulation}
\label{subsec:setup}

Let $\cX$ be an arbitrary, possibly continuous, measurable context space, $[K] \coloneqq \{1, \dots, K\}$ the action set with $K \ge 2$, and $\Pi \subseteq [K]^{\cX}$ a nonempty finite class of measurable policies satisfying $\ln|\Pi| \le d$ for a known parameter $d \ge 0$. The environment is specified by an unknown joint distribution $\cD$ over $\cX \times \{0, 1\}^K$, whose marginal over contexts we denote by $\cDx$. At each round $t = 1, \dots, T$:
\begin{enumerate}[leftmargin=*,nosep]
  \item A context--loss pair $(x_t, \ell_t) \in \cX \times \{0, 1\}^K$ is drawn i.i.d.\ from $\cD$, and the context $x_t$ is revealed to the learner.
  \item The learner selects an action $a_t \in [K]$ and observes only the binary loss $\ell_t(a_t) \in \{0, 1\}$. We refer to a round $t$ on which $\ell_t(a_t) = 1$ as a \emph{mistake}.
\end{enumerate}
For a generic draw $(x', \ell) \sim \cD$, define the conditional expected loss of action $a \in [K]$ given context $x \in \cX$ by
\[
\lbar(x, a) \;\coloneqq\; \E_{(x', \ell) \sim \cD}\big[\ell(a) \mid x' = x\big] \;\in\; [0, 1] \qquad \text{for } a \in [K].
\]

Let $\Delta_K \coloneqq \{q \in [0, 1]^K : \sum_{a=1}^K q(a) = 1\}$ denote the $K$-simplex, where $q(a)$ denotes the probability assigned to action $a \in [K]$. For a deterministic policy $\pi \in \Pi$ and a randomized playing rule $q : \cX \to \Delta_K$ mapping each context $x$ to an action distribution $q(\cdot \mid x) \in \Delta_K$, write their expected per-round losses as
\[
L(\pi) \;\coloneqq\; \E_{x \sim \cDx}\big[\lbar(x, \pi(x))\big],
\qquad
L(q) \;\coloneqq\; \E_{x \sim \cDx}\!\left[\sum_{a=1}^K \lbar(x, a)\,q(a \mid x)\right].
\]
When unambiguous, we abbreviate $\E_{x \sim \cDx}[\cdot]$ as $\E_x[\cdot]$. Fix an optimal benchmark policy $\pi^* \in \argmin_{\pi \in \Pi} L(\pi)$ with cumulative expected loss
\[
L^* \;\coloneqq\; T \cdot L(\pi^*) \;\in\; [0, T].
\]
We work in the \emph{fully general agnostic setting}: no assumption relates $\lbar(x, a)$ across actions or contexts. Contexts where $\pi^*$ selects a strictly suboptimal action, contexts where all actions have equal positive loss, and zero-loss contexts where $\lbar(x, a) = 0$ for all $a \in [K]$ may all occur with arbitrary probability. The learner knows $K$ and $d$, but knows neither $L^*$ nor $T$.

Let $\cF_{t-1}$ denote the $\sigma$-algebra generated by the past history $(x_s, a_s, \ell_s(a_s))_{s=1}^{t-1}$ together with the learner's internal randomness prior to round $t$, so that $(x_t, \ell_t)$ is independent of $\cF_{t-1}$. For any $(\cF_t)$-stopping time $\tau \in \{0, 1, \dots, T\}$, meaning $\{\tau \le t\} \in \cF_t$ so that the active-round indicator $\I\{t \le \tau\}$ is $\cF_{t-1}$-measurable, define the learner's cumulative realized loss, the benchmark's cumulative realized loss, and the excess regret:
\begin{align*}
\hat{L}_\tau &\coloneqq \sum_{t=1}^{\tau} \ell_t(a_t),
\qquad
\hat{L}^*_\tau \coloneqq \sum_{t=1}^{\tau} \ell_t\big(\pi^*(x_t)\big), \\
\Reg_\tau &\coloneqq \hat{L}_\tau - \hat{L}^*_\tau \;=\; \sum_{t=1}^{\tau} \Big(\ell_t(a_t) - \ell_t\big(\pi^*(x_t)\big)\Big).
\end{align*}

\emph{Remark on $[0, 1]$-valued losses:} If the environment instead draws losses $\tilde{\ell}_t \in [0, 1]^K$, the learner can binarize each observed loss $\tilde{\ell}_t(a_t)$ via an independent draw $\ell_t(a_t) \sim \Ber(\tilde{\ell}_t(a_t))$ and feed only these binarized losses into the algorithm. This couples the interaction identically with an i.i.d.\ binary environment drawing $\ell_t(a) \sim \Ber(\tilde{\ell}_t(a))$ independently across actions $a \in [K]$, leaving $\lbar(x, a)$, $L^*$, and expected regret $\E[\Reg_\tau]$ at every $(\cF_t)$-stopping time $\tau$ unchanged.

Let $\Delta(\Pi)$ denote the simplex of probability distributions over $\Pi$. For any policy distribution $p \in \Delta(\Pi)$, define its per-context action marginal vector $q_p(\cdot \mid x) \in \Delta_K$ and its expected per-round loss $L(p)$ by
\[
q_p(a \mid x) \;\coloneqq\; \P_{\pi \sim p}\big(\pi(x) = a\big) \quad \text{for } a \in [K],
\qquad
L(p) \;\coloneqq\; \E_{x \sim \cDx}\!\left[\sum_{a=1}^K \lbar(x, a)\,q_p(a \mid x)\right].
\]
For a policy $\pi \in \Pi$, write $e_\pi \in \Delta(\Pi)$ for the point mass on $\pi$, and for any real number $u$, write $(u)_+ = [u]_+ \coloneqq \max(u, 0)$ for its positive part.

\paragraph{Nonnegative Cost-Sensitive Classification Oracle $\Ocsc$.}
Given a finite dataset $\{(x_i, a_i, w_i)\}_{i=1}^n$ with \emph{nonnegative} weights $w_i \ge 0$, one call to $\Ocsc$ returns a policy
\[
\hat{\pi} \;\in\; \argmin_{\pi \in \Pi} \sum_{i=1}^n w_i\,\I\{\pi(x_i) = a_i\},
\]
under arbitrary adapted per-call tie-breaking, independent of future draws $(x_s, \ell_s)$. Minimizing $\sum_i w_i \I\{\pi(x_i) = a_i\}$ is equivalent to standard cost-sensitive classification where context $x_i$ has cost $w_i$ on action $a_i$ and cost $0$ on all other actions. For any $(\cF_t)$-stopping time $\tau \in \{0, 1, \dots, T\}$, let $\Calls_\tau$ denote the cumulative number of calls made to $\Ocsc$ up to round $\tau$.

\subsection{Overview of Results and Organization}
\label{subsec:overview}

Our approach departs from worst-case oracle-efficient reductions \citep{agarwal2014taming} in one central way. As shown in Section~\ref{sec:proper_lower_bound}, first-order regret rules out playing policy mixtures directly with a uniform exploration floor: the learner must instead use an improper playing rule $\pplay(p)$ that downweights actions with small mixture probability $q_p(a \mid x)$, which prevents bounded-weight inverse-propensity weighting, abbreviated IPW, for the expected loss gradient $\nabla L(p)$. We bypass this by minimizing a convex loss-weighted potential $\Phi(p) = L(p) + \Psireg(p)$ over $\Delta(\Pi)$, where the regularizer $\Psireg(p)$ cancels unobservable small-probability losses identically in $\nabla\Phi(p)$ so that $\nabla\Phi(p)$ admits a bounded nonnegative IPW estimator from plays of $\pplay(p)$. Because $\Phi(p)$ depends on the unknown conditional loss $\lbar$, we optimize it online via small-step Frank--Wolfe paired with an incremental playing rule that updates the gradient estimator in rounds proportional to the step size.

The paper develops this framework in four self-contained parts:
\begin{enumerate}[leftmargin=*,nosep]
  \item \textbf{Impossibility for Proper Algorithms in Section~\ref{sec:proper_lower_bound}:} Theorem~\ref{thm:proper_lower_bound} proves that every \emph{proper} contextual bandit algorithm, namely one that commits before seeing $x_t$ to a policy mixture $p_t \in \Delta(\Pi)$ and plays $a_t \sim q_{p_t}(\cdot \mid x_t)$, suffers $\Omega(\min\{|\Pi|, \sqrt{T}\})$ expected regret even when $L^* = 0$ and computation is unlimited.
  \item \textbf{Loss-Weighted Potential, Incremental Martingale Updates, and Warm-Up in Section~\ref{sec:warmup}:} We introduce the unified potential $\Phi = L + \Psireg$ and incremental playing rule, then instantiate them with a logistic link function in Algorithm~\ref{alg:warmup}. For every $(\cF_t)$-stopping time $\tau \in \{0, \dots, T\}$, Proposition~\ref{prop:warmup} guarantees $\E[\Reg_\tau] \le 2\,\E[\hat{L}^*_\tau] + \order(K(d + \ln(KT))(\ln(KT))^2)$ using $\order(K(\ln(KT))^2)$ deterministic nonnegative calls to $\Ocsc$, giving $\order(K(d + \ln(KT))(\ln(KT))^2)$ regret when $L^* = 0$.
  \item \textbf{General Agnostic Bandits for Known $T$ and Fixed $\gamma$ in Section~\ref{sec:general_agnostic}:} Multiplying the logistic link by $z \mapsto \frac{z}{z + 3\gamma}$ for a fixed threshold $\gamma \in (0, \frac{1}{50 K}]$, adding a single constant-weight nonnegative variance penalty and an improper hyperbolic-damped halting rule, and updating the gradient and variance estimators incrementally yields Theorem~\ref{thm:fixed_gamma}: for every $(\cF_t)$-stopping time $\tau \in \{0, \dots, T\}$, Algorithm~\ref{alg:main_fixed_gamma} achieves $\E[\Reg_\tau] \le 4\,K\gamma\,\E[\hat{L}^*_\tau] + \order((\ln(2 K T / \gamma))^{3}(d + \ln T)/\gamma)$ using $\order((\ln(2 K T / \gamma))^4 + (\ln(2 K T / \gamma))^2 / \gamma)$ expected nonnegative calls to $\Ocsc$. Combining Proposition~\ref{prop:warmup} and Theorem~\ref{thm:fixed_gamma} immediately solves the known-$(L^*, T)$ problem in Corollary~\ref{cor:known_params}.
  \item \textbf{Adapting to Unknown $L^*$ and Unknown $T$ in Section~\ref{sec:unknown_params}:} Wrapping Algorithms~\ref{alg:warmup} and~\ref{alg:main_fixed_gamma} inside a two-regime doubly-exponential epoch schedule, Algorithm~\ref{alg:schedule}, removes all knowledge of $L^*$ and $T$. Across all $K \ge 2$, $L^* \in [0, T]$, and $T \ge 3$, Corollary~\ref{cor:main_unconditional} proves
  \[
  \E\big[\Reg_T\big] \;=\; \order\!\left((\ln(K T))^{3/2}\sqrt{K(d + \ln T)\, L^*} \;+\; K\big(d + \ln(K T)\big)\big(\ln(K T)\big)^2\right),
  \]
  using only
  \begin{align*}
  \E\big[\Calls_T\big] \;=\; \order\!\Bigg(&\left(\frac{(\ln(K T))^{5/2}}{\sqrt{K}} + \sqrt{K}\,(\ln(K T))^{1/2}\right)\sqrt{\frac{L^*}{d + \ln T}} \\
  &+\; K\big(\ln(K T)\big)^2 + \big(\ln(K T)\big)^3\Bigg)
  \end{align*}
  expected nonnegative weighted calls to $\Ocsc$.
\end{enumerate}
Section~\ref{sec:conclusions} concludes, and Appendices~\ref{app:proper_lower_bound}--\ref{app:epoch_schedule} contain the complete proofs of all remaining results.

\subsection{Related Work}
\label{subsec:related_work}

\paragraph{First-order and oracle-efficient contextual bandits.}
In the agnostic $\Ocsc$-oracle model, \citet{dudik2011efficient} and \citet{agarwal2014taming} achieved worst-case $\torder(\sqrt{K T \ln|\Pi|})$ regret via offline coordinate descent regularized by a loss-independent log-barrier. At COLT 2017, \citet{agarwal2017open} asked whether first-order regret $\torder(\sqrt{K L^* \ln|\Pi|} + K\ln|\Pi|)$ is achievable statistically and oracle-efficiently. \citet{allenzhu2018make} resolved the statistical question via \textsc{myga}, which runs exponential weights over all of $\Pi$ on a hard-thresholded loss $\lbar(x, a)\I\{q_p(a \mid x) \ge \gamma\}$, the nonsmooth limit of the smooth link function $\phi$ introduced in Section~\ref{sec:warmup}, rather than optimizing a convex regularized objective over $\Delta(\Pi)$. Under additional realizability or parametric structure, \citet{foster2021efficient} obtained efficient first-order regret via reduction to online log-loss regression and triangular discrimination, using a regression oracle rather than an agnostic policy class $\Pi$ with $\Ocsc$, and \citet{olkhovskaya2023first} obtained first- and second-order bounds for adversarial linear contextual bandits. Our algorithm closes the remaining general agnostic $\Ocsc$-oracle question for all $K \ge 2$.

\paragraph{Loss-dependent potentials, adaptive barriers, and matching losses.}
Data-dependent potentials and barriers are well established in full-information learning, including \textsc{NormalHedge} \citep{chaudhuri2009parameter}, \textsc{AdaNormalHedge} \citep{luo2015achieving}, and \textsc{Squint} \citep{koolen2015second}, and in adversarial multi-armed bandits via log-barrier mirror descent \citep{foster2016learning, agarwal2017corralling} with observed-loss-adaptive learning rates \citep{wei2018more, lee2020bias}. Those barriers are built from known past observations so their updates and Bregman divergences can be evaluated offline, and they remain unclipped as probabilities approach $0$, which \citet{wei2020taking} noted yields polynomial dependence on $|\Pi|$ over a policy class. Our regularizer $\Psireg(p)$ is instead weighted by the unknown conditional loss $\lbar(x, a)$ and linearly clipped below $\gamma$, echoing classical matching losses \citep{helmbold1999relative, kivinen2001relative} and non-IPW potential techniques in bandits \citep{zimmert2024productive}.

\section{Lower Bound Against All Proper Algorithms}
\label{sec:proper_lower_bound}

Before designing an improper playing rule, we show that improperness is strictly necessary for first-order regret bounds in contextual bandits, even when $L^* = 0$, $K = 2$, and the learner has unlimited computation and full knowledge of $\Pi$ and $\cDx$.

\begin{definition}[Proper Contextual Bandit Algorithm]
\label{def:proper}
A contextual bandit algorithm is \emph{proper} if on every round $t \in \{1, \dots, T\}$, prior to observing the context $x_t$, it selects a distribution $p_t \in \Delta(\Pi)$ over policies as a possibly randomized function of the past history $\cF_{t-1}$, consisting of $(x_s, a_s, \ell_s(a_s))_{s=1}^{t-1}$ and the learner's internal randomness, samples $\pi_t \sim p_t$, observes $x_t$, and plays $a_t = \pi_t(x_t)$, which is equivalent to drawing $a_t \sim q_{p_t}(\cdot \mid x_t)$.
\end{definition}

Pre-context selection of $p_t \in \Delta(\Pi)$ is the standard notion of properness in contextual bandits, satisfied for example by \textsc{Exp4} \citep{auer2002nonstochastic} and any method that samples directly from a policy mixture before observing $x_t$. If $\pi_t \in \Pi$ could instead be chosen after observing $x_t$, then any class $\Pi$ containing at least one policy for each action on every context could simulate an arbitrary improper mapping $\cX \to [K]$.

\begin{theorem}[Proper Lower Bound at $L^* = 0$]
\label{thm:proper_lower_bound}
For every horizon $T \ge 4$ and every policy class size $N \ge 2$, there exist a context space $\cX$, a context distribution $\cDx$, a policy class $\Pi \subseteq \{1, 2\}^{\cX}$ with $K = 2$ actions and $|\Pi| = N$, and a family of deterministic $\{0, 1\}$-loss environments with $L^* = 0$ such that every proper contextual bandit algorithm suffers expected regret
\[
\sup_{\cI \,:\, L^* = 0} \E_{\cI}\big[\Reg_T\big]
\;\ge\;
\min\!\left\{\frac{|\Pi|}{16},\; \frac{\sqrt{T}}{5}\right\}
\;=\;
\Omega\!\Big(\min\big\{|\Pi|,\; \sqrt{T}\big\}\Big).
\]
In particular, when $|\Pi| = \lceil 2\sqrt{T}\rceil$, so that $\ln|\Pi| = \Theta(\ln T)$, every proper algorithm incurs $\Omega(\sqrt{T})$ regret even when $L^* = 0$.
\end{theorem}

The proof of Theorem~\ref{thm:proper_lower_bound} is deferred to Appendix~\ref{app:proper_lower_bound}.

\paragraph{Structural takeaway.}
In the Case-1 construction of Appendix~\ref{app:proper_lower_bound}, $\cX = [M]$ with $M = \lceil 2\sqrt{T}\rceil$, $\cDx = \Unif([M])$, $\Pi = \{\pi_1, \dots, \pi_M\}$ with $\pi_j(x) = 1 + \I\{x = j\}$, and the deterministic losses under instance $j^* \in [M]$ are $\ell_{j^*}(x, 1) = 0$ and $\ell_{j^*}(x, 2) = \I\{x \neq j^*\}$. Under the uniform mixture $p = \Unif(\Pi)$, every context $x \in [M]$ has marginals $q_p(1 \mid x) = 1 - \frac{1}{M}$ and $q_p(2 \mid x) = \frac{1}{M}$. Playing improperly by dropping action $2$ whenever its marginal is $1/M$ plays action $1$ and incurs $0$ regret immediately, whereas a proper learner suffers $\Omega(\sqrt{T})$ mistakes. Because avoiding small-probability actions simultaneously precludes bounded-variance IPW estimates of $L(\pi)$ on those actions, Section~\ref{sec:warmup} replaces the linear loss $L(p)$ with a convex loss-weighted potential $\Phi(p)$ whose gradient remains estimable under improper play.

\section{Loss-Weighted Potential, Incremental Martingale Updates, and Warm-Up at \texorpdfstring{$L^* = 0$}{L* = 0}}
\label{sec:warmup}

In this section we develop the two core tools reused throughout the paper: a loss-weighted potential $\Phi(p)$ paired with an improper playing rule $\pplay(p)$ in Section~\ref{subsec:warmup_motivation}, and small-step Frank--Wolfe updates with incremental gradient estimation in Section~\ref{subsec:inc_updates}. Section~\ref{subsec:warmup_alg} then instantiates both tools for $L^* = 0$ and small $L^*$ to obtain Algorithm~\ref{alg:warmup} and Proposition~\ref{prop:warmup}, proved in Appendix~\ref{app:warmup_proof}.

\subsection{Improper Play, Estimable Losses, and the Loss-Weighted Potential}
\label{subsec:warmup_motivation}

\paragraph{1. Improper playing rule.}
Section~\ref{sec:proper_lower_bound} shows that achieving first-order regret requires downweighting actions whose policy-mixture probability is small. Fix a threshold $\gamma \in (0, \frac{1}{2 K}]$ and a smooth increasing link function $\phi : [0, 1] \to [0, 1)$ with $\phi(z) > 0$ for $z > 0$ and $\phi'(z) > 0$ on $[0, 1]$ that is exponentially small on $\{z < \gamma\}$ and close to $1$ on $\{z \ge 2\gamma\}$. In Section~\ref{subsec:warmup_alg} we choose $\phi$ to be a logistic sigmoid at a fixed threshold $\gamma = \Theta(1/K)$; in Section~\ref{sec:general_agnostic} we multiply this sigmoid by $\frac{z}{z + 3\gamma}$ for general small $\gamma$.

For any policy distribution $p \in \Delta(\Pi)$ with action marginal $q_p(a \mid x) = \P_{\pi \sim p}(\pi(x) = a)$ from Section~\ref{subsec:setup}, define the unnormalized action weight $\zeta : [0, 1] \to [0, 1)$, the normalizing denominator $D(q)$ for $q \in \Delta_K$, and the improper playing rule $\pplay(p) : \cX \to \Delta_K$ by
\begin{align}
\zeta(z) &\;\coloneqq\; \max(z, \gamma)\,\phi(z),
\label{eq:sp_link} \\
D(q) &\;\coloneqq\; \sum_{a=1}^K \zeta\big(q(a)\big),
\qquad
\pplay(p)(a \mid x) \;\coloneqq\; \frac{\zeta\big(q_p(a \mid x)\big)}{D\big(q_p(\cdot \mid x)\big)}.
\label{eq:sp_play}
\end{align}
When $p$ is clear from context we abbreviate $\pplay(p)(a \mid x)$ as $\pplay(a \mid x)$. On actions with $q_p(a \mid x) \ge 2\gamma$, we have $\phi(q_p(a \mid x)) \approx 1$ so $\pplay(p)$ closely tracks $q_p$. On actions with $q_p(a \mid x) < \gamma$, the factor $\phi$ downweights the action exponentially, while the floor $\gamma$ inside $\max(z, \gamma)$ keeps the ratio $\phi(z)/\zeta(z) = 1/\max(z, \gamma)$ bounded by $1/\gamma$ for all $z > 0$. Denote the per-round mistake probability and per-round excess regret of $\pplay(p)$ by
\[
\tZ(p) \;\coloneqq\; L\big(\pplay(p)\big),
\qquad
\Reg(p) \;\coloneqq\; L\big(\pplay(p)\big) - L(\pi^*),
\]
and write $\Reg(q) \coloneqq L(q) - L(\pi^*)$ for any playing rule $q : \cX \to \Delta_K$.

\paragraph{2. What can be estimated from $\pplay(p)$, and how it tracks regret.}
Recall from Section~\ref{subsec:setup} that $\lbar(x, a) \in [0, 1]$ denotes the conditional expected loss of action $a$ given context $x$, and $L(\pi) = \E_{x \sim \cDx}[\lbar(x, \pi(x))]$. Because $\pplay(p)(a \mid x)$ is exponentially small whenever $q_p(a \mid x) < \gamma$, we cannot estimate $L(\pi)$ with bounded inverse-propensity weights from plays of $\pplay(p)$.

Instead, weighting each action's loss by $\phi(q_p(a \mid x))$ cancels the exponentially small $\phi$ factor in \eqref{eq:sp_play} identically. For a fixed reference mixture $p \in \Delta(\Pi)$, define the $\phi$-weighted expected loss of a policy $\pi \in \Pi$, and its linear extension to any mixture $p' \in \Delta(\Pi)$, by
\begin{equation}
\label{eq:sp_g_def}
G(p; \pi) \;\coloneqq\; \E_{x \sim \cDx}\!\Big[\lbar\big(x, \pi(x)\big)\,\phi\big(q_p(\pi(x) \mid x)\big)\Big],
\qquad
G(p; p') \;\coloneqq\; \sum_{\pi \in \Pi} p'(\pi)\,G(p; \pi).
\end{equation}
This single functional has two decisive properties:
\begin{enumerate}[leftmargin=*,nosep]
  \item \emph{Tracking played loss and certifying excess regret:}
  Suppose the normalizing denominator satisfies $D_{\min} \le D(q) \le D_{\max}$ for all $q \in \Delta_K$. Comparing $\zeta(z) = \max(z, \gamma)\phi(z) = D(q)\,\pplay(a \mid x)$ pointwise against $z\phi(z)$ gives $z\phi(z) \le \zeta(z) \le D_{\max}\,\pplay(a \mid x)$ and
  \[
  D_{\min}\,\pplay(a \mid x) \;\le\; \zeta(z) \;=\; z\phi(z) + (\gamma - z)_+\phi(z) \;\le\; z\phi(z) + \gamma\phi(\gamma).
  \]
  Multiplying by $\lbar(x, a) \in [0, 1]$, summing over $a \in [K]$, and taking $\E_{x \sim \cDx}[\cdot]$ shows that $G(p; p)$ tracks the played loss $L(\pplay(p))$ globally:
  \begin{equation}
  \label{eq:play_vs_grad_rel}
  D_{\min}\,L\big(\pplay(p)\big) - K\gamma\phi(\gamma)
  \;\le\;
  G(p; p)
  \;\le\;
  D_{\max}\,L\big(\pplay(p)\big).
  \end{equation}
  Meanwhile, since $\phi(z) \in [0, 1)$, we have $G(p; \pi^*) \le L(\pi^*)$. Subtracting this from the lower bound in \eqref{eq:play_vs_grad_rel} directly relates $G(p; p) - G(p; \pi^*)$ to the excess regret $\Reg(p) = L(\pplay(p)) - L(\pi^*)$:
  \begin{equation}
  \label{eq:fw_regret_cert}
  \begin{aligned}
  G(p; p) - G(p; \pi^*)
  &\;\ge\; D_{\min}\,L\big(\pplay(p)\big) - L(\pi^*) - K\gamma\phi(\gamma) \\
  &\;=\; D_{\min}\,\Reg(p) - (1 - D_{\min})\,L(\pi^*) - K\gamma\phi(\gamma).
  \end{aligned}
  \end{equation}
  Consequently, if a mixture $p \in \Delta(\Pi)$ satisfies $G(p; p) - G(p; \pi) \le \epsilon$ for every $\pi \in \Pi$, then instantiating \eqref{eq:fw_regret_cert} at $\pi^*$ certifies $\Reg(p) \le \frac{1 - D_{\min}}{D_{\min}} L(\pi^*) + \frac{\epsilon + K\gamma\phi(\gamma)}{D_{\min}}$, allowing the learner to stop updating and play $\pplay(p)$ forever.

  \item \emph{Unbiased bounded-weight IPW estimation of $G(p; \cdot) / \tZ(p)$:}
  Defining the bounded nonnegative importance weight at $p$ by
  \begin{equation}
  \label{eq:sp_weight}
  W_G(a \mid x) \;\coloneqq\; \frac{D\big(q_p(\cdot \mid x)\big)}{\max\big(q_p(a \mid x),\, \gamma\big)} \;\le\; \frac{D_{\max}}{\gamma}
  \end{equation}
  yields the exact cancellation identity $W_G(a \mid x)\,\pplay(p)(a \mid x) = \phi(q_p(a \mid x))$ for every $(x, a) \in \cX \times [K]$, including when $q_p(a \mid x) = 0$ and $\phi(0) = 0$. Whenever the mistake probability $\tZ(p) = L(\pplay(p))$ is positive, holding $p$ fixed and playing $a_t \sim \pplay(p)(\cdot \mid x_t)$ until $N$ mistakes occur produces i.i.d.\ draws $(x_i, a_i)_{i=1}^N$ from the mistake-conditioned distribution $\tilde{\mu}_p$ whose density with respect to the product of $\cDx$ and counting measure on $[K]$ is $\tZ(p)^{-1}\,\lbar(x, a)\,\pplay(p)(a \mid x)$. The nonnegative, bounded-weight estimators
  \begin{equation}
  \label{eq:sp_estimators}
  \hG(p; \pi) \coloneqq \frac{1}{N}\sum_{i=1}^{N} W_G(a_i \mid x_i)\,\I\{\pi(x_i) = a_i\},
  \qquad
  \hG(p; p) \coloneqq \frac{1}{N}\sum_{i=1}^{N} q_p(a_i \mid x_i)\,W_G(a_i \mid x_i)
  \end{equation}
  satisfy $\E[\hG(p; \pi)] = G(p; \pi)/\tZ(p)$ and $\E[\hG(p; p)] = G(p; p)/\tZ(p)$. Conditioning on observed mistakes automatically normalizes by $\tZ(p)$, so $N$ mistakes suffice regardless of how small $\tZ(p)$ is, and minimizing $\hG(p; \pi)$ over $\pi \in \Pi$ requires a single nonnegative weighted call to $\Ocsc$.
\end{enumerate}

\paragraph{3. Why the convex potential $\Phi(p)$ tracks both progress and regret.}
By \eqref{eq:fw_regret_cert}, our goal reduces to finding a mixture $p \in \Delta(\Pi)$ for which $\max_{\pi \in \Pi}(G(p; p) - G(p; \pi))$ is small. One might hope to track progress directly through $G(p_m; p_m)$ or the played loss $\tZ(p_m)$ as we move $p_m$ toward a policy $\pi_m$ with $G(p_m; \pi_m) < G(p_m; p_m)$. However, neither $G(p_m; p_m)$ nor $\tZ(p_m)$ decreases monotonically: shifting mass onto $\pi_m$ raises $q_{p_m}(\pi_m(x) \mid x)$ and therefore increases $\phi(q_{p_m}(\pi_m(x) \mid x))$, which can cause both $G(p_m; p_m)$ and $\tZ(p_m)$ to jump upward.

To obtain a monotone Lyapunov function, observe that the map $\pi \mapsto G(p; \pi)$ is the exact gradient of a convex potential. Define the antiderivative $F : [0, 1] \to [0, 1]$ of $\phi$ and the loss-weighted potential $\Phi : \Delta(\Pi) \to [0, 1]$ by
\begin{align}
F(z) &\;\coloneqq\; \int_0^z \phi(u)\,du,
\label{eq:sp_kernel} \\
\Phi(p) &\;\coloneqq\; \E_{x \sim \cDx}\!\left[\sum_{a=1}^K \lbar(x, a)\,F\big(q_p(a \mid x)\big)\right].
\label{eq:sp_potential}
\end{align}
Because $F''(z) = \phi'(z) > 0$, the potential $\Phi(p)$ is convex in $p \in \Delta(\Pi)$, and because $0 \le \lbar(x, a)\phi(q_p(a \mid x)) \le 1$ is uniformly bounded, dominated convergence allows differentiating \eqref{eq:sp_potential} under $\E_{x \sim \cDx}[\cdot]$ to obtain
\begin{equation}
\label{eq:sp_grad_cancel}
\big(\nabla\Phi(p)\big)_\pi \;=\; G(p; \pi),
\qquad\text{so}\qquad
G(p; p) - G(p; \pi) \;=\; \inner{\nabla\Phi(p)}{p - e_\pi}.
\end{equation}
Thus the quantity in our regret certificate \eqref{eq:fw_regret_cert} is precisely the \emph{Frank--Wolfe gap} of $\Phi$ at $p$. Three elementary consequences explain why $\Phi$ governs both the convergence rate and the regret of our algorithms:
\begin{itemize}[leftmargin=*,nosep]
  \item \emph{Upper bound by the gap and played loss:} Because $\phi$ is increasing, $F(z) = \int_0^z \phi(u)\,du \le z\phi(z)$, so every $p \in \Delta(\Pi)$ satisfies $0 \le \Phi(p) \le G(p; p) \le \min(1,\, D_{\max}\,\tZ(p))$. Moreover, for any minimizer $p^* \in \argmin_{p' \in \Delta(\Pi)} \Phi(p')$, convexity gives
  \[
  0 \;\le\; \Phi(p) - \Phi(p^*) \;\le\; \inner{\nabla\Phi(p)}{p - p^*} \;\le\; \max_{\pi \in \Pi}\big(G(p; p) - G(p; \pi)\big).
  \]
  \item \emph{Geometric contraction when the gap is large:} Whenever $\Ocsc$ returns a policy $\pi_m$ whose Frank--Wolfe gap $G(p_m; p_m) - G(p_m; \pi_m)$ is at least a constant fraction of $\Phi(p_m)$ in Section~\ref{subsec:warmup_alg}, or of $\Phi(p_m) - \Phi(p^*)$ in Section~\ref{sec:general_agnostic}, we take an update $p_{m+1} = (1 - \eta)p_m + \eta e_{\pi_m}$. If the second-order Bregman error in \eqref{eq:fw_identity} stays at most half of the first-order term $\eta\inner{\nabla\Phi(p_m)}{p_m - e_{\pi_m}}$, then $\Phi(p_m) - \Phi(p^*)$ contracts by a multiplicative factor $1 - \Omega(\eta)$ on that update.
  \item \emph{Bounded total updates before low regret is certified:} Starting from $\Phi(p_0) \le 1$, geometric contraction caps total step mass $\sum_m \eta$ at a logarithmic quantity before either the Frank--Wolfe gap drops enough for \eqref{eq:fw_regret_cert} to certify small excess regret $\Reg(p_m)$, or $\Phi(p_m)$ becomes negligible so that $\tZ(p_m) < 1/T$ directly.
\end{itemize}

\emph{Relation to \citet{agarwal2014taming}.} Writing $F(z) = z + (F(z) - z)$ splits $\Phi(p)$ into the true expected loss $L(p)$ plus a convex, nonpositive loss-weighted regularizer $\Psireg(p)$:
\begin{equation}
\label{eq:sp_reg}
\Phi(p) \;=\; L(p) + \Psireg(p),
\qquad
\Psireg(p) \;\coloneqq\; \E_{x \sim \cDx}\!\left[\sum_{a=1}^K \lbar(x, a)\Big(F\big(q_p(a \mid x)\big) - q_p(a \mid x)\Big)\right].
\end{equation}
Here $F'(z) - 1 = \phi(z) - 1 \in [-1, 0)$ leaves $L(p)$ essentially unchanged when $q_p(a \mid x) \ge 2\gamma$, while equaling approximately $-1$ when $q_p(a \mid x) < \gamma$ so that unobservable small-probability losses cancel identically in $\nabla\Phi = \nabla L + \nabla\Psireg$. By contrast, \citet{agarwal2014taming} smooth $q_p$ with a uniform floor $\mu \in (0, 1/K)$ via $q_p^\mu(a \mid x) \coloneqq (1 - K\mu)q_p(a \mid x) + \mu$ and run offline Frank--Wolfe on $L(p) + \Psilog(p)$ with the loss-independent log-barrier $\Psilog(p) \coloneqq \frac{\mu}{1 - K\mu}\,\E_{x \sim \cDx}[\sum_{a=1}^K \ln(1 / q_p^\mu(a \mid x))]$. Because our regularizer $\Psireg(p)$ depends on the unknown conditional loss $\lbar$, its Bregman divergence cannot be computed offline, and we instead optimize $\Phi$ online.

\paragraph{4. Primal Frank--Wolfe decomposition.}
Define the scalar Bregman divergence $D_F$ of $F$ and the potential Bregman divergence $D_\Phi$ of $\Phi$ by
\begin{align}
D_F(y \| z) &\;\coloneqq\; F(y) - F(z) - \phi(z)(y - z) \qquad \text{for } y, z \in [0, 1],
\label{eq:df_sp} \\
D_\Phi(p' \| p)
&\;\coloneqq\; \E_{x \sim \cDx}\!\left[\sum_{a=1}^K \lbar(x, a)\,D_F\big(q_{p'}(a \mid x) \,\big\|\, q_p(a \mid x)\big)\right].
\label{eq:dphi_sp}
\end{align}
By linearity of expectation, $\Phi(p') - \Phi(p) - \inner{\nabla\Phi(p)}{p' - p} = D_\Phi(p' \| p)$ holds identically for all $p, p' \in \Delta(\Pi)$. Consider a single-policy Frank--Wolfe update $p_{m+1} = (1 - \eta)p_m + \eta e_{\pi_m}$ with $\pi_m \in \Pi$ and $\eta \in [0, 1]$. For each context $x \in \cX$, partition $[K]$ into actions whose mixture probability decreases or stays constant, $\{a \in [K] : q_{p_{m+1}}(a \mid x) \le q_{p_m}(a \mid x)\}$, and actions whose mixture probability increases, $\{a \in [K] : q_{p_{m+1}}(a \mid x) > q_{p_m}(a \mid x)\}$, which contains at most the single action $a = \pi_m(x)$. Splitting \eqref{eq:dphi_sp} across these two sets defines
\begin{align*}
D_{\Phi}^{\mathrm{down}}(p_{m+1} \| p_m)
&\;\coloneqq\; \E_{x \sim \cDx}\!\left[\sum_{a :\, q_{p_{m+1}}(a \mid x) \le q_{p_m}(a \mid x)} \lbar(x, a)\,D_F\big(q_{p_{m+1}}(a \mid x) \,\big\|\, q_{p_m}(a \mid x)\big)\right], \\
D_{\Phi}^{\mathrm{up}}(p_{m+1} \| p_m)
&\;\coloneqq\; \E_{x \sim \cDx}\!\left[\sum_{a :\, q_{p_{m+1}}(a \mid x) > q_{p_m}(a \mid x)} \lbar(x, a)\,D_F\big(q_{p_{m+1}}(a \mid x) \,\big\|\, q_{p_m}(a \mid x)\big)\right],
\end{align*}
which yields the exact potential-difference identity
\begin{equation}
\label{eq:fw_identity}
\Phi(p_m) - \Phi(p_{m+1})
\;=\;
\underbrace{\eta\inner{\nabla\Phi(p_m)}{p_m - e_{\pi_m}}}_{\text{(I) first-order descent}}
\;-\;
\underbrace{D_{\Phi}^{\mathrm{down}}(p_{m+1} \| p_m)}_{\text{(II) decreasing actions}}
\;-\;
\underbrace{D_{\Phi}^{\mathrm{up}}(p_{m+1} \| p_m)}_{\text{(III) increasing actions}}.
\end{equation}
To contract $\Phi(p_m)$ down to $1/T$ at low regret, each update must keep Terms~(II) and~(III) together at most half of Term~(I):
\begin{itemize}[leftmargin=*,nosep]
  \item \emph{Term~(I):} Estimated directly by $\hG(p_m; \cdot)$ via $\Ocsc$. Whenever no policy achieves sufficient first-order descent, \eqref{eq:fw_regret_cert} immediately certifies low regret and the algorithm halts.
  \item \emph{Term~(II):} Whenever $q_{p_{m+1}}(a \mid x) \le q_{p_m}(a \mid x)$, we have $q_{p_{m+1}}(a \mid x) \ge (1 - \eta)q_{p_m}(a \mid x)$, so a second-order Taylor bound on $F'' = \phi'$ keeps $D_{\Phi}^{\mathrm{down}}(p_{m+1} \| p_m)$ small relative to $\eta\,G(p_m; p_m)$ for a suitable step size $\eta$.
  \item \emph{Term~(III):} This is the core remaining difficulty. When $q_{p_m}(a \mid x) < \gamma$ and $q_{p_{m+1}}(a \mid x) > q_{p_m}(a \mid x)$, the link $\phi$ rises steeply around $\frac{3}{2}\gamma$ across a narrow interval of width $\gamma/\beta$, where $\beta$ denotes the steepness parameter of $\phi$ instantiated in Sections~\ref{subsec:warmup_alg} and~\ref{sec:general_agnostic}. Unlike \citet{agarwal2014taming}'s loss-independent $\Psilog$, Term~(III) depends on the unknown conditional loss $\lbar(x, a)$ and cannot be evaluated offline by $\Ocsc$.
\end{itemize}

\subsection{Controlling Term~(III) via Small Steps and Incremental Updates}
\label{subsec:inc_updates}

To see why Term~(III) is the main obstacle in \eqref{eq:fw_identity} and how small steps and incremental updates resolve it, consider an explicit $K = 3$, $L^* = 0$ example.

\paragraph{An explicit nested-set example.}
Let $\varepsilon \in [T^{-1}, \frac{1}{4}]$ be a small expected per-round loss, for instance $\varepsilon = T^{-1/2}$, so failing to improve the initial mixture would incur $\varepsilon T = \sqrt{T}$ regret. Partition the context space $\cX$ into three disjoint regions $\cX = \cX_1 \cup \cX_2 \cup \cX_3$ with probabilities
\[
\P(\cX_1) \;=\; \varepsilon,
\qquad
\P(\cX_2) \;=\; \frac{1}{2},
\qquad
\P(\cX_3) \;=\; \frac{1}{2} - \varepsilon,
\]
and set deterministic losses
\[
\lbar(x, 1) \;=\; \I\{x \in \cX_1\},
\qquad
\lbar(x, 2) \;=\; 0 \quad \text{for all } x \in \cX,
\qquad
\lbar(x, 3) \;=\; \I\{x \in \cX_1 \cup \cX_2\}.
\]
The initial mixture is $p_0 = e_{\pi_{\mathrm{init}}}$ with $\pi_{\mathrm{init}}(x) \equiv 1$, giving expected per-round loss $\tZ(p_0) \approx \P(\cX_1) = \varepsilon$ concentrated on $\cX_1$, while the optimal policy $\pi^*(x) \equiv 2$ achieves $L(\pi^*) = 0$. Include in $\Pi$ the policies
\begin{equation}
\label{eq:tower_policies}
\pi_{S}(x) \;\coloneqq\; \begin{cases}
3 & \text{if } x \in \cX_1 \cup S, \\
1 & \text{otherwise,}
\end{cases}
\qquad \text{for measurable } S \subseteq \cX_2.
\end{equation}
In particular, fix a nested chain of $r \coloneqq \lfloor\log_2(1/\varepsilon)\rfloor$ subsets
\[
\cX_2 \;=\; S_1 \;\supset\; S_2 \;\supset\; \dots \;\supset\; S_r,
\qquad
\P(S_k) \;=\; 2^{-k} \quad \text{for } k = 1, \dots, r,
\]
spanning every dyadic probability scale from $\frac{1}{2}$ down to $\varepsilon$. Because $q_{p_0}(3 \mid x) = 0$ everywhere, we have $\phi(q_{p_0}(3 \mid x)) \approx 0$ everywhere, so $G(p_0; \pi_S) \approx 0 = G(p_0; \pi^*)$ for every $S \subseteq \cX_2$, making every $\pi_S$ an $o(\varepsilon)$-approximate minimizer of $G(p_0; \cdot)$ that is indistinguishable from $\pi^*$ at accuracy $\Theta(\varepsilon)$.

\paragraph{Why large steps fail on the nested chain.}
Suppose we take a large step $p_1 = (1 - \eta)p_0 + \eta e_{\pi_{S_1}}$ with $\eta \gg \gamma$. On $S_1 = \cX_2$, action $3$ jumps directly past $\gamma$ to probability $\eta$, raising the expected per-round loss from $\varepsilon$ to $\approx \frac{1}{2}\eta$. Observing that action $3$ incurs loss $1$ on $S_1$ takes only $\order(1/\eta)$ rounds, so a single mistake on $S_1$ does not by itself cause large regret; the obstacle is that $S_1$ hides $\cX_1$:
\begin{itemize}[leftmargin=*,nosep]
  \item If we stop playing $p_1$ after observing a few mistakes, far fewer than $1/\varepsilon$ rounds elapse when $\varepsilon \ll \eta$, so with high probability zero contexts fall in $\cX_1$ and we learn nothing about $\cX_1$.
  \item Conversely, if we keep playing $p_1$ for $\Omega(1/\varepsilon)$ rounds to reach $\cX_1$, we incur $\Omega(\eta/\varepsilon)$ mistakes on $S_1$.
  \item If we instead stop early and eliminate the portion of $S_1$ where mistakes occurred, the oracle can move down the chain $S_2 \supset S_3 \supset \dots \supset S_r$, recreating the same dilemma at every dyadic scale from $\frac{1}{2}$ down to $\varepsilon$. Even after all of $\cX_2$ is removed leaving $\pi_\emptyset$, a large step $\eta \gg \gamma$ on $\pi_\emptyset$ pushes action $3$ past $\gamma$ on $\cX_1$ in a single update, where action $3$ also incurs loss $1$, cancelling the first-order gain on $\cX_1$.
\end{itemize}
This creates a scale tension across the $r = \lfloor\log_2(1/\varepsilon)\rfloor$ nested probability scales: a step large enough to cross $\gamma$ in one jump incurs excessive mistakes on $S_1$, whereas shrinking the step linearly to $\order(\varepsilon)$ so that $S_1$ incurs at most $\varepsilon$ mistakes would require $\Omega(\gamma/\varepsilon)$ steps to bring $q_p(3 \mid x)$ past $\gamma$ on $\cX_1$ so that $\phi(q_p(3 \mid x))$ becomes $\Omega(1)$ and exposes action $3$'s loss on $\cX_1$.

\paragraph{Discovering and eliminating every scale $S_k$ via small updates.}
Set $\phi$ to the logistic link $\sigma(u) \coloneqq (1 + e^{-\beta(u/\gamma - 3/2)})^{-1}$ with steepness $\beta = \Theta(\ln(KT))$ and take small updates $p_{m+1} = (1 - \eta)p_m + \eta e_{\pi_m}$ of size $\eta = \Theta(\gamma/\beta)$. On $q_{p_m}(3 \mid x) \le \frac{3}{2}\gamma$, the playing rule \eqref{eq:sp_play} gives $\pplay(p_m)(3 \mid x) = \Theta(\gamma\,\sigma(q_{p_m}(3 \mid x)))$, which rewrites \eqref{eq:sp_g_def} directly in terms of the playing distribution:
\[
G(p_m; \pi_{S_k}) \;=\; \Theta(1/\gamma)\,\E_{x \sim \cDx}\!\Big[\I\{x \in \cX_1 \cup S_k\}\,\pplay(p_m)(3 \mid x)\Big].
\]
Because the initial mixture $p_0$ incurs expected per-round loss $\varepsilon = \P(\cX_1)$ on $\cX_1$ with $G(p_0; p_0) \approx \varepsilon$, while $G(p_m; \pi^*) = 0$, distinguishing a policy $\pi_S$ from $\pi^*$ requires separating $G(p_m; \pi_S)$ from $0$ at resolution $\Theta(\varepsilon)$. Starting from $p_0$, where $q_{p_0}(3 \mid x) = 0$ and $\pplay(p_0)(3 \mid x) = \Theta(\gamma e^{-3\beta/2}) \ll \gamma\varepsilon$, each update toward a policy $\pi_S$ adds $\approx \eta = \Theta(\gamma/\beta)$ to $q_{p_m}(3 \mid x)$ on $\cX_1 \cup S$, multiplying $\pplay(p_m)(3 \mid x)$ on $\cX_1 \cup S$ by the constant factor $e^{\beta\eta/\gamma} > 1$:
\begin{itemize}[leftmargin=*,nosep]
  \item \emph{Scale $S_1$:} Starting from $p_0$, repeated updates $p_{m+1} = (1 - \eta)p_m + \eta e_{\pi_{S_1}}$ multiply $\pplay(p_m)(3 \mid x)$ on $\cX_1 \cup S_1$ by $e^{\beta\eta/\gamma}$ per update until reaching an iterate $p_m$ where $G(p_m; \pi_{S_1}) = \Theta(\varepsilon)$, distinguishing $\pi_{S_1}$ from $\pi^*$ at resolution $\varepsilon$. By the identity above, at that iterate $p_m$ the expected per-round loss of action $3$ on $S_1$, namely $\E_{x \sim \cDx}[\I\{x \in S_1\}\,\pplay(p_m)(3 \mid x)]$, is only $\Theta(\gamma\varepsilon)$; because each update scales it by the constant factor $e^{\beta\eta/\gamma}$, it reaches $\Theta(\gamma\varepsilon)$ without overshooting.
  \item \emph{Scales $S_2 \supset \dots \supset S_r$:} When the oracle switches to the half-sized subset $S_2 \subset S_1$, every point in $S_2$ already carries the playing probability built up on $S_1$, so the expected per-round loss on $S_2$ is already half of $\Theta(\gamma\varepsilon)$. Taking $\Theta(1)$ additional updates toward $\pi_{S_2}$ doubles $\pplay(p_m)(3 \mid x)$ on $S_2$, bringing the expected per-round loss on $S_2$ to $\Theta(\gamma\varepsilon)$ and giving $G(p_m; \pi_{S_2}) = \Theta(\varepsilon)$ to distinguish $\pi_{S_2}$ from $\pi^*$ at resolution $\varepsilon$. The same doubling repeats in $\Theta(1)$ updates at every subsequent scale down the nested chain.
  \item \emph{Exposing $\cX_1$:} Walking down all $r = \lfloor\log_2(1/\varepsilon)\rfloor$ scales takes $\Theta(\beta)$ updates in total, producing an iterate $p_m$ with $q_{p_m}(3 \mid x) \ge \frac{3}{2}\gamma$ and $\pplay(p_m)(3 \mid x) = \Theta(\gamma)$ on $\cX_1$. At that iterate $p_m$, the expected per-round loss of action $3$ on $\cX_1$ itself equals $\E_{x \sim \cDx}[\I\{x \in \cX_1\}\,\pplay(p_m)(3 \mid x)] = \Theta(\gamma\varepsilon)$, giving $G(p_m; \pi_S) = \Omega(\varepsilon)$ for every $S \subseteq \cX_2$ simultaneously and leaving $\pi^*$.
\end{itemize}

\paragraph{Contraction of $\Phi$ and number of updates.}
The same factor $e^{\beta\eta/\gamma}$ controls the upward Bregman error in \eqref{eq:fw_identity} for any policy $\pi_m \in \Pi$. Since $F' = \sigma$, the scalar Bregman divergence \eqref{eq:df_sp} equals $D_F(y \| z) = \int_z^y (\sigma(u) - \sigma(z))\,du$. For each context $x$, only action $a = \pi_m(x)$ can increase in probability, and an increase of at most $\eta$ multiplies $\sigma$ by at most $e^{\beta\eta/\gamma}$. Integrating over this increment and taking the loss-weighted expectation bounds Term~(III) by $(e^{\beta\eta/\gamma} - 1)\,\eta\,G(p_m; \pi_m)$. If no policy $\pi \in \Pi$ satisfies $G(p_m; \pi) \le (1 - c)\,G(p_m; p_m)$ for a fixed constant $c \in (0, 1)$, then $(1 - c)\,G(p_m; p_m) < G(p_m; \pi^*) \le L(\pi^*)$ already certifies low regret via \eqref{eq:play_vs_grad_rel}. Otherwise, any policy $\pi_m$ satisfying this inequality has Term~(I) at least $c\eta\,G(p_m; p_m)$. Choosing $\beta\eta/\gamma$ sufficiently small therefore keeps Term~(II) and Term~(III) together at most half of Term~(I), leaving $\Phi(p_m) - \Phi(p_{m+1}) \ge \Omega(\eta)\,G(p_m; p_m)$. Combined with $\Phi(p_m) \le G(p_m; p_m)$, this yields the geometric contraction $\Phi(p_{m+1}) \le (1 - \Omega(\eta))\,\Phi(p_m)$, as proved formally in Lemma~\ref{lem:warmup_fw}.

In the nested-set example, the first $\Theta(\beta)$ updates suffice to separate every $\pi_S$ from $\pi^*$, yet action $1$ still retains probability $(1 - \eta)^{\Theta(\beta)} \approx 1 - \Theta(\gamma)$ on $\cX_1$ and incurs expected per-round loss $\approx \varepsilon$. To keep cumulative regret over horizon $T$ at most $\order(1)$, the learner must continue updating until the expected per-round loss drops below $1/T$. More generally, starting from $\Phi(p_0) \le 1$, contracting $\Phi(p_m)$ at rate $1 - \Theta(\eta)$ per update down to $1/T$ takes
\[
M \;=\; \Theta\!\left(\frac{\ln T}{\eta}\right) \;=\; \Theta\!\left(\frac{\beta}{\gamma}\ln T\right)
\]
updates.

\paragraph{From population $G$ to empirical $\hG$: resampling cost and incremental updates.}
So far we have analyzed updates using the exact population functional $G(p_m; \cdot)$. Because the learner does not know $G(p_m; \cdot)$ and must instead query $\Ocsc$ with the empirical estimator $\hG(p_m; \cdot)$ from \eqref{eq:sp_estimators}, executing $M = \Theta(\frac{\beta}{\gamma}\ln T)$ small updates creates a resampling bottleneck. The initial estimator $\hG(p_0; \cdot)$ only estimates $G(p_0; \cdot)$, under which $G(p_0; \pi_{S_1}) \approx 0$. Reusing $\hG(p_0; \cdot)$ without updating it as $p_m$ changes therefore fails, since $\Ocsc$ would keep returning $\pi_{S_1}$ even after $G(p_m; \pi_{S_1})$ reaches $\Theta(\varepsilon)$. Yet each summand in \eqref{eq:sp_estimators} is bounded by $W_G(a_i \mid x_i) \le D_{\max}/\gamma = \Theta(1/\gamma)$. By Bernstein's inequality, achieving $|\hG(p_m; \pi) - G(p_m; \pi)/\tZ(p_m)| \le c\,G(p_m; \pi)/\tZ(p_m) + c$ for a small constant $c > 0$ uniformly over all $|\Pi| \le e^d$ policies therefore requires $N = \Theta(\frac{d + \ln T}{\gamma})$ observed mistakes. Re-estimating $\hG(p_m; \cdot)$ from $N$ fresh mistakes after each of the $M$ updates would incur
\[
M \cdot N
\;=\; \Theta\!\left(\frac{\beta}{\gamma}\ln T\right) \cdot \Theta\!\left(\frac{d + \ln T}{\gamma}\right)
\;=\; \torder\!\left(\frac{d + 1}{\gamma^2}\right)
\]
mistakes, losing an extra factor of $1/\gamma$ relative to our target $\torder(\frac{d + 1}{\gamma})$ regret.

To avoid paying $N$ fresh mistakes after every update, we instead maintain a running estimator of $G(p_m; \cdot)$ and update it after each step $p_{m+1} = (1 - \eta)p_m + \eta e_{\pi_m}$ by estimating only the change from $G(p_m; \cdot)$ to $G(p_{m+1}; \cdot)$ with nonnegative importance weights. In one update $p_{m+1} = (1 - \eta)p_m + \eta e_{\pi_m}$, every $(x, a)$ satisfies $q_{p_{m+1}}(a \mid x) \ge (1 - \eta)\,q_{p_m}(a \mid x)$, which with some algebra implies that for a suitable scalar $\alpha = \Theta(\beta\eta)$ every $(x, a)$ satisfies
\begin{align*}
\sigma\big(q_{p_{m+1}}(a \mid x)\big) &\;\ge\; \Big(1 - \frac{\alpha}{2}\Big)\,\sigma\big(q_{p_m}(a \mid x)\big), \\
\pplay(p_{m+1})(a \mid x) &\;\ge\; \Big(1 - \frac{\alpha}{2}\Big)\,\pplay(p_m)(a \mid x).
\end{align*}
By the definition \eqref{eq:sp_g_def} of $G$, the first inequality yields the decomposition
\begin{align*}
G(p_{m+1}; \pi)
&\;=\;
(1 - \alpha)\,G(p_m; \pi) \\
&\quad+\; \E_{x \sim \cDx}\!\Big[\lbar(x, \pi(x))\,\Big(\sigma\big(q_{p_{m+1}}(\pi(x) \mid x)\big) - (1 - \alpha)\,\sigma\big(q_{p_m}(\pi(x) \mid x)\big)\Big)\Big],
\end{align*}
where the second term is nonnegative. To update a running estimator of $G(p_m; \cdot)$ into an estimator of $G(p_{m+1}; \cdot)$, we therefore scale the running estimator by $1 - \alpha$ and add an unbiased estimator of the second term. To estimate the second term, let
\begin{equation}
\label{eq:qinc_warmup}
q_{\mathrm{inc}, m}(a \mid x) \;\coloneqq\; \frac{\pplay(p_{m+1})(a \mid x) - (1 - \alpha)\,\pplay(p_m)(a \mid x)}{\alpha}.
\end{equation}
This is a distribution over actions, which we use to estimate the second term via standard inverse-propensity weighting: on a fresh draw $a \sim q_{\mathrm{inc}, m}(\cdot \mid x)$, we multiply $\ell(a)\,\I\{\pi(x) = a\}$ by the importance weight $\frac{\sigma(q_{p_{m+1}}(a \mid x)) - (1 - \alpha)\,\sigma(q_{p_m}(a \mid x))}{q_{\mathrm{inc}, m}(a \mid x)} = \order(\alpha/\gamma)$.

Because these importance weights are $\order(\alpha/\gamma)$ rather than the $\order(1/\gamma)$ weights of a fresh $N$-mistake estimation, estimating the increment to the same accuracy scale requires only an $\alpha$ fraction as many rounds. We therefore compute a fresh $N$-mistake baseline estimator only once per restart block and update it incrementally after each step, totalling $M \cdot \alpha = \order((\ln(KT))^2)$ baseline estimations across all $M$ updates, which cancels $\eta$ and $1/\gamma$ identically and restores $\torder(\frac{d + 1}{\gamma})$ total observed mistakes. Restarting from a fresh baseline estimator whenever the cumulative step size since the last restart reaches $\Theta(1/\beta)$ keeps the cumulative decay factor bounded away from $0$, and restarting when the empirical estimate of $G(p_m; p_m)$ departs by a constant factor keeps the mistake probability $\tZ(p_m)$ within a constant factor of its baseline value; Lemma~\ref{lem:warmup_fw} bounds the number of restarts by $\order((\ln(KT))^2)$.

\subsection{Warm-Up Algorithm and Self-Contained Guarantee}
\label{subsec:warmup_alg}

We now instantiate Sections~\ref{subsec:warmup_motivation}--\ref{subsec:inc_updates} with the logistic link $\phi = \sigma$ and the parameters in Table~\ref{tab:warmup_params}.

\begin{table}[htbp]
\centering
\caption{Parameters for Algorithm~\ref{alg:warmup} at horizon $T \ge 3$.}
\label{tab:warmup_params}
\vspace{0.3em}
\resizebox{\textwidth}{!}{%
\begin{tabular}{lll}
\toprule
\textbf{Parameter} & \textbf{Explicit Definition} & \textbf{Role} \\
\midrule
$\gamma,\; \beta$ & $\gamma \coloneqq \frac{1}{8 K},\qquad \beta \coloneqq 2\ln(10 K T) + 6$ & Threshold and logistic steepness, $\beta > 14$ \\
$\Lambda,\; N$ & $\Lambda \coloneqq d + \ln\!\big(16 T^4 \ln T\big),\qquad N \coloneqq \lceil 4000 K \Lambda\rceil$ & Log-complexity and target mistake count \\
$\eta,\; \eta_{\max}$ & $\eta \coloneqq \frac{\gamma}{30\beta} = \frac{1}{240 K\beta},\qquad \eta_{\max} \coloneqq \frac{1}{80\beta}$ & Step size and restart step-size budget \\
$\alpha$ & $\alpha \coloneqq 8\beta\eta = \frac{1}{30 K}$ & Incremental decay and mixing parameter \\
$M$ & $M \coloneqq \left\lceil\frac{15}{\eta}\ln(10\beta T)\right\rceil$ & Update cap \\
\bottomrule
\end{tabular}%
}
\end{table}

Algorithm~\ref{alg:warmup} groups updates $m = 0, 1, \dots$ into restart blocks. Let $m_0$ denote the update index at the start of a restart block and $p_{m_0}$ the corresponding iterate. At the start of a restart block, stopping $\pplay(p_{m_0})$ at the $N$-th mistake and reusing those same rounds would introduce stopping-time bias. Instead, Pass~A plays $\pplay(p_{m_0})$ until $N$ mistakes occur, and we let $T_0$ denote the number of rounds elapsed during Pass~A, which concentrates around $N / \tZ(p_{m_0})$. Pass~B then plays $\pplay(p_{m_0})$ for $T_0$ fresh i.i.d.\ rounds $\{(x_i, a_i, \ell_i(a_i))\}_{i=1}^{T_0}$ to initialize
\begin{equation}
\label{eq:warmup_passB}
\begin{aligned}
\hG(p_{m_0}; \pi) &\;\coloneqq\; \frac{1}{N}\sum_{i=1}^{T_0} \ell_i(a_i)\,W_G(a_i \mid x_i)\,\I\{\pi(x_i) = a_i\}, \\
\hG(p_{m_0}; p_{m_0}) &\;\coloneqq\; \frac{1}{N}\sum_{i=1}^{T_0} \ell_i(a_i)\,q_{p_{m_0}}(a_i \mid x_i)\,W_G(a_i \mid x_i),
\end{aligned}
\end{equation}
where $W_G$ is evaluated at $p_{m_0}$ via \eqref{eq:sp_weight}. Conditionally on $(p_{m_0}, T_0)$, these estimators are unbiased for $\frac{T_0}{N}\,G(p_{m_0}; \pi)$ and $\frac{T_0}{N}\,G(p_{m_0}; p_{m_0})$.

After each update $p_{m+1} = (1 - \eta)p_m + \eta e_{\pi_m}$, let $T_{\mathrm{inc}} \coloneqq \lceil \alpha T_0 \rceil$. Algorithm~\ref{alg:warmup} plays $q_{\mathrm{inc}, m}$ from \eqref{eq:qinc_warmup} for $T_{\mathrm{inc}}$ fresh i.i.d.\ rounds $\{(x_i, a_i, \ell_i(a_i))\}_{i=1}^{T_{\mathrm{inc}}}$ and updates
\begin{equation}
\label{eq:warmup_inc}
\begin{aligned}
\hG(p_{m+1}; \pi) &\;\coloneqq\; (1 - \alpha)\,\hG(p_m; \pi) \\
&\quad+\; \frac{T_0}{T_{\mathrm{inc}} N}\sum_{i=1}^{T_{\mathrm{inc}}} \ell_i(a_i)\,\frac{\sigma\big(q_{p_{m+1}}(a_i \mid x_i)\big) - (1 - \alpha)\,\sigma\big(q_{p_m}(a_i \mid x_i)\big)}{q_{\mathrm{inc}, m}(a_i \mid x_i)}\,\I\{\pi(x_i) = a_i\}, \\
\hG(p_{m+1}; p_{m+1}) &\;\coloneqq\; (1 - \alpha)\,\hG(p_m; p_m) + \frac{T_0}{T_{\mathrm{inc}} N}\sum_{i=1}^{T_{\mathrm{inc}}} \ell_i(a_i) \\
&\qquad\cdot\;\frac{q_{p_{m+1}}(a_i \mid x_i)\,\sigma\big(q_{p_{m+1}}(a_i \mid x_i)\big) - (1 - \alpha)\,q_{p_m}(a_i \mid x_i)\,\sigma\big(q_{p_m}(a_i \mid x_i)\big)}{q_{\mathrm{inc}, m}(a_i \mid x_i)}.
\end{aligned}
\end{equation}
By construction, dividing $\hG(p_m; \pi) - \frac{T_0}{N}\,G(p_m; \pi)$ and $\hG(p_m; p_m) - \frac{T_0}{N}\,G(p_m; p_m)$ by $(1 - \alpha)^{m - m_0}$ yields zero-mean martingales across each restart block, as formalized in Lemma~\ref{lem:warmup_conc}. Notice that $\hG(p_m; p_m)$ is maintained directly as a scalar estimator via \eqref{eq:warmup_inc} rather than by averaging $\hG(p_m; \pi)$ over $\pi \sim p_m$, and both estimators reset to \eqref{eq:warmup_passB} at the start of each new restart block. All weights in \eqref{eq:warmup_passB} and \eqref{eq:warmup_inc} are nonnegative, so minimizing $\hG(p_m; \pi)$ over $\pi \in \Pi$ requires a single nonnegative weighted call to $\Ocsc$.

\begin{algorithm}[htbp]
\caption{Warm-Up Algorithm: Small-Step Online Frank--Wolfe with Incremental Updates}
\label{alg:warmup}
\begin{algorithmic}[1]
\REQUIRE Horizon $T \ge 3$, initial policy $\pi_{\mathrm{init}} \in \Pi$.
\STATE Set $m \leftarrow 0$, $p_0 \leftarrow e_{\pi_{\mathrm{init}}}$, and parameters from Table~\ref{tab:warmup_params} with $\phi = \sigma$; terminate immediately upon reaching round $T$ or an external stopping time $\tau \le T$.
\WHILE{$m < M$}
  \STATE Set restart-block start $m_0 \leftarrow m$.
  \STATE \textbf{Pass~A, duration calibration:} Play $\pplay(p_{m_0})$ until $N$ observed mistakes occur, recording the elapsed rounds $T_0$.
  \STATE \textbf{Pass~B, unbiased initialization:} Play $\pplay(p_{m_0})$ for $T_0$ fresh i.i.d.\ rounds to initialize $\hG(p_{m_0}; \pi)$ and $\hG(p_{m_0}; p_{m_0})$ via \eqref{eq:warmup_passB}. Set $\eta_{\mathrm{cum}} \leftarrow 0$ and $T_{\mathrm{inc}} \leftarrow \lceil \alpha T_0 \rceil$.
  \WHILE{$m < M$ \textbf{and} $\eta_{\mathrm{cum}} < \eta_{\max}$ \textbf{and} $\hG(p_m; p_m) \in [\frac{17}{20}, \frac{23}{20}]\hG(p_{m_0}; p_{m_0})$}
    \STATE \label{line:warmup_ocsc} Query, 1 $\Ocsc$ call: $\pi_m \in \argmin_{\pi \in \Pi} \hG(p_m; \pi)$.
    \STATE \label{line:warmup_halt} \textbf{if} $\hG(p_m; p_m) - \hG(p_m; \pi_m) \le \frac{3}{10}\,\hG(p_m; p_m)$ \textbf{then halt forever} playing $\pplay(p_m)$.
    \STATE Update $p_{m+1} \leftarrow (1 - \eta)\,p_m + \eta e_{\pi_m}$ and $\eta_{\mathrm{cum}} \leftarrow \eta_{\mathrm{cum}} + \eta$.
    \STATE Play $q_{\mathrm{inc}, m}$ from \eqref{eq:qinc_warmup} for $T_{\mathrm{inc}}$ fresh i.i.d.\ rounds to form $\hG(p_{m+1}; \pi)$ and $\hG(p_{m+1}; p_{m+1})$ via \eqref{eq:warmup_inc}, and set $m \leftarrow m + 1$.
  \ENDWHILE
\ENDWHILE
\STATE \textbf{Halt forever} playing $\pplay(p_M)$.
\end{algorithmic}
\end{algorithm}

\begin{proposition}[Warm-Up Guarantee for $L^* = 0$ and Small $L^*$]
\label{prop:warmup}
For every $K \ge 2$, every horizon $T \ge 3$, every general agnostic i.i.d.\ instance, every initial policy $\pi_{\mathrm{init}} \in \Pi$, and every $(\cF_t)$-stopping time $\tau \in \{0, 1, \dots, T\}$, Algorithm~\ref{alg:warmup} satisfies
\[
\E\big[\Reg_\tau\big]
\;\le\;
2\,\E\big[\hat{L}^*_\tau\big] \;+\; \order\!\Big(K\big(d + \ln(K T)\big)\big(\ln(K T)\big)^2\Big),
\]
using at most $M = \order\big(K(\ln(KT))^2\big)$ nonnegative weighted calls to $\Ocsc$ deterministically. In particular, when $L^* = 0$ this achieves $\order(K(d + \ln(KT))(\ln(KT))^2)$ expected regret.
\end{proposition}

The complete proof of Proposition~\ref{prop:warmup} appears in Appendix~\ref{app:warmup_proof}, organized around four supporting lemmas: analytic bounds for the logistic potential and incremental playing rule in Lemma~\ref{lem:warmup_properties}, a maximal Freedman inequality in Lemma~\ref{lem:freedman}, high-probability martingale concentration in Lemma~\ref{lem:warmup_conc}, and descent and restart-block bounds in Lemma~\ref{lem:warmup_fw}.

\FloatBarrier
\section{General Agnostic Contextual Bandits: Known Horizon \texorpdfstring{$T$}{T} and Fixed \texorpdfstring{$\gamma$}{gamma}}
\label{sec:general_agnostic}

Proposition~\ref{prop:warmup} achieves optimal linear-$K$ regret when $L^* = \torder(K(d + 1))$, but its $2\,\E[\hat{L}^*_\tau]$ term, equal to $2\,L^*$ at $\tau = T$, is too large once $L^* \gg K(d + 1)$. To obtain $\torder(\sqrt{K(d + 1) L^*} + K(d + 1))$ regret, we construct an algorithm parameterized by a small threshold $\gamma \in (0, \frac{1}{50 K}]$ whose expected regret is bounded by $\order(K\gamma L^*) + \torder((d + 1)/\gamma)$.

To separate optimization from parameter adaptation, Section~\ref{sec:general_agnostic} and Appendices~\ref{sec:proof_fixed_gamma}--\ref{sec:lemmas} assume a \emph{known horizon $T \ge 3$}, a \emph{fixed threshold $\gamma \in (0, \frac{1}{50 K}]$}, and an arbitrary $\cF_0$-measurable \emph{initial policy mixture $p_0 \in \Delta(\Pi)$}. Combining this fixed-$\gamma$ guarantee with Proposition~\ref{prop:warmup} yields optimal first-order regret whenever $L^*$ and $T$ are known, as stated in Corollary~\ref{cor:known_params}. Section~\ref{sec:unknown_params} then removes knowledge of both $L^*$ and $T$ through a two-regime epoch reduction, which invokes Algorithm~\ref{alg:main_fixed_gamma} up to a data-dependent mistake-budget stopping time $\tau \in \{0, \dots, T\}$.

\subsection{Extending Section~\ref{sec:warmup} to General \texorpdfstring{$L^*$}{L*} and Small \texorpdfstring{$\gamma$}{gamma}}
\label{subsec:why_modify_phi}

We build directly on the potential $\Phi$, gradient $G$, playing rule $\pplay$, and incremental playing rule $q_{\mathrm{inc}, m}$ from Section~\ref{sec:warmup}, changing only the threshold $\gamma$ and the link function $\phi$. For reference throughout Section~\ref{sec:general_agnostic} and Appendix~\ref{sec:proof_fixed_gamma}, recall from \eqref{eq:sp_link}--\eqref{eq:play_vs_grad_rel} that the unnormalized playing weight $\zeta(z) = \max(z, \gamma)\,\phi(z)$ satisfies $\zeta(q_p(a \mid x)) = D(q_p(\cdot \mid x))\,\pplay(p)(a \mid x)$ with $D(q) \in [D_{\min}, D_{\max}]$, which gives
\begin{equation}
\label{eq:sec4_recall}
\begin{aligned}
D_{\min}\,\tZ(p) \;\le\; \E_x\!\left[\sum_{a=1}^K \lbar(x, a)\,\zeta\big(q_p(a \mid x)\big)\right] &\;\le\; D_{\max}\,\tZ(p), \\
\E_x\!\left[\sum_{a=1}^K \lbar(x, a)\,\gamma\,\phi\big(q_p(a \mid x)\big)\right] &\;\le\; D_{\max}\,\tZ(p),
\end{aligned}
\end{equation}
using $\gamma\,\phi(z) \le \zeta(z)$ in the second line, while $D_{\min}\,\tZ(p) - K\gamma\phi(\gamma) \le G(p; p) \le D_{\max}\,\tZ(p)$ by \eqref{eq:play_vs_grad_rel}.

Recall how Algorithm~\ref{alg:warmup} operates at $\gamma = \Theta(1/K)$ with the pure logistic link $\phi = \sigma$: in each restart block, Pass~A collects a fixed number of mistakes, Pass~B initializes $\hG$, and the update loop executes steps $p_{m+1} = (1 - \eta)p_m + \eta e_{\pi_m}$ until reaching the global update cap $M$ or until one of three exit conditions holds:
\begin{itemize}[leftmargin=*,nosep]
  \item no policy improves $\hG(p_m; \pi)$ below $\hG(p_m; p_m)$ by a constant fraction of $\hG(p_m; p_m)$, in which case Algorithm~\ref{alg:warmup} halts forever playing $\pplay(p_m)$ with $\Reg(p_m) \le 2\,L(\pi^*) + \order(1/T)$ on the high-probability event;
  \item cumulative step size reaches $\eta_{\max}$, starting a new restart block; or
  \item $\hG(p_m; p_m)$ leaves a fixed multiplicative interval around $\hG(p_{m_0}; p_{m_0})$, where either the incremental estimator $\hG$ loses relative accuracy or the incremental playing rule $q_{\mathrm{inc}, m}$ incurs too many mistakes per update, starting a new restart block.
\end{itemize}
Whenever Algorithm~\ref{alg:warmup} does not halt, with high probability each update contracts the potential directly as $\Phi(p_{m+1}) \le (1 - \Omega(\eta))\,\Phi(p_m)$.

To replace the $2\,L(\pi^*)$ term in Algorithm~\ref{alg:warmup}'s halting guarantee with $\order(K\gamma\,L(\pi^*))$, we must shrink $\gamma$ well below $1/K$, reducing the factor $(1 - D_{\min}) / D_{\min}$ on $L(\pi^*)$ in \eqref{eq:fw_regret_cert} from $\Theta(1)$ to $\order(K\gamma)$. Specifically, tuning $\gamma = \widetilde{\Theta}(\sqrt{(d + 1)/(K L^*)})$ balances $\order(K\gamma L^*)$ against $\torder((d + 1)/\gamma)$ to yield $\torder(\sqrt{K(d + 1) L^*})$, which gives each of the polylogarithmically many restart blocks a regret budget of $\order(\Lambda/\gamma)$, where $\Lambda = \Theta(d + \ln T)$ is the log-complexity. Achieving this $\torder((d + 1)/\gamma)$ bound as $\gamma$ shrinks when $L^* > 0$, however, breaks Algorithm~\ref{alg:warmup} in several places, which we address in turn below.

\paragraph{1. Why small $\gamma$ requires a loss-weighted variance penalty.}\phantomsection\label{par:var_penalty}
When $L^* > 0$, the expected per-round loss $\tZ(p) = L(\pi^*) + \Reg(p)$ can remain $\Omega(L(\pi^*))$ while the target excess regret $\Reg(p)$ is as small as $K\gamma\,\tZ(p)$. By \eqref{eq:play_vs_grad_rel} and \eqref{eq:fw_regret_cert}, certifying $\Reg(p) = \order(K\gamma\,L(\pi^*) + 1/T)$ requires testing whether any policy $\pi \in \Pi$ improves $G(p; \pi)$ below $G(p; p)$ by a small relative threshold $s\,G(p; p)$, down to $s = K\gamma$, rather than only by a constant fraction as in Algorithm~\ref{alg:warmup}; we call $s \in [K\gamma, \Theta(1)]$ a \emph{scale}. Failing to find such an improvement at scale $s$ certifies $\Reg(p) = \order(s\,\tZ(p) + 1/T)$.

Playing $\pplay(p)$ incurs $\tZ(p)$ expected mistakes and $\Reg(p)$ expected excess regret per round, so each observed mistake costs $\Reg(p)/\tZ(p)$ expected excess regret. When $\Reg(p)/\tZ(p) = \order(s)$, which is the regime where scale-$s$ accuracy is needed to either improve upon $p$ or certify $\Reg(p) = \order(s\,\tZ(p) + 1/T)$, each observed mistake costs only $\order(s)$ regret; our per-block regret budget of $\order(\Lambda/\gamma)$ therefore allows us to collect up to $N(s) = \Theta(\frac{\Lambda}{\gamma s})$ mistakes. This calculation is for a fixed restart block and a fixed scale $s$; because we use only logarithmically many scales in $1/(K\gamma)$ and polylogarithmically many restart blocks in $K T/\gamma$, summing $\order(\Lambda/\gamma)$ across all blocks and scales keeps the total regret within $\torder((d + 1)/\gamma)$.

While this regret calculation fixes $N(s) = \Theta(\frac{\Lambda}{\gamma s})$ as the maximum number of mistakes we can afford at scale $s$, Algorithm~\ref{alg:warmup}'s concentration bound cannot resolve a scale-$s$ improvement from only $N(s)$ mistakes; making $N(s)$ mistakes sufficient at any scale $s$ requires tightening the variance bound and introducing a loss-weighted variance penalty. To see why, consider estimating $G(p; \pi) / \tZ(p)$ using the empirical average $\hG(p; \pi) = \frac{1}{N}\sum_{i=1}^N W_G(a_i \mid x_i)\,\I\{\pi(x_i) = a_i\}$ from \eqref{eq:sp_estimators} over $N$ i.i.d.\ observed mistakes $\{(x_i, a_i)\}_{i=1}^N \sim \tilde{\mu}_p$. Each summand lies in $[0, \frac{D_{\max}}{\gamma N}]$ with $D_{\max} = \Theta(1)$ and has expectation $\frac{1}{N}\frac{G(p; \pi)}{\tZ(p)}$ because $\E_{(x, a) \sim \tilde{\mu}_p}[W_G(a \mid x)\,\I\{\pi(x) = a\}] = G(p; \pi) / \tZ(p)$. Analogously to the bounded-range second-moment relaxation in Lemma~\ref{lem:warmup_conc}, using the bounded nonnegative inequality $W_G(a \mid x)^2 \le \frac{D_{\max}}{\gamma} W_G(a \mid x)$ bounds the second moment of each draw by $\frac{D_{\max}}{\gamma}\frac{G(p; \pi)}{\tZ(p)}$, which bounds the variance term in the Freedman concentration inequality \eqref{eq:ville_bennett} of Lemma~\ref{lem:freedman} in Appendix~\ref{app:warmup_proof} by $\frac{D_{\max}}{\gamma N}\frac{G(p; \pi)}{\tZ(p)}$. Optimizing its free parameter $\theta > 0$ yields the standard Bernstein estimation error bound
\[
\Theta\!\left(\sqrt{\frac{G(p; \pi)}{\tZ(p)}\frac{\Lambda}{\gamma N}} + \frac{\Lambda}{\gamma N}\right).
\]
When $L(\pi^*) = \Omega(\tZ(p))$ and $p$ assigns $\Omega(1)$ probability to $\pi^*$'s actions, for instance at $p = e_{\pi^*}$ where certifying optimality is necessary, we have $G(p; \pi^*) / \tZ(p) = \Theta(1)$, so for $s \ll 1$ and our sample budget $N(s) = \Theta(\frac{\Lambda}{\gamma s})$ this bound is $\Theta(\sqrt{s}) \gg s$, which is too large to resolve a scale-$s$ improvement.

The slack in this bound came from relaxing $W_G(a \mid x)^2 \le \frac{D_{\max}}{\gamma} W_G(a \mid x)$ uniformly across all actions. Instead, computing the second moment of $W_G(a \mid x)\,\I\{\pi(x) = a\}$ directly under $\tilde{\mu}_p$, whose density is $\tZ(p)^{-1}\,\lbar(x, a)\,\pplay(p)(a \mid x)$, uses the cancellation $W_G(a \mid x)\,\pplay(p)(a \mid x) = \phi(q_p(a \mid x))$ from \eqref{eq:sp_weight} to obtain
\begin{align*}
W_G(a \mid x)^2\,\pplay(p)(a \mid x)
&\;=\; W_G(a \mid x)\,\phi\big(q_p(a \mid x)\big) \\
&\;=\; \frac{D\big(q_p(\cdot \mid x)\big)}{\gamma}\cdot\frac{\gamma\,\phi\big(q_p(a \mid x)\big)}{\max\big(q_p(a \mid x),\, \gamma\big)}
\;\le\; \frac{D_{\max}}{\gamma}\cdot\frac{\gamma\,\phi\big(q_p(a \mid x)\big)}{\max\big(q_p(a \mid x),\, \gamma\big)}.
\end{align*}
Motivated by the right-hand side, we define the scalar variance weight $v$ on $[0, 1]$ and population variance functional $Q(p; \pi)$ by
\begin{equation}
\label{eq:v0_def}
v(z) \;\coloneqq\; \frac{\gamma\,\phi(z)}{\max(z, \gamma)},
\qquad
Q(p; \pi) \;\coloneqq\; \E_x\!\Big[\lbar(x, \pi(x))\,v\big(q_p(\pi(x) \mid x)\big)\Big].
\end{equation}
Taking expectation under $\tilde{\mu}_p$ and dividing by $N$, the variance term in the Freedman concentration inequality \eqref{eq:ville_bennett} across $N$ mistakes is bounded by $\frac{D_{\max}}{\gamma N}\frac{Q(p; \pi)}{\tZ(p)}$ rather than $\frac{D_{\max}}{\gamma N}\frac{G(p; \pi)}{\tZ(p)}$, so applying Lemma~\ref{lem:freedman} with $\theta = \frac{\epsilon \gamma N}{D_{\max}}$ and $\epsilon \in (0, 1]$ bounds the estimation error of the gradient estimator by $\epsilon\,\frac{Q(p; \pi)}{\tZ(p)} + \order(\frac{\Lambda}{\epsilon\gamma N})$. With our choice of $N(s)$ and a constant $\epsilon > 0$, the second term is $\order(s)$, so we only need to control the first term $\epsilon\,\frac{Q(p; \pi)}{\tZ(p)}$. Because $v(z) = \frac{\gamma}{\max(z, \gamma)}\phi(z)$ remains $\Theta(\phi(z))$ on actions with $z = \Theta(\gamma)$ and can far exceed $s$ whenever $\frac{3}{2}\gamma \le z \ll \gamma / s$, minimizing the gradient estimator from Algorithm~\ref{alg:warmup} could still select policies with variance $\epsilon\,Q(p; \pi) / \tZ(p) \gg s$. To absorb this error into the normalized objective $G(p; \pi) / \tZ(p)$, akin to the variance-penalization techniques of \citet{lee2020bias} and \citet{wei2020taking}, we add a constant multiple $\lambda_A > \epsilon$ of $Q(p; \pi) / \tZ(p)$, using the subscript $A$ throughout for Pass-A estimators and parameters. Unlike $G(p; \pi)$, the weight $v(z) = \frac{\gamma}{z}\phi(z)$ is much smaller than $\phi(z)$ on high-probability actions $z \gg \gamma$, so adding $\lambda_A Q(p; \pi)$ avoids inflating the loss on actions that $p$ already plays with large probability.

Unlike Algorithm~\ref{alg:warmup}, where Pass~A only counted rounds until $N$ mistakes occurred, here Pass~A also forms empirical estimators from its observed mistakes to test scales and decide whether to halt, while Pass~B still plays $T_0$ fresh rounds to initialize the separate fixed-$T_0$ incremental estimators without stopping-time bias. At the start $p_{m_0}$ of a restart block, recalling $W_G$ from \eqref{eq:sp_weight} and defining the nonnegative variance importance weight $W_Q$ at $p_{m_0}$,
\begin{equation}
\label{eq:main_weights}
W_G(a \mid x) \;=\; \frac{D\big(q_{p_{m_0}}(\cdot \mid x)\big)}{\max\big(q_{p_{m_0}}(a \mid x),\, \gamma\big)},
\qquad
W_Q(a \mid x) \;\coloneqq\; \frac{\gamma}{\max\big(q_{p_{m_0}}(a \mid x),\, \gamma\big)}\,W_G(a \mid x),
\end{equation}
we form the Pass-A empirical estimators from $N$ i.i.d.\ mistakes $\{(x_i, a_i)\}_{i=1}^N \sim \tilde{\mu}_{p_{m_0}}$:
\begin{equation}
\label{eq:main_est_G}
\begin{aligned}
\hG_A(p_{m_0}; \pi) &\;\coloneqq\; \frac{1}{N}\sum_{i=1}^N W_G(a_i \mid x_i)\,\I\{\pi(x_i) = a_i\}, \\
\hG_A(p_{m_0}; p_{m_0}) &\;\coloneqq\; \frac{1}{N}\sum_{i=1}^N q_{p_{m_0}}(a_i \mid x_i)\,W_G(a_i \mid x_i), \\
\widehat{Q}_A(p_{m_0}; \pi) &\;\coloneqq\; \frac{1}{N}\sum_{i=1}^N W_Q(a_i \mid x_i)\,\I\{\pi(x_i) = a_i\}.
\end{aligned}
\end{equation}
Conditioned on $p_{m_0}$, the $N$ observed mistakes are i.i.d.\ draws from $\tilde{\mu}_{p_{m_0}}$, so dividing by $N$ gives unbiased Pass-A estimators of $G / \tZ$ and $Q / \tZ$. Since $W_G(a \mid x)\,\pplay(p_{m_0})(a \mid x) = \phi(q_{p_{m_0}}(a \mid x))$ and $W_Q(a \mid x)\,\pplay(p_{m_0})(a \mid x) = v(q_{p_{m_0}}(a \mid x))$, the penalized empirical objective $\hG_A(p_{m_0}; \pi) + \lambda_A\widehat{Q}_A(p_{m_0}; \pi)$ is an average of $N$ i.i.d.\ nonnegative terms bounded by $(1 + \lambda_A) D_{\max}/\gamma$ with expectation $(G(p_{m_0}; \pi) + \lambda_A Q(p_{m_0}; \pi)) / \tZ(p_{m_0})$, so minimizing it over $\pi \in \Pi$ takes one nonnegative weighted call to $\Ocsc$. Moreover, since $W_G + \lambda_A W_Q \le (1 + \lambda_A) W_G$, the same second-moment identity via \eqref{eq:v0_def} and Lemma~\ref{lem:freedman} yield with high probability
\begin{equation}
\label{eq:passA_bernstein_sketch}
\left|\hG_A(p_{m_0}; \pi) + \lambda_A\widehat{Q}_A(p_{m_0}; \pi) - \frac{G(p_{m_0}; \pi) + \lambda_A Q(p_{m_0}; \pi)}{\tZ(p_{m_0})}\right|
\;\le\;
\epsilon_{Q, A}\,\frac{Q(p_{m_0}; \pi)}{\tZ(p_{m_0})} + \order\!\left(\frac{\Lambda}{\gamma N}\right)
\end{equation}
for a small constant $\epsilon_{Q, A} < \lambda_A$. Setting $N = N(s)$ reduces the $\order(\frac{\Lambda}{\gamma N})$ term in \eqref{eq:passA_bernstein_sketch} to $\order(s)$, while $\hG_A(p_{m_0}; p_{m_0})$ has summands in $[0, D_{\max}]$ and deviates from $G(p_{m_0}; p_{m_0}) / \tZ(p_{m_0})$ by at most $\order(\sqrt{\Lambda / N(s)}) = \order(\sqrt{\gamma s}) = \order(s)$ whenever $s \ge K\gamma$. At scale $s$, we therefore seek a policy $\pi \in \Pi$ satisfying the penalized population inequality
\begin{equation}
\label{eq:per_policy_target}
G(p_{m_0}; p_{m_0}) - \Big(G(p_{m_0}; \pi) + \lambda_A\,Q(p_{m_0}; \pi)\Big)
\;\ge\; \Omega\big(s\,G(p_{m_0}; p_{m_0})\big).
\end{equation}
When no policy satisfies the empirical counterpart of \eqref{eq:per_policy_target}, we want this failure to certify $\Reg(p_{m_0}) = \order((K\gamma + s)\,\tZ(p_{m_0}) + 1/T)$: at the finest scale $s = K\gamma$ this lets the algorithm halt forever playing $\pplay(p_{m_0})$ with $\Reg(p_{m_0}) = \order(K\gamma\,L(\pi^*) + 1/T)$, while at any coarser scale $s > K\gamma$ it guarantees $\Reg(p_{m_0}) / \tZ(p_{m_0}) = \order(s)$ so Pass~A can advance to a smaller scale within our $\order(\Lambda/\gamma)$ regret budget.

\paragraph{2. Modifying $\phi$ to absorb $Q$ and scanning geometric scales in Pass~A.}\phantomsection\label{par:modify_phi}
Adding $\lambda_A Q(p; \pi)$ to the objective creates an immediate constraint on the link function $\phi$. When no policy satisfies \eqref{eq:per_policy_target} at $p$, instantiating it at $\pi^*$ and using $G(p; p) \le D_{\max}\,\tZ(p)$ from \eqref{eq:play_vs_grad_rel} gives
\[
G(p; p) - \Big(G(p; \pi^*) + \lambda\,Q(p; \pi^*)\Big) \;\le\; \order\big(s\,G(p; p)\big) \;\le\; \order\big(s\,\tZ(p)\big)
\]
with $\lambda = \lambda_A$, and converting from the empirical counterpart of \eqref{eq:per_policy_target} via \eqref{eq:passA_bernstein_sketch} simply increases this weight to $\lambda = \lambda_A + \epsilon_{Q, A}$. Recall how we derived the regret certificate \eqref{eq:fw_regret_cert} in Section~\ref{subsec:warmup_motivation}: we lower-bounded $G(p; p) \ge D_{\min}\,\tZ(p) - K\gamma\phi(\gamma)$ via \eqref{eq:play_vs_grad_rel} and upper-bounded $G(p; \pi^*) \le L(\pi^*)$ using $\phi(z) \le 1$. Here, the quantity subtracted from $G(p; p)$ is no longer $G(p; \pi^*)$ alone, but $G(p; \pi^*) + \lambda\,Q(p; \pi^*)$. To obtain the same regret bound from \eqref{eq:fw_regret_cert} without introducing an extra constant multiple of $L(\pi^*)$, we therefore need
\[
G(p; \pi^*) + \lambda\,Q(p; \pi^*) \;\le\; L(\pi^*).
\]
Since $G(p; \pi^*) + \lambda\,Q(p; \pi^*) = \E_x[\lbar(x, \pi^*(x))\,(\phi(q_p(\pi^*(x) \mid x)) + \lambda\,v(q_p(\pi^*(x) \mid x)))]$ whereas $L(\pi^*) = \E_x[\lbar(x, \pi^*(x))]$, ensuring this inequality for arbitrary loss distributions and mixtures requires the pointwise condition
\[
\phi(z) + \lambda\,v(z) \;\le\; 1,
\qquad \text{or equivalently} \qquad
1 - \phi(z) \;\ge\; \lambda\,\frac{\gamma\,\phi(z)}{\max(z, \gamma)},
\qquad \text{for all } z \in [0, 1].
\]
The pure logistic link $\phi = \sigma$ from Section~\ref{sec:warmup} violates this condition for every $z > 3\gamma$: because $\sigma(z)$ approaches $1$ exponentially fast in $z/\gamma$, the gap $1 - \sigma(z)$ decays exponentially, leaving no room below $1$ to absorb $\lambda\,v(z) = \lambda\,\frac{\gamma\,\sigma(z)}{z}$, which decays only as $\gamma/z$.

To create a $\Theta(\gamma/z)$ gap below $1$ on $z \ge \gamma$ while keeping $\phi(z)$ close to $1$, we multiply the logistic link $\sigma(z) = (1 + e^{-\beta(z/\gamma - 3/2)})^{-1}$ from Section~\ref{subsec:inc_updates}, with steepness $\beta = \Theta(\ln(T/\gamma))$, by $\frac{z}{z + 3\gamma}$:
\begin{equation}
\label{eq:hyp_link}
\phi(z) \;\coloneqq\; \sigma(z)\cdot\frac{z}{z + 3\gamma}
\qquad \text{for } z \in [0, 1].
\end{equation}
With this link function, $\phi(z) + \lambda v(z) \le 1$ holds for every $z \in [0, 1]$ and every $\lambda \le 3$, so $G(p; \pi^*) + \lambda\,Q(p; \pi^*) \le L(\pi^*)$ holds for every $p \in \Delta(\Pi)$. Meanwhile, Lemma~\ref{lem:denom} shows that $1 - 3 K\gamma \le D(q) < 1$, in particular $D_{\max} = 1$. Substituting $D_{\min} = 1 - 3 K\gamma$ and $G(p; \pi^*) + \lambda\,Q(p; \pi^*) \le L(\pi^*)$ into \eqref{eq:fw_regret_cert} yields the regret bound proved formally in Lemma~\ref{lem:benchmark}:
\[
G(p; p) - \big(G(p; \pi^*) + \lambda\,Q(p; \pi^*)\big)
\;\ge\; (1 - 3 K\gamma)\,\Reg(p) - 3 K\gamma\,L(\pi^*) - \order\big(K\gamma\,e^{-\beta/2}\big).
\]
Combining this lower bound with the scale-$s$ upper bound $\order(s\,\tZ(p))$ above gives $\Reg(p) = \order((K\gamma + s)\,\tZ(p) + 1/T)$ whenever no policy satisfies \eqref{eq:per_policy_target} at scale $s$: at $s = K\gamma$ this yields $\Reg(p) = \order(K\gamma\,L(\pi^*) + 1/T)$, while at any coarser scale $s > K\gamma$ it certifies $\Reg(p) / \tZ(p) = \order(s)$ up to the $1/T$ tail.

\emph{Why Pass~A scans geometric scales along one sample stream.}
Since each observed mistake from $\pplay(p_{m_0})$ incurs $\Reg(p_{m_0}) / \tZ(p_{m_0})$ expected excess regret, collecting $N(s)$ mistakes incurs expected excess regret
\[
N(s)\,\frac{\Reg(p_{m_0})}{\tZ(p_{m_0})} \;=\; \Theta\!\left(\frac{\Lambda}{\gamma s}\cdot\frac{\Reg(p_{m_0})}{\tZ(p_{m_0})}\right).
\]
Sampling directly at the finest scale $s = K\gamma$ when $\Reg(p_{m_0})/\tZ(p_{m_0}) = \Theta(1)$ would incur $\Theta(\frac{\Lambda}{K\gamma^2})$ regret. Instead, Pass~A scans a geometric scale grid $\Theta(1) = s_0 > s_1 > \dots > s_R = K\gamma$ with constant step ratio $\kappa_s = s_r / s_{r+1} = \Theta(1)$, reusing one continuous stream of mistakes across the increasing sample sizes $N(s_0) < N(s_1) < \dots < N(s_R)$. At each scale $s_r$, Pass~A tests via one call to $\Ocsc$ whether any policy satisfies the empirical counterpart of \eqref{eq:per_policy_target} at scale $s_r$:
\begin{itemize}[leftmargin=*,nosep]
  \item \emph{If no policy satisfies the scale-$s_r$ test:} When $r = R$, we have $s_R = K\gamma$ and Pass~A halts forever playing $\pplay(p_{m_0})$ with $\Reg(p_{m_0}) = \order(K\gamma\,L(\pi^*) + 1/T)$. When $r < R$, the bound above certifies that the fixed iterate $p_{m_0}$ incurs at most $\frac{\Reg(p_{m_0})}{\tZ(p_{m_0})} = \order(s_r)$ expected excess regret per mistake up to the $1/T$ tail, formalized in Lemmas~\ref{lem:benchmark} and~\ref{lem:clamping}(1). Continuing the same mistake stream until reaching $N(s_{r+1})$ cumulative mistakes therefore incurs total expected excess regret at most $\order(1)$ from the $1/T$ tail plus
  \[
  N(s_{r+1})\,\frac{\Reg(p_{m_0})}{\tZ(p_{m_0})}
  \;=\; \order\!\left(\frac{\Lambda}{\gamma s_{r+1}}\cdot s_r\right)
  \;=\; \order\!\left(\frac{\kappa_s\,\Lambda}{\gamma}\right)
  \;=\; \order\!\left(\frac{\Lambda}{\gamma}\right),
  \]
  and at the initial scale $r = 0$ the first $N(s_0) = \Theta(\frac{\Lambda}{\gamma})$ mistakes already cost at most $\order(\frac{\Lambda}{\gamma})$ since $\Reg(p_{m_0}) / \tZ(p_{m_0}) \le 1$.
  \item \emph{If a policy satisfies the scale-$s_r$ test:} We have found a scale at which descent directions exist, so Pass~A stops scanning finer scales, fixes $s_r$ as the active scale for this restart block, and records the elapsed round count $T_0$. Just as in Algorithm~\ref{alg:warmup}, rather than stepping directly on Pass~A's stopping-time sample, Pass~B then plays $T_0$ fresh rounds to initialize unbiased estimators at $p_{m_0}$, after which the update loop takes Frank--Wolfe steps along policies satisfying the scale-$s_r$ inequality \eqref{eq:per_policy_target}.
\end{itemize}

\paragraph{3. Potential descent at scale $s_r$.}\phantomsection\label{par:descent}
Once Pass~A selects an active scale $s_r$ at $p_{m_0}$, the update loop executes Frank--Wolfe updates $p_{m+1} = (1 - \eta) p_m + \eta e_{\pi_m}$ for $m \ge m_0$, selecting at each step a policy $\pi_m \in \Pi$ that satisfies a penalized scale-$s_r$ inequality of the form \eqref{eq:per_policy_target}. Recall the three-term potential decomposition \eqref{eq:fw_identity} from Section~\ref{subsec:warmup_motivation}, $\Phi(p_m) - \Phi(p_{m+1}) = \eta\inner{\nabla\Phi(p_m)}{p_m - e_{\pi_m}} - D_\Phi^{\mathrm{down}}(p_{m+1} \| p_m) - D_\Phi^{\mathrm{up}}(p_{m+1} \| p_m)$. Rearranging \eqref{eq:per_policy_target} at $p_m$ and $\pi_m$ gives Term~(I) both a scale-$s_r$ gradient term and a nonnegative variance term:
\[
\eta\inner{\nabla\Phi(p_m)}{p_m - e_{\pi_m}}
\;=\; \eta\big(G(p_m; p_m) - G(p_m; \pi_m)\big)
\;\ge\; \Omega\big(\eta s_r\,G(p_m; p_m)\big) + \Omega\big(\eta\,Q(p_m; \pi_m)\big).
\]
Choosing the fixed step size $\eta = \Theta(\gamma/\beta)$ bounds both Bregman terms against these two parts:
\begin{itemize}[leftmargin=*,nosep]
  \item \emph{Term~(II), decreasing actions:} Every action $a \ne \pi_m(x)$ satisfies $q_{p_{m+1}}(a \mid x) = (1 - \eta)\,q_{p_m}(a \mid x) \le q_{p_m}(a \mid x)$, so $D_\Phi^{\mathrm{down}}(p_{m+1} \| p_m) = \E_x[\sum_{a \ne \pi_m(x)} \lbar(x, a)\,D_F((1 - \eta)\,q_{p_m}(a \mid x) \| q_{p_m}(a \mid x))]$. By Lemma~\ref{lem:bregman}(3), every $z \in [0, 1]$ satisfies $D_F((1 - \eta) z \| z) = \order(\beta\eta^2\,\gamma\phi(z))$. Applying the second inequality in \eqref{eq:sec4_recall} with $D_{\max} = 1$ therefore yields $D_\Phi^{\mathrm{down}}(p_{m+1} \| p_m) = \order(\beta\eta^2\,\tZ(p_m))$; choosing the constant in $\eta = \Theta(\gamma / \beta)$ sufficiently small makes this term strictly smaller than the $\Omega(\eta s_r\,G(p_m; p_m))$ part of Term~(I), since $\gamma \le \frac{1}{2} K\gamma \le \frac{1}{2} s_r$ and $G(p_m; p_m) = \Theta(\tZ(p_m))$.
  \item \emph{Term~(III), increasing actions:} Only the single action $a = \pi_m(x)$ can increase in probability; writing $z \coloneqq q_{p_m}(a \mid x)$ and $y \coloneqq q_{p_{m+1}}(a \mid x)$, we have $y - z \le \eta = \Theta(\gamma/\beta)$. Lemma~\ref{lem:surplus} shows that $D_F(y \| z)$ is bounded by a small constant multiple of $(y - z)\,v(z)$ up to a negligible $(y - z)\,e^{-\beta}$ tail; multiplying by $\lbar(x, \pi_m(x))$ and taking $\E_x[\cdot]$ bounds $D_\Phi^{\mathrm{up}}(p_{m+1} \| p_m)$ by a small constant multiple of $\eta\,Q(p_m; \pi_m)$ plus $\order(\eta e^{-\beta})$, where the first term is absorbed directly by the $\Omega(\eta\,Q(p_m; \pi_m))$ part of Term~(I) and the negligible $\order(\eta e^{-\beta})$ tail is absorbed by the $\Omega(\eta s_r\,G(p_m; p_m))$ part.
\end{itemize}
Consequently, every scale-$s_r$ update decreases $\Phi(p_m)$ monotonically by $\Phi(p_m) - \Phi(p_{m+1}) = \Omega(\eta s_r\,\tZ(p_m))$.

\paragraph{4. Contracting the potential gap at an $s_r$-independent rate.}\phantomsection\label{par:contraction}
Let $\Phi^* \coloneqq \min_{p' \in \Delta(\Pi)} \Phi(p')$. To keep the total number of updates $\order(\frac{1}{\eta}\ln(T/\gamma))$ regardless of how small $s_r$ is, we want every update $m$ across the entire run to contract the suboptimality gap $\Phi(p_m) - \Phi^*$ at rate $1 - \Omega(\eta)$ independent of $s_r$. Consider any update $m \ge m_0$ executed after Pass~A selects scale $s_r$ at $p_{m_0}$ and before the next Pass~A runs. While $\tZ(p_m) = \Theta(\tZ(p_{m_0}))$, every such update achieves $\Phi(p_m) - \Phi(p_{m+1}) = \Omega(\eta s_r\,\tZ(p_{m_0}))$ and in particular decreases $\Phi(p_m)$ monotonically, so $\Phi(p_m) - \Phi^* \le \Phi(p_{m_0}) - \Phi^*$. Therefore, if $\Phi(p_{m_0}) - \Phi^* \le \order(s_r\,\tZ(p_{m_0}))$, then $s_r\,\tZ(p_{m_0}) = \Omega(\Phi(p_{m_0}) - \Phi^*) \ge \Omega(\Phi(p_m) - \Phi^*)$, and substituting this into the one-step descent cancels $s_r\,\tZ(p_{m_0})$:
\[
\Phi(p_m) - \Phi(p_{m+1})
\;=\; \Omega\big(\eta s_r\,\tZ(p_{m_0})\big)
\;\ge\; \Omega(\eta)\,\big(\Phi(p_m) - \Phi^*\big),
\]
which rearranges directly to $\Phi(p_{m+1}) - \Phi^* \le (1 - \Omega(\eta))(\Phi(p_m) - \Phi^*)$. Chaining this inequality across all updates $m$ caps the total number of updates at $\order(\frac{1}{\eta}\ln(T/\gamma))$.

To upper-bound $\Phi(p_{m_0}) - \Phi^*$, define the scalar quantity
\begin{equation}
\label{eq:fhyp_def}
\fhyp(p) \;\coloneqq\;
\begin{cases}
\E_{(x, a)\sim\tilde{\mu}_p}\!\left[\dfrac{\gamma}{\max\big(q_p(a \mid x),\, \gamma\big)}\right], & \text{if } \tZ(p) > 0, \\[0.8em]
0, & \text{if } \tZ(p) = 0.
\end{cases}
\end{equation}
The quantity $\fhyp(p)$ lies in $[0, 1]$ and measures the fraction of $\pplay(p)$'s mistakes occurring on actions with small mixture probability $q_p(a \mid x) \approx \gamma$. The next lemma converts a scale-$\delta$ penalized gradient bound into an upper bound on $\Phi(p) - \Phi^*$ in terms of $\delta$ and $\fhyp(p)$.

\begin{lemma}[Potential Suboptimality Gap from a Penalized Gradient Bound]
\label{lem:subopt_gap}
Let $\phi$ be the link function in \eqref{eq:hyp_link} with any $\gamma \in (0, \frac{1}{50 K}]$ and any $\beta > 0$. For every $p \in \Delta(\Pi)$, $\lambda \in (0, \frac{3}{5}]$, and $\delta \ge 0$, if every policy $\pi \in \Pi$ satisfies
\[
G(p; p) - \Big(G(p; \pi) + \lambda\,Q(p; \pi)\Big) \;\le\; \delta\,\tZ(p),
\]
then
\[
\Phi(p) - \Phi^* \;\le\; \big(\delta + 2\lambda\,\fhyp(p)\big)\,\tZ(p) + e^{-\beta}.
\]
\end{lemma}

\begin{proof}
Fix a minimizer $p^* \in \argmin_{p' \in \Delta(\Pi)} \Phi(p')$. Rearranging the hypothesis gives $G(p; p) - G(p; \pi) \le \delta\,\tZ(p) + \lambda\,Q(p; \pi)$ for every $\pi \in \Pi$. Multiplying by $p^*(\pi)$ and summing over $\pi \in \Pi$ yields
\begin{align*}
\inner{\nabla\Phi(p)}{p - p^*}
&\;=\; \sum_{\pi \in \Pi} p^*(\pi)\,\big(G(p; p) - G(p; \pi)\big) \\
&\;\le\; \delta\,\tZ(p) + \lambda\sum_{\pi \in \Pi} p^*(\pi)\,Q(p; \pi).
\end{align*}
By \eqref{eq:v0_def} and the definition of the action marginal $q_{p^*}(a \mid x) = \sum_{\pi : \pi(x) = a} p^*(\pi)$,
\[
\sum_{\pi \in \Pi} p^*(\pi)\,Q(p; \pi)
\;=\; \E_x\!\left[\sum_{a=1}^K \lbar(x, a)\,q_{p^*}(a \mid x)\,v\big(q_p(a \mid x)\big)\right].
\]
Subtracting $D_\Phi(p^* \| p) = \E_x[\sum_{a=1}^K \lbar(x, a)\,D_F(q_{p^*}(a \mid x) \| q_p(a \mid x))]$ via the exact Bregman identity $\Phi(p) - \Phi^* = \inner{\nabla\Phi(p)}{p - p^*} - D_\Phi(p^* \| p)$ therefore gives
\begin{align*}
\Phi(p) - \Phi^*
&\;\le\; \delta\,\tZ(p) \\
&\quad+\; \E_x\!\left[\sum_{a=1}^K \lbar(x, a)\,\Big(\lambda\,q_{p^*}(a \mid x)\,v\big(q_p(a \mid x)\big) - D_F\big(q_{p^*}(a \mid x) \| q_p(a \mid x)\big)\Big)\right].
\end{align*}
By Lemma~\ref{lem:bregman}(2) in Appendix~\ref{sec:lemmas}, proved directly from \eqref{eq:hyp_link} and \eqref{eq:v0_def} for arbitrary $\beta > 0$, for $z \coloneqq q_p(a \mid x)$ and $y \coloneqq q_{p^*}(a \mid x)$,
\[
\lambda\,y\,v(z) - D_F(y \| z)
\;\le\; 2\lambda\,\gamma\phi(z) + y\,e^{-\beta}
\;=\; 2\lambda\,\frac{\gamma}{\max(z, \gamma)}\,\zeta(z) + y\,e^{-\beta}.
\]
Because $\zeta(u) = \max(u, \gamma)\,\sigma(u)\frac{u}{u + 3\gamma} \le u$ for all $u \in [0, 1]$, strictly for $u > 0$, we have $D(q_p(\cdot \mid x)) = \sum_{a=1}^K \zeta(q_p(a \mid x)) < \sum_{a=1}^K q_p(a \mid x) = 1$ for every $\beta > 0$, and hence $\zeta(q_p(a \mid x)) = D(q_p(\cdot \mid x))\,\pplay(p)(a \mid x) \le \pplay(p)(a \mid x)$ by \eqref{eq:sp_play}. Substituting this pointwise bound into the display above, using $\lbar(x, a) \le 1$ and $\sum_{a=1}^K q_{p^*}(a \mid x) = 1$ on the $e^{-\beta}$ term, and recalling \eqref{eq:fhyp_def} gives
\begin{align*}
\Phi(p) - \Phi^*
&\;\le\; \delta\,\tZ(p) + 2\lambda\,\E_x\!\left[\sum_{a=1}^K \lbar(x, a)\,\frac{\gamma}{\max\big(q_p(a \mid x),\, \gamma\big)}\,\pplay(p)(a \mid x)\right] + e^{-\beta} \\
&\;=\; \big(\delta + 2\lambda\,\fhyp(p)\big)\,\tZ(p) + e^{-\beta};
\end{align*}
when $\tZ(p) = 0$, the last equality holds because $\lbar(x, a)\,\pplay(p)(a \mid x) = 0$ almost surely for every $a \in [K]$, so both the expectation on the previous line and $2\lambda\,\fhyp(p)\,\tZ(p)$ vanish.
\end{proof}

Applying Lemma~\ref{lem:subopt_gap} at $p_{m_0}$ handles both regimes of $r$. When $r = 0$, $s_0 = \Theta(1)$ directly gives $\Phi(p_{m_0}) - \Phi^* \le G(p_{m_0}; p_{m_0}) = \order(s_0\,\tZ(p_{m_0}))$. When $r \ge 1$, Pass~A advanced past $s_{r-1} = \kappa_s s_r = \Theta(s_r)$, so no policy satisfied the scale-$s_{r-1}$ test; converting from the empirical test via \eqref{eq:passA_bernstein_sketch} yields the hypothesis of Lemma~\ref{lem:subopt_gap} with $\delta = \order(s_r)$ and $\lambda = \lambda_A + \epsilon_{Q, A} \le \frac{3}{5}$, and hence
\[
\Phi(p_{m_0}) - \Phi^* \;\le\; \order\Big(\big(s_r + \fhyp(p_{m_0})\big)\,\tZ(p_{m_0})\Big) + e^{-\beta}.
\]
Whenever $\fhyp(p_{m_0}) = \order(s_r)$, this gives our target bound $\Phi(p_{m_0}) - \Phi^* = \order(s_r\,\tZ(p_{m_0}))$ up to the negligible $e^{-\beta}$ tail, so every subsequent update contracts $\Phi(p_m) - \Phi^*$ at rate $1 - \Omega(\eta)$.

\paragraph{5. Halting via hyperbolic damping when $\fhyp(p_{m_0}) \gg s_r$.}\phantomsection\label{par:hyp_damping}
The remaining obstacle is that $\fhyp(p_{m_0})$ need not be $\order(s_r)$ automatically: when $\tZ(p_{m_0}) \ll 1$, a large fraction of the mistakes of $\pplay(p_{m_0})$ can occur on actions with $q_{p_{m_0}}(a \mid x) \approx \gamma$. Crucially, we do not replace $\pplay$ during estimation or updates: throughout Pass~A, Pass~B, and every Frank--Wolfe step, the algorithm continues sampling from $\pplay$ and $q_{\mathrm{inc}, m}$ exactly as before. Instead, when $r \ge 1$ and $\fhyp(p_{m_0}) \gg s_r$, we do not need to update $p_{m_0}$ or contract $\Phi(p_m) - \Phi^*$ at all, because we can halt forever playing a modified rule $\qhyp(p_{m_0})$ whose expected loss is strictly smaller than $L(\pi^*)$. Specifically, define the \emph{hyperbolic-damped playing rule} $\qhyp(p) : \cX \to \Delta_K$ by removing a $\frac{\gamma}{\max(z, \gamma)}$ fraction of every action's unnormalized weight $\zeta(z)$ and renormalizing:
\begin{equation}
\label{eq:qhyp_rule}
\begin{aligned}
\zeta_{\mathrm{hyp}}(z) &\;\coloneqq\; \left(1 - \frac{\gamma}{\max(z, \gamma)}\right)\zeta(z) \;=\; (z - \gamma)_+\,\phi(z), \\
\qhyp(p)(a \mid x) &\;\coloneqq\; \frac{\zeta_{\mathrm{hyp}}\big(q_p(a \mid x)\big)}{\sum_{a'=1}^K \zeta_{\mathrm{hyp}}\big(q_p(a' \mid x)\big)}.
\end{aligned}
\end{equation}
Removing $\gamma\phi(q_p(a \mid x)) < \gamma$ from $\zeta(q_p(a \mid x))$ removes an $\fhyp(p)$ fraction of $\pplay(p)$'s expected loss, while reducing the normalizing denominator by at most $K\gamma$ so that renormalizing adds back at most $\order(K\gamma\,\tZ(p))$ loss. Lemma~\ref{lem:clamping} formalizes this tradeoff for every $p \in \Delta(\Pi)$:
\begin{equation}
\label{eq:qhyp_preview}
L\big(\qhyp(p)\big) \;\le\; L\big(\pplay(p)\big) - \Big(\fhyp(p) - \order(K\gamma)\Big)\tZ(p).
\end{equation}
When $r \ge 1$, failing scale $s_{r-1}$ has already certified $L(\pplay(p_{m_0})) \le L(\pi^*) + \order(s_r\,\tZ(p_{m_0}))$ whenever Pass~A finishes within $T$ rounds, and $K\gamma \le s_r$. Therefore, whenever $\fhyp(p_{m_0})$ exceeds a sufficiently large constant multiple of $s_r$, the negative term $-\fhyp(p_{m_0})\,\tZ(p_{m_0})$ in \eqref{eq:qhyp_preview} outweighs both $\Reg(p_{m_0})$ and $\order(K\gamma\,\tZ(p_{m_0}))$, giving $L(\qhyp(p_{m_0})) < L(\pi^*)$ so that halting forever playing $\qhyp(p_{m_0})$ incurs strictly negative excess regret.

\emph{Checking $\fhyp(p_{m_0})$ inside Pass~A.}
Because $\fhyp(p_{m_0})$ in \eqref{eq:fhyp_def} is the expectation of a bounded scalar in $[0, 1]$ under the same mistake distribution $\tilde{\mu}_{p_{m_0}}$ that Pass~A already samples from, Pass~A estimates it from its $N(s_r)$ observed mistakes $\{(x_i, a_i)\}_{i=1}^{N(s_r)}$ at zero extra sample cost via
\begin{equation}
\label{eq:hfhyp_def}
\hfhyp(p_{m_0}) \;\coloneqq\; \frac{1}{N(s_r)}\sum_{i=1}^{N(s_r)} \frac{\gamma}{\max\big(q_{p_{m_0}}(a_i \mid x_i),\, \gamma\big)}.
\end{equation}
If $\hfhyp(p_{m_0})$ exceeds a sufficiently large constant multiple of $s_r$, which can occur only for $r \ge 1$ since $\hfhyp(p_{m_0}) \le 1$, Algorithm~\ref{alg:main_fixed_gamma} halts forever playing $\qhyp(p_{m_0})$ with strictly negative excess regret by Lemma~\ref{lem:clamping}(2). Otherwise, $\fhyp(p_{m_0}) = \order(s_r)$ holds with high probability, guaranteeing $\Phi(p_{m_0}) - \Phi^* = \order(s_r\,\tZ(p_{m_0}))$ by Lemma~\ref{lem:clamping}(3); Pass~A then runs the scale-$s_r$ $\Ocsc$ test and, if a policy passes, proceeds to Pass~B and Frank--Wolfe updates under $\pplay$ and $q_{\mathrm{inc}, m}$ as usual.

\paragraph{6. Incremental variance updates and exit conditions of the update loop.}\phantomsection\label{par:inc_exit}
Inside the update loop at active scale $s_r$, re-estimating $G$ and $Q$ from scratch after every update would consume $N(s_r)$ fresh mistakes per step. Just as in Section~\ref{sec:warmup}, we instead reuse the incremental playing rule $q_{\mathrm{inc}, m}$ from \eqref{eq:qinc_warmup} with a single decay and mixing parameter $\alpha = \Theta(\beta\eta)$ for $T_{\mathrm{inc}} = \lceil\alpha T_0\rceil$ fresh rounds per update. Beyond updating $\hG(p_m; \pi)$ and $\hG(p_m; p_m)$ after each step $p_{m+1} = (1 - \eta)p_m + \eta e_{\pi_m}$, we maintain a running variance estimator $\widehat{Q}(p_{m+1}; \pi)$ by multiplying the incremental importance weight in the update of $\hG(p_{m+1}; \pi)$ by $\frac{\gamma}{\max(q_{p_{m+1}}(a \mid x), \gamma)}$. As long as the cumulative step size since Pass~B stays below $\eta_{\max} = \Theta(1/\beta)$, the population variance functional tracked by $\widehat{Q}(p_m; \pi)$ continues to control the variance term of the incremental martingales in Freedman's concentration inequality, lower-dominates $(1 - \order(\eta_{\max}))\,Q(p_m; \pi)$ for descent, and satisfies a stall inequality linking it back to $Q(p_m; \pi)$ and $Q(p_{m_0}; \pi)$, as formalized in Section~\ref{subsec:main_fixed_gamma}.

The update loop executes Frank--Wolfe steps at active scale $s_r$ until one of four exit conditions holds, extending Algorithm~\ref{alg:warmup}'s two re-initialization conditions with two scale-$s_r$ conditions:
\begin{itemize}[leftmargin=*,nosep]
  \item \emph{Cumulative step-size limit:} as in Algorithm~\ref{alg:warmup}, the cumulative step size since Pass~B reaches $\eta_{\max} = \Theta(1/\beta)$, keeping the cumulative decay $(1 - \alpha)^{m - m_0}$ bounded away from $0$ and preserving the lower-dominance and stall inequalities for the incremental variance functional. Since the total step size across all updates is $\order(\ln(2 K T / \gamma))$, this exit occurs at most $\order((\ln(2 K T / \gamma))^2)$ times.
  \item \emph{Relative estimate drift:} as in Algorithm~\ref{alg:warmup}, $\hG(p_m; p_m)$ leaves a fixed multiplicative interval around $\hG(p_{m_0}; p_{m_0})$, returning to Pass~A before the incremental estimators lose relative accuracy or the incremental playing rule $q_{\mathrm{inc}, m}$ incurs too many mistakes per update. Bounding the total variation of $\ln G(p_m; p_m)$ limits this exit to at most $\order((\ln(2 K T / \gamma))^2)$ times.
  \item \emph{Scale-$s_r$ upward drift:} to keep each incremental update within our regret budget, $\Reg(p_m)$ must remain $\order(s_r\,\tZ(p_{m_0}))$ throughout the update loop. Because $\Reg(p_m) = \Reg(p_{m_0}) + (\tZ(p_m) - \tZ(p_{m_0}))$ and $\tZ(p_m)$ tracks $G(p_m; p_m)$, allowing $G(p_m; p_m)$ to rise by a constant fraction of $G(p_{m_0}; p_{m_0})$ could raise $\Reg(p_m)$ by $\Theta(\tZ(p_{m_0})) \gg s_r\,\tZ(p_{m_0})$, whereas downward drift only reduces $\Reg(p_m)$. We therefore exit the update loop and return to Pass~A whenever $\hG(p_m; p_m) - \hG(p_{m_0}; p_{m_0}) \ge \Theta(s_r)\,\hG(p_{m_0}; p_{m_0})$. This tighter exit condition still occurs at most $\order((\ln(2 K T / \gamma))^2)$ times: Lemma~\ref{lem:main_layers_descent}(2) bounds each step's positive increase in $G$ by $[G(p_{m+1}; p_{m+1}) - G(p_m; p_m)]_+ \le \order(\beta\,(\Phi(p_m) - \Phi(p_{m+1})))$. Reaching exit index $m_1$ with $G(p_{m_1}; p_{m_1}) - G(p_{m_0}; p_{m_0}) = \Omega(s_r\,\tZ(p_{m_0}))$ therefore forces $\Phi(p_{m_0}) - \Phi(p_{m_1}) = \Omega(\frac{1}{\beta}\,s_r\,\tZ(p_{m_0}))$. Since $\Phi(p_{m_0}) - \Phi^* = \order(s_r\,\tZ(p_{m_0}))$ by Lemma~\ref{lem:clamping}(3), every such exit satisfies $\Phi(p_{m_1}) - \Phi^* \le (1 - \Omega(1/\beta))(\Phi(p_{m_0}) - \Phi^*)$, independent of $s_r$.
  \item \emph{Scale-$s_r$ stall inside the update loop:} when no policy satisfies the update loop's penalized scale-$s_r$ test at some iterate $p_m$, the algorithm halts forever playing $\pplay(p_m)$ if $r = R$, and otherwise exits to run a fresh Pass~A at $p_m$. To prevent estimation noise or incremental drift from causing the fresh Pass~A at $p_m$ to re-select a scale index $r' \le r$ and stall again with zero updates, the update loop tests a strictly looser condition than Pass~A, using a smaller variance weight $\lambda_B < \lambda_A$ and a smaller descent threshold. Failing this looser test at $p_m$ guarantees via Lemma~\ref{lem:main_outer_steps}(1) that the stricter Pass~A test at $p_m$ fails at every scale $r' \le r$, forcing the active scale index to increase strictly. At most $R = \order(\ln(2 K T / \gamma))$ stalls can therefore occur between consecutive non-stall exits, capping the total number of Pass-A runs at $\order((\ln(2 K T / \gamma))^3)$.
\end{itemize}

\subsection{Complete Fixed-\texorpdfstring{$\gamma$}{gamma} Algorithm and Main Guarantees}
\label{subsec:main_fixed_gamma}

We now instantiate Section~\ref{subsec:why_modify_phi} with the link $\phi$ in \eqref{eq:hyp_link} and the parameters in Table~\ref{tab:main_params}.

\begin{table}[htbp]
\centering
\caption{Parameters for Algorithm~\ref{alg:main_fixed_gamma} with known horizon $T \ge 3$ and fixed $\gamma \in (0, \frac{1}{50 K}]$.}
\label{tab:main_params}
\vspace{0.3em}
\resizebox{\textwidth}{!}{%
\begin{tabular}{lll}
\toprule
\textbf{Parameter} & \textbf{Explicit Definition} & \textbf{Role} \\
\midrule
$\beta$ & $\beta \coloneqq 2\ln\!\left(\frac{10 T}{\gamma}\right) + 6$ & Logistic steepness, $\beta > 22$ \\
$R,\; \kappa_s,\; s_r$ & $R \coloneqq \left\lceil\log_{4/3}\!\left(\frac{4}{3 K\gamma}\right)\right\rceil,\qquad \kappa_s \coloneqq \left(\frac{4}{3 K\gamma}\right)^{1/R},\qquad s_r \coloneqq \frac{4}{3}\,\kappa_s^{-r}$ & Geometric scales for $r = 0, \dots, R$; $s_0 = \frac{4}{3}, s_R = K\gamma$ \\
$\Lambda,\; C_0,\; N(s_r)$ & $\Lambda \coloneqq d + \ln\!\big(16 T^4 \ln T\big),\qquad C_0 \coloneqq 3000,\qquad N(s_r) \coloneqq \left\lceil\frac{C_0\Lambda}{\gamma s_r}\right\rceil$ & Log-complexity, sample constant, Pass-A mistakes \\
$\eta,\; \eta_{\max}$ & $\eta \coloneqq \frac{\gamma}{50\beta},\qquad \eta_{\max} \coloneqq \frac{1}{300\beta}$ & Step size and restart step-size budget \\
$\alpha$ & $\alpha \coloneqq 6\beta\eta = \frac{3\gamma}{25}$ & Incremental decay and mixing parameter \\
$\lambda_A,\; \lambda_B$ & $\lambda_A \coloneqq \frac{1}{2},\qquad \lambda_B \coloneqq \frac{1}{4}$ & Pass-A and update-loop variance weights \\
\bottomrule
\end{tabular}%
}
\end{table}

Just as in Algorithm~\ref{alg:warmup}, Algorithm~\ref{alg:main_fixed_gamma} groups updates $m = 0, 1, \dots$ into restart blocks that refresh only the empirical estimators and active scale while continuing the iterate sequence $p_0, p_1, \dots$ without resetting $p_m$. Let $m_0$ denote the update index at the start of a restart block, $p_{m_0}$ the corresponding iterate, $s_r$ the active scale selected by Pass~A, and $T_0$ the number of rounds elapsed during Pass~A until $N(s_r)$ mistakes occur. Pass~B then plays $\pplay(p_{m_0})$ for $T_0$ fresh i.i.d.\ rounds $\{(x_i, a_i, \ell_i(a_i))\}_{i=1}^{T_0}$ to initialize three running estimators using $W_G, W_Q$ from \eqref{eq:main_weights}:
\begin{equation}
\label{eq:passB_est}
\begin{aligned}
\hG(p_{m_0}; \pi) &\;\coloneqq\; \frac{1}{N(s_r)}\sum_{i=1}^{T_0} \ell_i(a_i)\,W_G(a_i \mid x_i)\,\I\{\pi(x_i) = a_i\}, \\
\hG(p_{m_0}; p_{m_0}) &\;\coloneqq\; \frac{1}{N(s_r)}\sum_{i=1}^{T_0} \ell_i(a_i)\,q_{p_{m_0}}(a_i \mid x_i)\,W_G(a_i \mid x_i), \\
\widehat{Q}(p_{m_0}; \pi) &\;\coloneqq\; \frac{1}{N(s_r)}\sum_{i=1}^{T_0} \ell_i(a_i)\,W_Q(a_i \mid x_i)\,\I\{\pi(x_i) = a_i\}.
\end{aligned}
\end{equation}
After each update $p_{m+1} = (1 - \eta)p_m + \eta e_{\pi_m}$, recall $T_{\mathrm{inc}} = \lceil \alpha T_0 \rceil$. Algorithm~\ref{alg:main_fixed_gamma} plays $q_{\mathrm{inc}, m}$ from \eqref{eq:qinc_warmup} for $T_{\mathrm{inc}}$ fresh i.i.d.\ rounds $\{(x_i, a_i, \ell_i(a_i))\}_{i=1}^{T_{\mathrm{inc}}}$ and updates all three estimators by
\begin{equation}
\label{eq:inc_est_update}
\begin{aligned}
\hG(p_{m+1}; \pi) &\;\coloneqq\; (1 - \alpha)\,\hG(p_m; \pi) + \frac{T_0}{T_{\mathrm{inc}} N(s_r)}\sum_{i=1}^{T_{\mathrm{inc}}} \ell_i(a_i) \\
&\qquad\cdot\;\frac{\phi\big(q_{p_{m+1}}(a_i \mid x_i)\big) - (1 - \alpha)\,\phi\big(q_{p_m}(a_i \mid x_i)\big)}{q_{\mathrm{inc}, m}(a_i \mid x_i)}\,\I\{\pi(x_i) = a_i\}, \\
\hG(p_{m+1}; p_{m+1}) &\;\coloneqq\; (1 - \alpha)\,\hG(p_m; p_m) + \frac{T_0}{T_{\mathrm{inc}} N(s_r)}\sum_{i=1}^{T_{\mathrm{inc}}} \ell_i(a_i) \\
&\qquad\cdot\;\frac{q_{p_{m+1}}(a_i \mid x_i)\,\phi\big(q_{p_{m+1}}(a_i \mid x_i)\big) - (1 - \alpha)\,q_{p_m}(a_i \mid x_i)\,\phi\big(q_{p_m}(a_i \mid x_i)\big)}{q_{\mathrm{inc}, m}(a_i \mid x_i)}, \\
\widehat{Q}(p_{m+1}; \pi) &\;\coloneqq\; (1 - \alpha)\,\widehat{Q}(p_m; \pi) + \frac{T_0}{T_{\mathrm{inc}} N(s_r)}\sum_{i=1}^{T_{\mathrm{inc}}} \ell_i(a_i)\,\frac{\gamma}{\max(q_{p_{m+1}}(a_i \mid x_i), \gamma)} \\
&\qquad\cdot\;\frac{\phi\big(q_{p_{m+1}}(a_i \mid x_i)\big) - (1 - \alpha)\,\phi\big(q_{p_m}(a_i \mid x_i)\big)}{q_{\mathrm{inc}, m}(a_i \mid x_i)}\,\I\{\pi(x_i) = a_i\},
\end{aligned}
\end{equation}
taking each fraction to be $0$ whenever $q_{\mathrm{inc}, m}(a_i \mid x_i) = 0$; by Lemma~\ref{lem:inc_stall}(1), this occurs only when $q_{p_m}(a_i \mid x_i) = q_{p_{m+1}}(a_i \mid x_i) = 0$, where all three numerators also vanish, and all weights in \eqref{eq:passB_est} and \eqref{eq:inc_est_update} are nonnegative. To record the population functional tracked by $\widehat{Q}(p_m; \pi)$ inside the current restart block, define the recursive pointwise weight $\bar{v}_j$ for $j = m_0, m_0 + 1, \dots$ along the restart block's trajectory $p_{m_0}, \dots, p_m$ by
\begin{equation}
\label{eq:dom_weights}
\begin{aligned}
\bar{v}_{m_0}(x, a) &\;\coloneqq\; v\big(q_{p_{m_0}}(a \mid x)\big), \\
\bar{v}_{j+1}(x, a) &\;\coloneqq\; (1 - \alpha)\,\bar{v}_j(x, a) \\
&\qquad+\; \frac{\gamma}{\max(q_{p_{j+1}}(a \mid x), \gamma)}\Big(\phi\big(q_{p_{j+1}}(a \mid x)\big) - (1 - \alpha)\,\phi\big(q_{p_j}(a \mid x)\big)\Big),
\end{aligned}
\end{equation}
and set $\overline{Q}(p_m; \pi) \coloneqq \E_x[\lbar(x, \pi(x))\,\bar{v}_m(x, \pi(x))]$, which is local to the current restart block and resets to $Q(p_{m_0}; \pi)$ whenever a new restart block starts. By construction, dividing all three running estimators in \eqref{eq:inc_est_update} minus $\frac{T_0}{N(s_r)}$ times $G(p_m; \pi)$, $G(p_m; p_m)$, and $\overline{Q}(p_m; \pi)$ by $(1 - \alpha)^{m - m_0}$ yields exact zero-mean martingales across each restart block. Notice that $\hG(p_m; p_m)$ is maintained directly as a scalar estimator via \eqref{eq:inc_est_update}, and all three estimators reset to \eqref{eq:passB_est} at the start of each new restart block. As discussed in \hyperref[par:inc_exit]{Paragraph~6} of Section~\ref{subsec:why_modify_phi}, Lemma~\ref{lem:main_conc}(3) uses Lemma~\ref{lem:inc_stall}(1) to show that $\overline{Q}(p_m; \pi)$ controls the variance term of the incremental martingales in Freedman's concentration inequality, while Lemma~\ref{lem:inc_stall}(2)--(3) shows that whenever the cumulative step size stays below $2\eta_{\max}$, $\overline{Q}(p_m; \pi)$ lower-dominates $(1 - 2\eta_{\max})\,Q(p_m; \pi)$, and $\bar{v}_m(x, a)$ satisfies the pointwise stall inequality relating $\bar{v}_m(x, a)$ to $v(q_{p_m}(a \mid x))$ and $v(q_{p_{m_0}}(a \mid x))$. In Algorithm~\ref{alg:main_fixed_gamma}, Pass~A tests the hyperbolic-damping condition $\hfhyp(p_{m_0}) \ge \frac{11}{2}\,s_r$ from \hyperref[par:hyp_damping]{Paragraph~5} and checks for scale-$s_r$ improvement using $\lambda_A = \frac{1}{2}$ and threshold $\frac{3}{5}\,s_r$ from \hyperref[par:var_penalty]{Paragraphs~1}--\hyperref[par:modify_phi]{2}, while the update loop enforces the $\frac{3}{25}\,s_r$ upward-drift exit and tests the looser descent condition with $\lambda_B = \frac{1}{4}$ and threshold $\frac{11}{50}\,s_r$ from \hyperref[par:inc_exit]{Paragraph~6} to prevent repeated stalls at the same or coarser scale.

\begin{algorithm}[htbp]
\caption{Fixed-$\gamma$ General Agnostic Algorithm}
\label{alg:main_fixed_gamma}
\begin{algorithmic}[1]
\REQUIRE Horizon $T \ge 3$, threshold $\gamma \in (0, \frac{1}{50 K}]$, initial mixture $p_0 \in \Delta(\Pi)$.
\STATE Set $m \leftarrow 0$ and parameters from Table~\ref{tab:main_params} with $\phi$ from \eqref{eq:hyp_link}; terminate immediately upon reaching round $T$ or an external stopping time $\tau \le T$.
\FOR{restart block $b = 1, 2, \dots$ until termination}
  \STATE Set restart-block start $m_0 \leftarrow m$.
  \STATE \textbf{Pass~A, single-stream geometric scale search and hyperbolic damping:}
  \STATE Initialize observed-mistake sequence $\cS \leftarrow ()$ and elapsed rounds $T_0 \leftarrow 0$.
  \FOR{$r = 0, 1, \dots, R$}
    \STATE Continue playing $\pplay(p_{m_0})$, incrementing $T_0$ each round and appending each observed mistake $(x, a)$ to $\cS$, until $\cS$ has length $|\cS| = N(s_r)$; form $\hG_A(p_{m_0}; \pi), \hG_A(p_{m_0}; p_{m_0}), \widehat{Q}_A(p_{m_0}; \pi)$ via \eqref{eq:main_est_G} with $N = N(s_r)$ and $\hfhyp(p_{m_0})$ via \eqref{eq:hfhyp_def} from $\cS$.
    \IF{\label{line:passA_hyp_if}$\hfhyp(p_{m_0}) \ge \frac{11}{2}\,s_r$}
      \STATE \textbf{Halt forever} playing the hyperbolic-damped rule $\qhyp(p_{m_0})$ from \eqref{eq:qhyp_rule}.
    \ENDIF
    \STATE \label{line:passA_ocsc} Query, 1 $\Ocsc$ call: $\pi_A \in \argmin_{\pi \in \Pi} \big(\hG_A(p_{m_0}; \pi) + \lambda_A\widehat{Q}_A(p_{m_0}; \pi)\big)$.
    \STATE \textbf{if} $\hG_A(p_{m_0}; p_{m_0}) - \big(\hG_A(p_{m_0}; \pi_A) + \lambda_A\widehat{Q}_A(p_{m_0}; \pi_A)\big) \ge \frac{3}{5}\,s_r\,\hG_A(p_{m_0}; p_{m_0})$ \textbf{then break} to Pass~B at scale $s_r$ with duration $T_0$; \textbf{else if} $r = R$ \textbf{then halt forever} playing $\pplay(p_{m_0})$.
  \ENDFOR
  \STATE \textbf{Pass~B, fresh fixed-$T_0$ initialization:}
  \STATE Play $\pplay(p_{m_0})$ for $T_0$ fresh i.i.d.\ rounds to initialize $\hG(p_{m_0}; \pi)$, $\hG(p_{m_0}; p_{m_0})$, and $\widehat{Q}(p_{m_0}; \pi)$ via \eqref{eq:passB_est}. Set $T_{\mathrm{inc}} \leftarrow \lceil \alpha T_0 \rceil$ and $\eta_{\mathrm{cum}} \leftarrow 0$.
  \STATE \textbf{Update loop, small-step Frank--Wolfe with incremental updates:}
  \WHILE{$\eta_{\mathrm{cum}} < \eta_{\max}$ \textbf{and} $\hG(p_m; p_m) \in [\frac{19}{20}, \frac{21}{20}]\hG(p_{m_0}; p_{m_0})$ \textbf{and} $\hG(p_m; p_m) - \hG(p_{m_0}; p_{m_0}) < \frac{3}{25} s_r \hG(p_{m_0}; p_{m_0})$}
    \STATE \label{line:stall_ocsc} Query, 1 $\Ocsc$ call: $\pi_m \in \argmin_{\pi \in \Pi} \big(\hG(p_m; \pi) + \lambda_B\widehat{Q}(p_m; \pi)\big)$.
    \IF{\label{line:stall_if}$\hG(p_m; p_m) - \big(\hG(p_m; \pi_m) + \lambda_B\widehat{Q}(p_m; \pi_m)\big) < \frac{11}{50}\,s_r\,\hG(p_m; p_m)$}
      \STATE \textbf{if} $r = R$ \textbf{then halt forever} playing $\pplay(p_m)$; \textbf{else break} to next restart block.
    \ENDIF
    \STATE Update $p_{m+1} \leftarrow (1 - \eta) p_m + \eta e_{\pi_m}$ and $\eta_{\mathrm{cum}} \leftarrow \eta_{\mathrm{cum}} + \eta$.
    \STATE Play $q_{\mathrm{inc}, m}$ from \eqref{eq:qinc_warmup} for $T_{\mathrm{inc}}$ fresh i.i.d.\ rounds to update $\hG(p_{m+1}; \pi)$, $\hG(p_{m+1}; p_{m+1})$, and $\widehat{Q}(p_{m+1}; \pi)$ via \eqref{eq:inc_est_update}, and set $m \leftarrow m + 1$.
  \ENDWHILE
\ENDFOR
\end{algorithmic}
\end{algorithm}

\begin{theorem}[Fixed-$\gamma$ General Agnostic Guarantee]
\label{thm:fixed_gamma}
Fix any $K \ge 2$, any horizon $T \ge 3$, any general agnostic i.i.d.\ instance, any threshold $\gamma \in (0, \frac{1}{50 K}]$, and any $\cF_0$-measurable initial policy mixture $p_0 \in \Delta(\Pi)$. For every $(\cF_t)$-stopping time $\tau \in \{0, 1, \dots, T\}$, Algorithm~\ref{alg:main_fixed_gamma} makes only nonnegative weighted calls to $\Ocsc$ and satisfies
\begin{align*}
\E\big[\Reg_\tau\big]
&\;\le\;
4\,K\gamma\,\E\big[\hat{L}^*_\tau\big]
\;+\; \order\!\left(\frac{\big(\ln(2 K T / \gamma)\big)^{3}\,(d + \ln T)}{\gamma}\right), \\
\E\big[\Calls_\tau\big]
&\;=\;
\order\!\left(\big(\ln(2 K T / \gamma)\big)^{4} + \frac{\big(\ln(2 K T / \gamma)\big)^2}{\gamma}\right).
\end{align*}
\end{theorem}

Combining Proposition~\ref{prop:warmup} and Theorem~\ref{thm:fixed_gamma} immediately resolves the known-$(L^*, T)$ problem.

\begin{corollary}[Optimal First-Order Regret for Known $L^*$ and $T$]
\label{cor:known_params}
Let $c_A \ge 1$ be a universal constant such that for all $K \ge 2$, $T \ge 3$, $d \ge 0$, and $\gamma \in (0, \frac{1}{50 K}]$ satisfying $\ln(2 K T / \gamma) \le 2\ln(K T)$, the second term in the regret bound of Theorem~\ref{thm:fixed_gamma} is at most $A(T) / \gamma$, where $A(T) \coloneqq c_A (\ln(K T))^{3}(d + \ln T)$. For any $K \ge 2$, any general agnostic i.i.d.\ instance, and any initial policy $\pi_{\mathrm{init}} \in \Pi$, if $L^*$ and $T \ge 3$ are known, running Algorithm~\ref{alg:warmup} with $(T, \pi_{\mathrm{init}})$ when $L^* \le 2500 K A(T)$ and Algorithm~\ref{alg:main_fixed_gamma} with $(T, \gamma^*, e_{\pi_{\mathrm{init}}})$ at $\gamma^* \coloneqq \sqrt{A(T) / (K L^*)} < \frac{1}{50 K}$ when $L^* > 2500 K A(T)$ achieves
\begin{align*}
\E\big[\Reg_T\big] &\;=\; \order\!\left((\ln(K T))^{3/2}\sqrt{K(d + \ln T)\,L^*} + K\big(d + \ln(K T)\big)\big(\ln(K T)\big)^2\right), \\
\E\big[\Calls_T\big] &\;=\; \order\!\left(\left(\frac{(\ln(K T))^{5/2}}{\sqrt{K}} + \sqrt{K}\,(\ln(K T))^{1/2}\right)\sqrt{\frac{L^*}{d + \ln T}} + K\big(\ln(K T)\big)^2\right).
\end{align*}
\end{corollary}

The proofs of Theorem~\ref{thm:fixed_gamma} and Corollary~\ref{cor:known_params} are deferred to Appendix~\ref{sec:proof_fixed_gamma}, using the structural lemmas proved in Appendix~\ref{sec:lemmas}. Section~\ref{sec:unknown_params} next removes knowledge of both $L^*$ and $T$.

\section{Adapting to Unknown \texorpdfstring{$L^*$}{L*} and \texorpdfstring{$T$}{T}: Two-Regime Epoch Reduction}
\label{sec:unknown_params}

Corollary~\ref{cor:known_params} already achieves optimal first-order regret when both $L^*$ and $T$ are known in advance. In this section we remove both assumptions by invoking Algorithm~\ref{alg:warmup} and Algorithm~\ref{alg:main_fixed_gamma} as subroutines inside a two-regime doubly-exponential epoch schedule.

Three considerations dictate the structure of Algorithm~\ref{alg:schedule}:
\begin{enumerate}[leftmargin=*,nosep]
  \item \textbf{Base-$\frac{3}{2}$ doubly-exponential horizon epochs.} Because $T$ is unknown and the algorithm's polylogarithmic factors depend on $\ln T$, ordinary horizon doubling $T_e = 2^e$ would sum $\sum_{e=1}^{\lceil\log_2 T\rceil} (\ln 2^e)^\xi$ for an exponent $\xi > 0$ and lose an extra factor of $\ln T$. Setting epoch-$e$ length $T_e \coloneqq \lceil 2^{(3/2)^e}\rceil$ makes $\ln T_e \approx (\frac{3}{2})^e\ln 2$ grow geometrically while keeping $\ln T_e \le 2\ln(\max(4, T))$ on the final epoch whenever $T > K$, so the sum of polylogarithmic factors across all epochs is bounded by a constant multiple of the final epoch. Starting at $e_0 \coloneqq \lceil\log_{3/2}\log_2(\max(4, K))\rceil$ ensures $T_{e_0} \ge K$ and $\ln(K T_e) \le 2\ln T_e$ for every epoch $e \ge e_0$, avoiding any extra $\ln\ln K$ overhead when $K$ is large; if $T \le K$, regret is trivially at most $T \le K$.
  \item \textbf{Two regimes inside epoch $e$: Warm-Up followed by Fixed-$\gamma$.} Within epoch $e$ of cumulative expected benchmark loss $L^*_e$, balancing Theorem~\ref{thm:fixed_gamma}'s tradeoff $4\,K\gamma L^*_e + A_e / \gamma$ with $A_e \coloneqq c_A (\ln(KT_e))^{3}(d + \ln T_e)$, where $c_A \ge 1$ is the universal constant from Corollary~\ref{cor:known_params}, calls for $\gamma \approx \sqrt{A_e / (K L^*_e)}$. When $L^*_e$ lies below the epoch-$e$ switching threshold $M_e \coloneqq \lceil 2500 K A_e\rceil$, this choice would exceed the requirement $\gamma \le \frac{1}{50 K}$ of Algorithm~\ref{alg:main_fixed_gamma}; capping $\gamma = \frac{1}{50 K}$ would incur an avoidable $\order(K A_e)$ regret term even at $L^*_e = 0$. Running Algorithm~\ref{alg:warmup} first until cumulative observed mistakes in epoch $e$ reach $M_e$ handles all small-$L^*_e$ instances with expected regret at most $\min\{2 L^*_e, \sqrt{2 M_e L^*_e}\} + \order(K(d + \ln(K T_e))(\ln(K T_e))^2)$, which reduces to $\order(K(d + \ln(KT))(\ln(KT))^2)$ across all epochs when $L^* = 0$.
  \item \textbf{Doubling mistake budgets across phases with possibly negative regret.} Once observed mistakes reach $M_e$, the learner enters Regime~2 and runs Algorithm~\ref{alg:main_fixed_gamma} across phases $j = 0, 1, \dots$ with doubling integer mistake budgets $2^j M_e$ and decreasing thresholds $\gamma_j = \sqrt{A_e / (2^j K M_e)} \le \frac{1}{50 K}$, restarting whenever realized mistakes in phase $j$ reach $2^j M_e$ and initializing phase $j + 1$ at the final policy mixture of phase $j$. Because improper playing rules such as the hyperbolic-damped rule $\qhyp$ can incur \emph{negative} excess regret on a phase, standard doubling arguments that drop negative terms do not apply directly. Instead, denoting the realized excess regret and benchmark loss of phase $j$ within epoch $e$ by $\Reg_{e, j}$ and $\hat{L}^*_{e, j}$, taking a convex combination of Theorem~\ref{thm:fixed_gamma} with the deterministic bound $\Reg_{e, j} \le 2^j M_e - \hat{L}^*_{e, j}$ eliminates $\hat{L}^*_{e, j}$ identically regardless of the sign of $\Reg_{e, j}$.
\end{enumerate}

\begin{algorithm}[htbp]
\caption{Doubly-Exponential Two-Regime Schedule for Unknown $L^*$ and Unknown $T$}
\label{alg:schedule}
\begin{algorithmic}[1]
\REQUIRE Action count $K \ge 2$, policy class complexity $d \ge \ln|\Pi|$, initial policy $\pi_{\mathrm{init}} \in \Pi$, universal constant $c_A \ge 1$ from Corollary~\ref{cor:known_params}.
\STATE Set $e_0 \leftarrow \lceil\log_{3/2}\log_2(\max(4, K))\rceil$.
\FOR{epoch $e = e_0, e_0 + 1, \dots$, running for at most $T_e = \lceil 2^{(3/2)^e}\rceil$ rounds}
  \STATE Set $A_e \leftarrow c_A (\ln(K T_e))^{3}(d + \ln T_e)$ and $M_e \leftarrow \lceil 2500 K A_e\rceil$.
  \STATE \textbf{Regime 1, Warm-Up:} Run Algorithm~\ref{alg:warmup} with $(T_e, \pi_{\mathrm{init}})$ until cumulative observed mistakes in epoch $e$ reach $M_e$ or epoch $e$ ends.
  \STATE \textbf{Regime 2, Doubling phases:} If epoch $e$ has not ended, initialize $p_{\mathrm{cur}}$ to the point mass on $\pi_{\mathrm{init}}$, and for $j = 0, 1, 2, \dots$ until epoch $e$ ends:
  \STATE \quad Set $\gamma_j \leftarrow \sqrt{\frac{A_e}{2^j K M_e}} \le \frac{1}{50 K}$.
  \STATE \quad Run Algorithm~\ref{alg:main_fixed_gamma} with $(T_e, \gamma_j, p_{\mathrm{cur}})$ until realized mistakes in phase $j$ reach $2^j M_e$ or epoch $e$ ends, then update $p_{\mathrm{cur}}$ to its final policy mixture.
\ENDFOR
\end{algorithmic}
\end{algorithm}

\begin{corollary}[Unconditional General-$K$ First-Order Regret and Oracle Complexity]
\label{cor:main_unconditional}
For every $K \ge 2$, every general agnostic i.i.d.\ instance with $d \ge \ln|\Pi|$ and $d \ge 0$, every initial policy $\pi_{\mathrm{init}} \in \Pi$, and every horizon $T \ge 3$, without knowing $L^*$ or $T$, Algorithm~\ref{alg:schedule} satisfies
\[
\E\big[\Reg_T\big]
\;=\;
\order\!\left((\ln(K T))^{3/2}\sqrt{K(d + \ln T)\, L^*} \;+\; K\big(d + \ln(K T)\big)\big(\ln(K T)\big)^2\right),
\]
using
\begin{align*}
\E\big[\Calls_T\big]
\;=\;
\order\!\Bigg(&\left(\frac{(\ln(K T))^{5/2}}{\sqrt{K}} + \sqrt{K}\,(\ln(K T))^{1/2}\right)\sqrt{\frac{L^*}{d + \ln T}} \\
&+\; K\big(\ln(K T)\big)^2 + \big(\ln(K T)\big)^3\Bigg)
\end{align*}
expected nonnegative weighted calls to $\Ocsc$.
\end{corollary}

The proof of Corollary~\ref{cor:main_unconditional} is given in Appendix~\ref{app:epoch_schedule}.

\section{Conclusions}
\label{sec:conclusions}

We have resolved the COLT 2017 open problem of \citet{agarwal2017open} on oracle-efficient first-order regret bounds for i.i.d.\ agnostic contextual bandits, for every action count $K \ge 2$ and unknown $L^*$ and $T$, using only nonnegative weighted calls to $\Ocsc$. The single central mechanism behind our algorithms is the use of a convex potential $\Phi(p) = L(p) + \Psireg(p)$ defined directly through the unknown conditional expected loss $\lbar$, a quantity that the learner never observes during execution. Even though neither $\Phi(p)$ nor its Bregman divergence can be evaluated offline, pairing this loss-weighted potential with a smooth improper playing rule yields an unbiased, bounded, nonnegative estimator of $\nabla\Phi(p)$ and enables online Frank--Wolfe to optimize $\Phi$ directly from bandit feedback.

While our results establish the theoretical feasibility of oracle-efficient first-order regret bounds, the large numerical constants required by our analysis in Tables~\ref{tab:warmup_params}--\ref{tab:main_params} and Algorithm~\ref{alg:schedule} prevent direct practical deployment. Reducing these constant factors and simplifying the estimation and update rules to obtain an oracle-efficient algorithm with strong practical performance remains the main open direction.

\bibliographystyle{plainnat}
\bibliography{refs}

\clearpage
\appendix
\renewcommand{\theHsection}{\Alph{section}}
\numberwithin{lemma}{section}
\renewcommand{\theHlemma}{\thesection.\arabic{lemma}}
\addtocontents{toc}{\protect\setcounter{tocdepth}{2}}
\renewcommand{\contentsname}{Appendix Contents}
\tableofcontents
\vspace{1em}

\section{Proof of Theorem~\ref{thm:proper_lower_bound}}
\label{app:proper_lower_bound}

\begin{proof}[Proof of Theorem~\ref{thm:proper_lower_bound}]
Set $M \coloneqq \lceil 2\sqrt{T}\rceil$. Since $T \ge 4$, we have $4 \le 2\sqrt{T} \le M < 2\sqrt{T} + 1 \le \frac{5}{2}\sqrt{T}$. We treat the two regimes $N \ge M$ and $2 \le N < M$ using the same symmetric construction.

\paragraph{Case 1: $N = M$, and $N > M$ by padding.}
Let $\cX = \{1, \dots, M\}$, $\cDx = \Unif(\{1, \dots, M\})$, and $\Pi \coloneqq \{\pi_1, \dots, \pi_M\}$, where
\[
\pi_j(x) \;\coloneqq\; \begin{cases}
2 & \text{if } x = j, \\
1 & \text{if } x \neq j.
\end{cases}
\]
Crucially, the constant all-$1$ policy $\pi_0(x) \equiv 1$ is excluded from $\Pi$, making $\Pi$ symmetric under permutations of $\{1, \dots, M\}$. For each $j^* \in \{1, \dots, M\}$, define the deterministic environment $\cI_{j^*}$ by
\[
\ell_{j^*}(x, 1) \coloneqq 0,
\qquad
\ell_{j^*}(x, 2) \coloneqq \I\{x \neq j^*\}
\qquad \text{for all } x \in [M].
\]
Under $\cI_{j^*}$, policy $\pi_{j^*} \in \Pi$ plays action $1$ on every $x \neq j^*$ and action $2$ on $x = j^*$, incurring loss $0$ on every context, so $L(\pi_{j^*}) = 0$ and $L^* = 0$ identically. Every other policy $\pi_j$ with $j \neq j^*$ suffers loss $1$ whenever $x_t = j$.

By Yao's minimax principle, it suffices to lower-bound the expected regret of any deterministic proper algorithm against the uniform prior $j^* \sim \Unif(\{1, \dots, M\})$. On round $t$, before observing $x_t$, a deterministic proper algorithm selects an index $j_t \in [M]$ as a deterministic function of $\cF_{t-1}$ and plays $a_t = \pi_{j_t}(x_t) = 1 + \I\{x_t = j_t\}$.

Define a reference environment $\cI_\emptyset$ with losses $\ell_\emptyset(x, 1) \equiv 0$ and $\ell_\emptyset(x, 2) \equiv 1$ for all $x \in [M]$, and couple $\cI_\emptyset$ with all $\{\cI_{j^*}\}_{j^*=1}^M$ on the same i.i.d.\ context sequence $(x_1, \dots, x_T) \sim \Unif([M])^T$. In the execution under $\cI_\emptyset$, let $j_t^\emptyset$ denote the learner's chosen policy index at round $t$, let
\[
\cU_T \;\coloneqq\; \big\{x_t : 1 \le t \le T \text{ and } x_t = j_t^\emptyset\big\} \;\subseteq\; [M]
\]
be the set of contexts on which action $2$ is ever played, and let $\hat{L}_T^\emptyset \coloneqq \sum_{t=1}^T \ell_\emptyset(x_t, a_t) = \sum_{t=1}^T \I\{x_t = j_t^\emptyset\} \ge |\cU_T|$ denote the learner's cumulative realized loss under $\cI_\emptyset$.
\begin{itemize}[leftmargin=*,nosep]
  \item Whenever $x_t \neq j_t^\emptyset$, the learner plays $a_t = 1$ and observes loss $0$ in both $\cI_\emptyset$ and $\cI_{j^*}$, gaining no information about $j^*$.
  \item Whenever $x_t = j_t^\emptyset$, the learner plays $a_t = 2$ and observes loss $1$ in both $\cI_\emptyset$ and $\cI_{j^*}$ unless $x_t = j^*$.
\end{itemize}
Hence, for every $j^* \notin \cU_T$, the entire $T$-round transcript $(x_t, a_t, \ell(x_t, a_t))_{t=1}^T$ under $\cI_{j^*}$ is identical to that under $\cI_\emptyset$. The learner therefore makes the exact same choices $j_t = j_t^\emptyset$ on all $T$ rounds and suffers cumulative regret equal to its cumulative loss $\hat{L}_T^\emptyset$, since $L^* = 0$.

Averaging pathwise over $j^* \sim \Unif([M])$ for any fixed realization of $(x_1, \dots, x_T)$ yields
\begin{equation}
\label{eq:proper_pathwise}
\frac{1}{M}\sum_{j^*=1}^M \Reg_T(\cI_{j^*})
\;\ge\;
\hat{L}_T^\emptyset \cdot \frac{1}{M}\sum_{j^*=1}^M \I\{j^* \notin \cU_T\}
\;=\;
\hat{L}_T^\emptyset\!\left(1 - \frac{|\cU_T|}{M}\right)
\;\ge\;
\hat{L}_T^\emptyset\!\left(1 - \frac{\hat{L}_T^\emptyset}{M}\right).
\end{equation}
Under $\cI_\emptyset$, because $j_t^\emptyset \in [M]$ is $\cF_{t-1}$-measurable and $x_t \sim \Unif([M])$ is independent of $\cF_{t-1}$, we have $\P_\emptyset(x_t = j_t^\emptyset \mid \cF_{t-1}) = \frac{1}{M}$ on every round $t$. Thus $(\I\{x_t = j_t^\emptyset\})_{t=1}^T$ are i.i.d.\ $\Ber(1/M)$ random variables, so $\hat{L}_T^\emptyset \sim \Bin(T, 1/M)$ with $\E_\emptyset[\hat{L}_T^\emptyset] = \frac{T}{M}$ and $\E_\emptyset[(\hat{L}_T^\emptyset)^2] = \frac{T}{M}(1 - \frac{1}{M}) + \frac{T^2}{M^2}$. Taking $\E_\emptyset[\cdot]$ in \eqref{eq:proper_pathwise} and using $\frac{T}{M^2} \le \frac{1}{4}$, $\frac{1}{M} \le \frac{1}{4}$, and $M \le \frac{5}{2}\sqrt{T}$ gives
\[
\sup_{j^* \in [M]} \E_{\cI_{j^*}}\big[\Reg_T\big]
\;\ge\;
\frac{T}{M} - \frac{T}{M^2}\!\left(1 - \frac{1}{M}\right) - \frac{T^2}{M^3}
\;>\;
\frac{T}{M}\!\left(1 - \frac{T}{M^2} - \frac{1}{M}\right)
\;\ge\;
\frac{T}{\frac{5}{2}\sqrt{T}}\cdot\frac{1}{2}
\;=\;
\frac{\sqrt{T}}{5}.
\]
If $N > M$, append $N - M$ zero-mass dummy contexts $\{M+1, \dots, N\}$ with zero loss on both actions, set $\pi_j(x) \coloneqq 1$ on $x > M$ for $j \le M$, and add $N - M$ policies $\pi_{M+1}, \dots, \pi_N$ that agree with $\pi_1$ on $[M]$ and satisfy $\pi_j(x) \coloneqq 1 + \I\{x = j\}$ on $x > M$. This yields $|\Pi| = N$ distinct policies with $L(\pi_{j^*}) = 0$, and because any choice $j_t > M$ agrees almost surely with $j_t = 1$ on $[M]$, the exact same lower bound $\frac{\sqrt{T}}{5}$ holds.

\paragraph{Case 2: $2 \le N < M = \lceil 2\sqrt{T}\rceil$.}
Because $N$ is an integer strictly smaller than $\lceil 2\sqrt{T}\rceil$, we have $N < 2\sqrt{T}$, so $p_{\mathrm{ctx}} \coloneqq \frac{N}{4 T}$ satisfies $N p_{\mathrm{ctx}} = \frac{N^2}{4 T} < 1$. Let $\cX = \{0, 1, \dots, N\}$, where the dummy context $x = 0$ has probability $1 - N p_{\mathrm{ctx}}$ and zero loss on both actions, $\ell_{j^*}(0, 1) = \ell_{j^*}(0, 2) = 0$, while each $x \in \{1, \dots, N\}$ has probability $p_{\mathrm{ctx}}$ and losses $\ell_{j^*}(x, 1) = 0$, $\ell_{j^*}(x, 2) = \I\{x \neq j^*\}$. Let $\Pi = \{\pi_1, \dots, \pi_N\}$ with $\pi_j(x) = 1 + \I\{x = j\}$. Repeating the exact same coupling against $\cI_\emptyset$ gives $\hat{L}_T^\emptyset \sim \Bin(T, p_{\mathrm{ctx}})$ with $\E_\emptyset[\hat{L}_T^\emptyset] = T p_{\mathrm{ctx}} = \frac{N}{4}$ and $\E_\emptyset[(\hat{L}_T^\emptyset)^2] = \frac{N}{4}(1 - p_{\mathrm{ctx}}) + \frac{N^2}{16}$, whence
\begin{align*}
\sup_{j^* \in [N]} \E_{\cI_{j^*}}\big[\Reg_T\big]
&\;\ge\;
\E_\emptyset\!\left[\hat{L}_T^\emptyset\!\left(1 - \frac{\hat{L}_T^\emptyset}{N}\right)\right]
\;=\;
\frac{3 N}{16} - \frac{1 - p_{\mathrm{ctx}}}{4} \\
&\;>\;
\frac{3 N}{16} - \frac{1}{4}
\;=\;
\frac{N}{16} + \frac{N - 2}{8}
\;\ge\;
\frac{N}{16}.
\end{align*}
Combining Cases 1 and 2 yields the theorem.
\end{proof}

\section{Proof of Proposition~\ref{prop:warmup}}
\label{app:warmup_proof}

We prove Proposition~\ref{prop:warmup} via four lemmas establishing the properties of $\Phi$ and $q_{\mathrm{inc}, m}$, a maximal Freedman inequality, martingale concentration, and descent across restart blocks.

\begin{lemma}[Logistic Potential and Incremental Playing Rule Properties]
\label{lem:warmup_properties}
For every $K \ge 2$, every horizon $T \ge 3$, $\phi = \sigma$ with parameters from Table~\ref{tab:warmup_params}, every $p, p_m \in \Delta(\Pi)$, and every $\pi_m \in \Pi$, the update $p_{m+1} = (1 - \eta)p_m + \eta e_{\pi_m}$ satisfies:
\begin{enumerate}[leftmargin=*,nosep]
  \item \emph{Normalization and weights:} $D(q) \le \frac{101}{100}$ for all $q \in \Delta_K$, and $W_G(a \mid x) \le \frac{202}{25}\,K$ for all $(x, a)$.
  \item \emph{Relating played loss to the gradient:}
  \begin{equation}
  \label{eq:sp_play_rel_lem}
  \frac{37}{50}\,\tZ(p) - \frac{1}{3000 T} \;\le\; G(p; p) \;\le\; \frac{101}{100}\,\tZ(p).
  \end{equation}
  \item \emph{Potential vs.\ expected per-round loss:}
  \begin{equation}
  \label{eq:sp_potential_sandwich}
  \frac{1}{6\beta}\,\tZ(p) - \frac{1}{12000\beta T} \;\le\; \Phi(p) \;\le\; G(p; p).
  \end{equation}
  \item \emph{Incremental playing rule and weights:} For every $(x, a) \in \cX \times [K]$, $q_{\mathrm{inc}, m}(\cdot \mid x) \in \Delta_K$ in \eqref{eq:qinc_warmup} is a strictly positive playing rule, and the incremental weights in \eqref{eq:warmup_inc} satisfy
  \begin{align*}
  0 &\;\le\; \frac{\sigma\big(q_{p_{m+1}}(a \mid x)\big) - (1 - \alpha)\,\sigma\big(q_{p_m}(a \mid x)\big)}{q_{\mathrm{inc}, m}(a \mid x)} \;\le\; \frac{404}{25}\,K\alpha, \\
  0 &\;\le\; \frac{q_{p_{m+1}}(a \mid x)\,\sigma\big(q_{p_{m+1}}(a \mid x)\big) - (1 - \alpha)\,q_{p_m}(a \mid x)\,\sigma\big(q_{p_m}(a \mid x)\big)}{q_{\mathrm{inc}, m}(a \mid x)} \;\le\; \frac{11}{5}\,\alpha.
  \end{align*}
\end{enumerate}
\end{lemma}

\begin{proof}
Recall $\gamma = \frac{1}{8 K}$ and $\beta = 2\ln(10 K T) + 6 \ge 2\ln 60 + 6 > 14$, so $e^{-\beta / 2} = \frac{1}{10 e^3 K T} < \frac{1}{1200}$.

\emph{Part~1.} On $q(a) \le 2\gamma$, we have $q(a) - \zeta(q(a)) \le 2\gamma$; on $q(a) > 2\gamma$, $q(a) - \zeta(q(a)) = q(a)(1 - \sigma(q(a))) \le q(a)\,e^{-\beta / 2}$. Summing over $a \in [K]$ and using $\sum_{a=1}^K q(a) = 1$ gives $D(q) \ge 1 - 2 K\gamma - e^{-\beta / 2} > \frac{3}{4} - \frac{1}{1200} > \frac{37}{50}$. Conversely, $\zeta(q(a)) - q(a) \le 0$ on $q(a) \ge \gamma$ and $\zeta(q(a)) - q(a) \le \gamma e^{-\beta / 2}$ on $q(a) < \gamma$, so $D(q) \le 1 + K\gamma e^{-\beta / 2} < 1 + \frac{1}{9600} < \frac{101}{100}$ and $W_G(a \mid x) \le \frac{101/100}{\gamma} = \frac{202}{25}\,K$.

\emph{Part~2.} Substituting $D_{\min} = \frac{37}{50}$, $D_{\max} = \frac{101}{100}$, and $K\gamma\sigma(\gamma) \le K\gamma e^{-\beta / 2} = \frac{1}{80 e^3 K T} < \frac{1}{3000 T}$ into \eqref{eq:play_vs_grad_rel} yields \eqref{eq:sp_play_rel_lem}.

\emph{Part~3.} Because $\sigma$ is increasing, $F(z) = \int_0^z \sigma(u)\,du \le z\sigma(z)$, so $\Phi(p) \le G(p; p)$. For the lower bound, we verify $F(z) \ge \frac{1}{4\beta}\zeta(z)$ for all $z \ge \gamma$:
\begin{itemize}[leftmargin=*,nosep]
  \item If $z \in [\gamma, 2\gamma]$: $\frac{d}{du}\ln\sigma(u) = \frac{\beta}{\gamma}(1 - \sigma(u)) \le \frac{\beta}{\gamma}$ implies $\sigma(u) \ge \sigma(z)e^{-\frac{\beta}{\gamma}(z - u)}$ on $[0, z]$, so $F(z) \ge \frac{\gamma}{\beta}(1 - e^{-\beta z/\gamma})\sigma(z) \ge \frac{\gamma}{2\beta}\sigma(z) \ge \frac{1}{4\beta} z\sigma(z) = \frac{1}{4\beta}\zeta(z)$.
  \item If $z > 2\gamma$: on $[\frac{3}{2}\gamma, z]$ we have $\sigma(u) \ge \frac{1}{2}$, so $F(z) \ge \frac{1}{2}(z - \frac{3}{2}\gamma) \ge \frac{z}{8} \ge \frac{1}{4\beta}\zeta(z)$.
\end{itemize}
For $z < \gamma$, $\zeta(z) \le \gamma e^{-\beta / 2}$. Using $\pplay(a \mid x) \le \frac{50}{37}\zeta(q_p(a \mid x))$, multiplying by $\lbar(x, a)$, summing over $a \in [K]$, and taking $\E_x[\cdot]$ gives $\Phi(p) \ge \frac{37}{200\beta}\tZ(p) - \frac{1}{4\beta} K\gamma e^{-\beta / 2} \ge \frac{1}{6\beta}\tZ(p) - \frac{1}{12000\beta T}$.

\emph{Part~4.} Fix any $(x, a) \in \cX \times [K]$ and abbreviate $z \coloneqq q_{p_m}(a \mid x)$ and $y \coloneqq q_{p_{m+1}}(a \mid x) \ge (1 - \eta) z$. First note that for every $t \ge 0$, writing $\tilde{\sigma}(t) \coloneqq (1 + e^{-\beta(t - 3/2)})^{-1}$, we have $t(1 - \tilde{\sigma}(t)) \le \frac{17}{10}$: this is trivial on $t \le \frac{17}{10}$, while on $t > \frac{17}{10}$ we have $t(1 - \tilde{\sigma}(t)) \le t e^{-\beta(t - 3/2)} \le \frac{17}{10} e^{-\beta/5} < \frac{1}{5}$. Applying this at $t = u / \gamma$ gives $u\frac{\sigma'(u)}{\sigma(u)} = \beta t(1 - \tilde{\sigma}(t)) \le \frac{17}{10}\beta$ for all $u \in (0, 1]$. When $z = 0$ we trivially have $\sigma(y) \ge \sigma(0) \ge (1 - 2\beta\eta)\sigma(0)$; when $z > 0$, integrating $\frac{d}{du}\ln\sigma(u) \le \frac{17\beta}{10 u}$ over $[(1 - \eta)z, z]$ and using $\eta = \frac{1}{240 K\beta} < \frac{1}{6720}$ yields $\ln(\sigma(z)/\sigma(y)) \le \frac{17}{10}\beta\frac{\eta}{1 - \eta} < 2\beta\eta$, so $\sigma(y) \ge e^{-2\beta\eta}\sigma(z) \ge (1 - 2\beta\eta)\sigma(z) \ge (1 - \frac{\alpha}{2})\sigma(z)$. Because $\max(y, \gamma) \ge (1 - \eta)\max(z, \gamma)$ and $\eta < \frac{1}{14}\beta\eta$, we also have $\zeta(y) \ge (1 - \frac{21}{10}\beta\eta)\zeta(z)$. Moreover, when $y \ge z$ we have $y\sigma(y) \ge z\sigma(z) \ge (1 - \frac{\alpha}{2}) z\sigma(z)$, while when $(1 - \eta) z \le y < z$ we have $y\sigma(y) \ge (1 - \eta)e^{-\frac{17\beta\eta}{10(1 - \eta)}} z\sigma(z) \ge (1 - 2\beta\eta) z\sigma(z) \ge (1 - \frac{\alpha}{2}) z\sigma(z)$.

Next bound the ratio $D(q_{p_{m+1}}(\cdot \mid x)) / D(q_{p_m}(\cdot \mid x))$. Because $\zeta$ is continuous and nondecreasing on $[0, 1]$, non-increasing actions cannot increase $D$; on $(0, \gamma)$, $\zeta'(u) = \beta\sigma(u)(1 - \sigma(u)) \le \frac{1}{4}\beta$, and on $(\gamma, 1]$, with $t = u / \gamma$, $\zeta'(u) = \sigma(u) + \beta t\tilde{\sigma}(t)(1 - \tilde{\sigma}(t)) \le 1 + \frac{17}{40}\beta < \frac{3}{5}\beta$, using $t\tilde{\sigma}(t)(1 - \tilde{\sigma}(t)) \le \frac{17}{40}$ on $t \le \frac{17}{10}$ and $< \frac{1}{5}$ on $t > \frac{17}{10}$. Because at most the single action $a = \pi_m(x)$ increases in probability on context $x$, by at most $\eta$, integrating the piecewise continuous derivative $\zeta'$ over $[q_{p_m}(\pi_m(x) \mid x), q_{p_{m+1}}(\pi_m(x) \mid x)]$ across any kink at $\gamma$ and using Part~1 gives
\[
\frac{D\big(q_{p_{m+1}}(\cdot \mid x)\big)}{D\big(q_{p_m}(\cdot \mid x)\big)}
\;\le\; 1 + \frac{50}{37}\cdot\frac{3}{5}\,\beta\eta
\;<\; 1 + \beta\eta.
\]
Hence $(1 - \frac{\alpha}{2})\frac{D(q_{p_{m+1}}(\cdot \mid x))}{D(q_{p_m}(\cdot \mid x))} < (1 - 4\beta\eta)(1 + \beta\eta) < 1 - \frac{21}{10}\beta\eta$, so dividing $\zeta(y) \ge (1 - \frac{21}{10}\beta\eta)\zeta(z)$ by $D(q_{p_{m+1}}(\cdot \mid x))$ yields $\pplay(p_{m+1})(a \mid x) > (1 - \frac{\alpha}{2})\pplay(p_m)(a \mid x)$ strictly because $\zeta(z) > 0$. Thus $q_{\mathrm{inc}, m}(\cdot \mid x) \in \Delta_K$ is strictly positive and satisfies $q_{\mathrm{inc}, m}(a \mid x) > \frac{1}{2}\pplay(p_m)(a \mid x)$. Likewise, $(1 - \alpha)\frac{D(q_{p_{m+1}}(\cdot \mid x))}{D(q_{p_m}(\cdot \mid x))} < (1 - 8\beta\eta)(1 + \beta\eta) < 1 - 7\beta\eta$ gives
\[
\alpha\,q_{\mathrm{inc}, m}(a \mid x)
\;\ge\;
\frac{1}{D(q_{p_{m+1}}(\cdot \mid x))}\Big[\zeta(y) - (1 - 7\beta\eta)\zeta(z)\Big].
\]
Both numerators in \eqref{eq:warmup_inc} are nonnegative because $\frac{\alpha}{2} < \alpha$. For the first weight: if $y \le z$, then $\sigma(y) - (1 - \alpha)\sigma(z) \le \alpha\sigma(z)$ and $q_{\mathrm{inc}, m}(a \mid x) > \frac{1}{2}\pplay(p_m)(a \mid x) = \frac{\max(z, \gamma)\sigma(z)}{2 D(q_{p_m}(\cdot \mid x))}$ give ratio at most $\frac{2\alpha D(q_{p_m}(\cdot \mid x))}{\max(z, \gamma)} \le \frac{404}{25} K\alpha$. If $y > z$, then $\max(y, \gamma) \ge \max(z, \gamma)$ yields $\alpha\,q_{\mathrm{inc}, m}(a \mid x) \ge \frac{\max(z, \gamma)}{D(q_{p_{m+1}}(\cdot \mid x))}[(\sigma(y) - \sigma(z)) + 7\beta\eta\sigma(z)]$, while $\sigma(y) - (1 - \alpha)\sigma(z) = (\sigma(y) - \sigma(z)) + 8\beta\eta\sigma(z)$, giving ratio at most $\frac{8}{7}\frac{\alpha D(q_{p_{m+1}}(\cdot \mid x))}{\max(z, \gamma)} < \frac{404}{25} K\alpha$. For the second weight: if $y \le z$, then $y\sigma(y) - (1 - \alpha)z\sigma(z) \le \alpha z\sigma(z) \le \alpha\zeta(z)$ and $q_{\mathrm{inc}, m}(a \mid x) > \frac{\zeta(z)}{2 D(q_{p_m}(\cdot \mid x))}$ give ratio at most $2\alpha D(q_{p_m}(\cdot \mid x)) \le \frac{202}{100}\alpha < \frac{11}{5}\alpha$. If $y > z$ and $z \ge \gamma$, then $y\sigma(y) - (1 - \alpha)z\sigma(z) = (\zeta(y) - \zeta(z)) + 8\beta\eta\zeta(z) \le \frac{8}{7}[\zeta(y) - (1 - 7\beta\eta)\zeta(z)]$, giving ratio at most $\frac{8}{7}\alpha D(q_{p_{m+1}}(\cdot \mid x)) < \frac{11}{5}\alpha$. If $z < \gamma$ and $y > z$, set $y_0 \coloneqq \min(y, \gamma)$; on $u \in [z, y_0]$ we have $1 - \sigma(u) > \frac{99}{100}$ and $\sigma'(u) \ge \frac{99\beta}{100\gamma}\sigma(z)$, so $(y_0 - z)\sigma(z) \le \frac{100}{99\beta}\gamma(\sigma(y_0) - \sigma(z)) \le \frac{100}{99\beta}(\zeta(y) - \zeta(z))$. Writing $y\sigma(y) - (1 - \alpha)z\sigma(z) = (y\sigma(y) - y_0\sigma(z)) + (y_0 - z)\sigma(z) + 8\beta\eta z\sigma(z)$ and noting $y\sigma(y) - y_0\sigma(z) \le \zeta(y) - \zeta(z)$ in both cases $y \le \gamma$ and $y > \gamma$ gives $y\sigma(y) - (1 - \alpha)z\sigma(z) \le (\frac{8}{7} + \frac{100}{99\beta})[\zeta(y) - (1 - 7\beta\eta)\zeta(z)]$, hence ratio at most $(\frac{8}{7} + \frac{100}{99 \cdot 14})\frac{101}{100}\alpha < \frac{13}{10}\alpha < \frac{11}{5}\alpha$.
\end{proof}

\begin{lemma}[Maximal Freedman Inequality]
\label{lem:freedman}
For any $(\cF_t)$-martingale $M_n = \sum_{t=1}^n D_t$ with $M_0 = 0$, differences $|D_t| \le B$ for an $\cF_0$-measurable scalar $B > 0$, and predictable quadratic variation $V_n \coloneqq \sum_{t=1}^n \E[D_t^2 \mid \cF_{t-1}]$, every $\cF_0$-measurable $\theta > 0$ and deterministic $\Lambda > 0$ satisfy
\begin{equation}
\label{eq:ville_bennett}
\P\!\left(\exists n \ge 1 : |M_n| \ge \theta V_n + \left(\frac{1}{2 \theta} + \frac{B}{3}\right)\Lambda\right) \;\le\; 2 e^{-\Lambda}.
\end{equation}
\end{lemma}

\begin{proof}
Set $\lambda \coloneqq \frac{2 \theta}{1 + \frac{2}{3} \theta B} > 0$, so $\lambda B \in (0, 3)$ and $\frac{e^{\lambda B} - 1 - \lambda B}{B^2} \le \frac{\lambda^2}{2(1 - \lambda B / 3)} = \lambda \theta$. By \citet[Lemma~1.3]{freedman1975tail}, $\exp(\pm\lambda M_n - \lambda \theta V_n)$ are nonnegative supermartingales starting at $1$. Ville's maximal inequality gives $\P(\exists n \ge 1 : \pm\lambda M_n \ge \lambda \theta V_n + \Lambda) \le e^{-\Lambda}$, and dividing by $\lambda$ yields \eqref{eq:ville_bennett}.
\end{proof}

\begin{lemma}[High-Probability Concentration Event $\cE$]
\label{lem:warmup_conc}
For any $K \ge 2$, horizon $T \ge 3$, general agnostic i.i.d.\ instance, initial policy $\pi_{\mathrm{init}} \in \Pi$, and $(\cF_t)$-stopping time $\tau \in \{0, 1, \dots, T\}$, let $\cE$ be the event that the following two properties hold simultaneously across all completed Pass-A phases, all completed checkpoints $m \ge m_0$, covering Pass-B initialization at $m = m_0$ and every completed incremental update $m > m_0$, and all policies $\pi \in \Pi$ during Algorithm~\ref{alg:warmup}:
\begin{enumerate}[leftmargin=*,nosep]
  \item \emph{Pass-A duration:} $\frac{19}{20} \le \frac{T_0\tZ(p_{m_0})}{N} \le \frac{21}{20}$, which forces $\tZ(p_{m_0}) > \frac{100}{T}$ whenever $T_0 \le T$.
  \item \emph{Pass-B and incremental martingales:}
  \begin{align*}
  \left|\hG(p_m; \pi) - \frac{T_0}{N}\,G(p_m; \pi)\right| &\;\le\; \frac{1}{10}\,\frac{T_0}{N}\,G(p_m; \pi) + \frac{3}{100}, \\
  \left|\hG(p_m; p_m) - \frac{T_0}{N}\,G(p_m; p_m)\right| &\;\le\; \frac{1}{50}\,\frac{T_0}{N}\,G(p_m; p_m) + \frac{1}{50}.
  \end{align*}
\end{enumerate}
For each $t \ge 1$, let $\cE_{t-1}$ denote the $\cF_{t-1}$-measurable event that Properties~1--2 hold for every Pass-A phase and every checkpoint $m \ge m_0$, both Pass-B initialization and incremental updates, completed strictly before round $t$. Then $\cE \subseteq \cE_{t-1}$ for all $t \ge 1$ and $\P(\cE) \ge 1 - T^{-3}$.
\end{lemma}

\begin{proof}
If $T < N$, then no Pass-A phase can finish within $T$ rounds, zero Pass-B phases or updates execute, and $\cE$ holds deterministically. Assume henceforth that $T \ge N \ge 4000 K\Lambda \ge 8000\Lambda$, where $\Lambda = d + \ln(16 T^4 \ln T) > 7$ for all $T \ge 3$ and $d \ge 0$. Every completed Pass-A phase consumes at least $N \ge 1$ rounds, so deterministically at most $T$ restart blocks can initiate within $T$ rounds, and every completed Pass-A phase satisfies $\alpha T_0 = \frac{T_0}{30 K} \ge \frac{4000\Lambda}{30} > 933 \ge 1$, so $T_{\mathrm{inc}} = \lceil \alpha T_0 \rceil$ satisfies $\frac{\alpha T_0}{T_{\mathrm{inc}}} \le 1$.

\emph{Part~1.} Fix a deterministic restart-block index $b \in [T]$ and let $\tau_b$ be the stopping time immediately preceding restart block $b$'s first round, with $\tau_b \coloneqq \infty$ if block $b$ never initiates. On $\{\tau_b < \infty\} \cap \{\tZ(p_{m_0}) = 0\}$, no Pass-A phase completes almost surely and the claim holds vacuously; condition henceforth on $\cF_{\tau_b}$ with $\tau_b < \infty$ and $\tZ(p_{m_0}) > 0$. In the untruncated i.i.d.\ stream continuing beyond $T$, the stopping time until $N$ mistakes occur satisfies $T_0 \sim \mathrm{NegBin}(N, \tZ(p_{m_0}))$. Standard Chernoff bounds give $\P(|\frac{T_0\tZ(p_{m_0})}{N} - 1| > \frac{1}{20} \mid \cF_{\tau_b}) \le 2 e^{-N / 850} < 2 e^{-\Lambda}$ because $N \ge 8000\Lambda$. Unioning over $b \in [T]$ gives failure probability at most $2 T e^{-\Lambda}$. Whenever $T_0 \le T$, $\frac{T_0\tZ(p_{m_0})}{N} \ge \frac{19}{20}$ implies $\tZ(p_{m_0}) \ge \frac{19}{20}\frac{N}{T} > \frac{100}{T}$.

\emph{Part~2.} Because the inner \textbf{while} guard requires $\eta_{\mathrm{cum}} < \eta_{\max} = \frac{1}{80\beta}$ before each step and $\eta = \frac{1}{240 K\beta} \le \frac{1}{6}\eta_{\max}$ for $K \ge 2$, every checkpoint $m$ inside a restart block satisfies $\eta_{\mathrm{cum}} < \frac{7}{6}\eta_{\max} = \frac{7}{480\beta}$ deterministically. Consequently, the cumulative decay factor satisfies $(1 - \alpha)^{m - m_0} = (1 - 8\beta\eta)^{m - m_0} \ge 1 - 8\beta\eta_{\mathrm{cum}} > 1 - \frac{7}{60} > \frac{4}{5}$ deterministically across the restart block.

Fix any restart-block index $b \in [T]$, let $\tau_{b, A}$ be the stopping time on which Pass~A of restart block $b$ finishes, with $\tau_{b, A} \coloneqq \infty$ if block $b$ never finishes Pass~A, and condition on $\cF_{\tau_{b, A}}$ on the event $\{\tau_{b, A} < \infty\}$, under which $(p_{m_0}, T_0)$ are measurable. Early termination at the $(\cF_t)$-stopping time $\tau \le T$ preserves predictability of the active-round indicator $\{t \le \tau\} \in \cF_{t-1}$ and only shrinks the set of completed phases. Indexing the rounds executed in Pass~B and the inner \textbf{while} loop of restart block $b$ sequentially by $k = 1, 2, \dots$ and setting martingale differences to $0$ after restart block $b$ exits or terminates, dividing \eqref{eq:warmup_inc} by $(1 - \alpha)^{j + 1 - m_0}$ shows that the round-by-round partial sums of $\hG(p_m; \pi) / (1 - \alpha)^{m - m_0}$ and $\hG(p_m; p_m) / (1 - \alpha)^{m - m_0}$ minus their predictable compensators form exact martingales under the shifted filtration $(\cF_{\tau_{b, A} + k})_{k \ge 0}$. Define the cumulative predictable processes $A_n(\pi)$ and $A_{p, n}$ by adding $\frac{1}{N} G(p_{m_0}; \pi)$ and $\frac{1}{N} G(p_{m_0}; p_{m_0})$ on each Pass-B round, adding $\frac{1}{T_{\mathrm{inc}}}\frac{T_0}{N}(\frac{G(p_{j+1}; \pi)}{(1 - \alpha)^{j + 1 - m_0}} - \frac{G(p_j; \pi)}{(1 - \alpha)^{j - m_0}}) \ge 0$ and $\frac{1}{T_{\mathrm{inc}}}\frac{T_0}{N}(\frac{G(p_{j+1}; p_{j+1})}{(1 - \alpha)^{j + 1 - m_0}} - \frac{G(p_j; p_j)}{(1 - \alpha)^{j - m_0}}) \ge 0$ on each incremental-update round of update $j$, and adding $0$ after restart block $b$ exits or terminates, so that $A_n(\pi)$ and $A_{p, n}$ telescope identically to $\frac{T_0}{N}\frac{G(p_m; \pi)}{(1 - \alpha)^{m - m_0}}$ and $\frac{T_0}{N}\frac{G(p_m; p_m)}{(1 - \alpha)^{m - m_0}}$ at every completed checkpoint $m \ge m_0$. By Lemma~\ref{lem:warmup_properties}(1) and~(4), $\frac{\alpha T_0}{T_{\mathrm{inc}}} \le 1$, and $(1 - \alpha)^{j + 1 - m_0} > \frac{4}{5}$:
\begin{itemize}[leftmargin=*,nosep]
  \item For $\hG(p_m; \pi) / (1 - \alpha)^{m - m_0}$: each round's nonnegative increment is at most $B \coloneqq \frac{5}{4}\cdot\frac{404 K}{25 N} = \frac{101 K}{5 N} \le \frac{101}{20000\Lambda}$, so its centered martingale difference is at most $B$ in magnitude and $V_n \le B\,A_n(\pi)$ for all $n \ge 1$. Applying Lemma~\ref{lem:freedman} with $\theta = \frac{1}{10 B}$ and multiplying back by $(1 - \alpha)^{m - m_0} \le 1$ at checkpoint $m$ bounds the $(\frac{1}{2\theta} + \frac{B}{3})\Lambda$ term in \eqref{eq:ville_bennett} by $(5 + \frac{1}{3}) B\Lambda \le \frac{101}{3750} < \frac{3}{100}$, failing across all $b \in [T]$ and $\pi \in \Pi$ with probability at most $2 T e^d e^{-\Lambda}$.
  \item For $\hG(p_m; p_m) / (1 - \alpha)^{m - m_0}$: on Pass-B rounds $q_{p_{m_0}}(a \mid x) W_G(a \mid x) \le D(q_{p_{m_0}}(\cdot \mid x)) \le \frac{101}{100} < \frac{11}{5}$ by \eqref{eq:sp_weight} and Lemma~\ref{lem:warmup_properties}(1), and on incremental-update rounds the weight in \eqref{eq:warmup_inc} is at most $\frac{11}{5}\alpha$ by Lemma~\ref{lem:warmup_properties}(4). Thus each round's nonnegative increment is at most $B_p \coloneqq \frac{11/5}{4/5}\frac{1}{N} = \frac{11}{4 N} \le \frac{11}{32000\Lambda}$, giving $V_n \le B_p A_{p, n}$ for all $n \ge 1$. Applying Lemma~\ref{lem:freedman} with $\theta = \frac{1}{50 B_p}$ and multiplying back by $(1 - \alpha)^{m - m_0} \le 1$ at checkpoint $m$ bounds the $(\frac{1}{2\theta} + \frac{B_p}{3})\Lambda$ term in \eqref{eq:ville_bennett} by $(25 + \frac{1}{3}) B_p\Lambda \le \frac{209}{24000} < \frac{1}{50}$, failing across all $b \in [T]$ with probability at most $2 T e^{-\Lambda}$.
\end{itemize}
Summing all failure probabilities gives $(2 T e^d + 4 T) e^{-\Lambda} \le 6 T e^d e^{-\Lambda} < 16 T e^d (\ln T) e^{-\Lambda} = T^{-3}$ for all $T \ge 3$ and $d \ge 0$.
\end{proof}

\begin{lemma}[Warm-Up Descent, Halting Regret, and Restart-Block Count]
\label{lem:warmup_fw}
Under the setting of Lemma~\ref{lem:warmup_conc}, condition on the event $\cE$. For every update $m \ge m_0$ executed inside the inner \textbf{while} loop of a restart block starting at $p_{m_0}$:
\begin{enumerate}[leftmargin=*,nosep]
  \item The iterate satisfies $\frac{1}{2}\tZ(p_{m_0}) \le G(p_m; p_m)$ and $\tZ(p_m) \le 2\tZ(p_{m_0})$.
  \item If Algorithm~\ref{alg:warmup} halts on Line~\ref{line:warmup_halt} at update $m$, then $\Reg(p_m) \le 2\,L(\pi^*) + \frac{1}{2000 T}$.
  \item Otherwise, the update $p_{m+1} = (1 - \eta)p_m + \eta e_{\pi_m}$ satisfies $\tZ(p_{m+1}) \le 3\tZ(p_{m_0})$,
  \begin{equation}
  \label{eq:warmup_descent}
  \Delta\Phi_m \;\coloneqq\; \Phi(p_m) - \Phi(p_{m+1}) \;\ge\; \frac{7}{100}\,\eta\,G(p_m; p_m) \;\ge\; \frac{1}{15}\,\eta\,\Phi(p_m),
  \end{equation}
  and the positive gradient-jump bound $[G(p_{m+1}; p_{m+1}) - G(p_m; p_m)]_+ \le 30\beta\,\Delta\Phi_m$.
\end{enumerate}
Moreover, Algorithm~\ref{alg:warmup} initiates at most $\order((\ln(KT))^2)$ restart blocks before halting or terminating.
\end{lemma}

\begin{proof}
\emph{Part~1.} At the starting iterate $p_{m_0}$, Lemma~\ref{lem:warmup_conc}(1) gives $\tZ(p_{m_0}) > \frac{100}{T}$, so $\frac{1}{3000 T} < \frac{1}{300000}\tZ(p_{m_0})$. By Lemmas~\ref{lem:warmup_properties}(2) and~\ref{lem:warmup_conc}(1), $\frac{T_0}{N} G(p_{m_0}; p_{m_0}) \in [\frac{7}{10}, \frac{107}{100}]$, and Lemma~\ref{lem:warmup_conc}(2) then gives $\hG(p_{m_0}; p_{m_0}) \in [\frac{66}{100}, \frac{112}{100}]$. Inside the inner \textbf{while} loop, $\hG(p_m; p_m) \in [\frac{17}{20}, \frac{23}{20}]\hG(p_{m_0}; p_{m_0})$, so $\hG(p_m; p_m) \in [\frac{561}{1000}, \frac{1288}{1000}]$. Converting via Lemma~\ref{lem:warmup_conc}(2) yields $\frac{T_0}{N} G(p_m; p_m) \in [\frac{53}{100}, \frac{134}{100}]$. Dividing by $\frac{T_0}{N} \le \frac{21}{20}\tZ(p_{m_0})^{-1}$ gives $G(p_m; p_m) \ge \frac{1}{2}\tZ(p_{m_0})$. For $\tZ(p_m)$, either $\tZ(p_m) < \frac{1}{3 T} < 2\tZ(p_{m_0})$, or $\tZ(p_m) \ge \frac{1}{3 T}$; in the latter case Lemma~\ref{lem:warmup_properties}(2) gives $G(p_m; p_m) \ge \frac{739}{1000}\tZ(p_m)$, and dividing by $\frac{19}{20}\cdot\frac{739}{1000}$ yields $\tZ(p_m) < 2\tZ(p_{m_0})$.

\emph{Part~2.} If Line~\ref{line:warmup_halt} halts at $m$, then $\hG(p_m; \pi^*) \ge \hG(p_m; \pi_m) \ge \frac{7}{10}\hG(p_m; p_m)$. Converting via Lemma~\ref{lem:warmup_conc}(2) and using $\frac{T_0}{N} G(p_m; p_m) \ge \frac{53}{100}$ to absorb the constant deviation $\frac{7}{10}\cdot\frac{1}{50} + \frac{3}{100} = \frac{44}{1000} \le \frac{44}{530}\frac{T_0}{N} G(p_m; p_m)$ yields
\[
\frac{11}{10}\,G(p_m; \pi^*)
\;\ge\;
\left(\frac{7}{10}\cdot\frac{49}{50} - \frac{44}{530}\right) G(p_m; p_m)
\;>\; \frac{3}{5}\,G(p_m; p_m).
\]
Applying $G(p_m; \pi^*) \le L(\pi^*)$ and Lemma~\ref{lem:warmup_properties}(2) gives $\frac{111}{250}\tZ(p_m) - \frac{3}{15000 T} \le \frac{11}{10} L(\pi^*)$, which rearranges via $\tZ(p_m) = \Reg(p_m) + L(\pi^*)$ to $\Reg(p_m) \le \frac{164}{111} L(\pi^*) + \frac{1}{2220 T} \le 2\,L(\pi^*) + \frac{1}{2000 T}$.

\emph{Part~3.} If Line~\ref{line:warmup_halt} does not fire, then $\hG(p_m; \pi_m) < \frac{7}{10}\hG(p_m; p_m)$. Converting via Lemma~\ref{lem:warmup_conc}(2) and absorbing $\frac{44}{1000} \le \frac{44}{530}\frac{T_0}{N} G(p_m; p_m)$ yields $\frac{9}{10} G(p_m; \pi_m) < (\frac{7}{10}\cdot\frac{51}{50} + \frac{44}{530}) G(p_m; p_m) < \frac{4}{5} G(p_m; p_m)$, hence $G(p_m; \pi_m) < \frac{8}{9} G(p_m; p_m)$ and Term~(I) obeys $\eta\inner{\nabla\Phi(p_m)}{p_m - e_{\pi_m}} \ge \frac{1}{9}\eta G(p_m; p_m)$.

For Term~(II), fix any $(x, a)$ with decreasing probability and abbreviate $z \coloneqq q_{p_m}(a \mid x)$ and $y \coloneqq q_{p_{m+1}}(a \mid x) \in [(1 - \eta) z, z]$. Convexity and $F''(u) = \sigma'(u) = \frac{\beta}{\gamma}\sigma(u)(1 - \sigma(u))$ give
\[
D_F(y \| z)
\;\le\; \frac{1}{2}\eta^2 z^2 \sup_{u \in [(1 - \eta)z,\, z]} \sigma'(u)
\;\le\; \frac{1}{2}(\eta\beta)\,\eta \cdot \frac{z}{\gamma}\Big(1 - \sigma\big((1 - \eta)z\big)\Big) \cdot z\sigma(z).
\]
Using $\eta\beta = \frac{1}{240 K} \le \frac{1}{480}$ and $\frac{z}{\gamma}(1 - \sigma((1 - \eta)z)) \le \frac{1}{1 - \eta}\cdot\frac{17}{10} < 2$ from the proof of Lemma~\ref{lem:warmup_properties}(4), multiplying by $\lbar(x, a)$, summing over decreasing actions, and taking $\E_{x \sim \cDx}[\cdot]$ yields $D_\Phi^{\mathrm{down}}(p_{m+1} \| p_m) \le \frac{1}{480}\eta G(p_m; p_m)$.

For Term~(III), only the single action $a = \pi_m(x)$ can increase, by $y - z \le \eta = \frac{\gamma}{30\beta}$. Integrating $\frac{d}{du}\ln\sigma(u) \le \frac{\beta}{\gamma}$ over $[z, y]$ gives $\sigma(y) \le e^{1/30}\sigma(z)$, so $D_F(y \| z) \le (y - z)(e^{1/30} - 1)\sigma(z) \le \frac{1}{25}\eta\sigma(z)$. Multiplying by $\lbar(x, \pi_m(x))$ and taking $\E_{x \sim \cDx}[\cdot]$ gives $D_\Phi^{\mathrm{up}}(p_{m+1} \| p_m) \le \frac{1}{25}\eta G(p_m; \pi_m) \le \frac{8}{225}\eta G(p_m; p_m)$. Substituting Terms~(I)--(III) into \eqref{eq:fw_identity} gives $\Delta\Phi_m \ge (\frac{1}{9} - \frac{1}{480} - \frac{8}{225})\eta G(p_m; p_m) > \frac{7}{100}\eta G(p_m; p_m) \ge \frac{1}{15}\eta\Phi(p_m)$ via Lemma~\ref{lem:warmup_properties}(3), proving \eqref{eq:warmup_descent}.

For the positive gradient jump, only $a = \pi_m(x)$ has $y > z$, where
\[
y\sigma(y) - z\sigma(z)
\;=\; (y - z)\sigma(y) + z\int_z^y \frac{\beta}{\gamma}\sigma(u)\big(1 - \sigma(u)\big)\,du.
\]
Here $(y - z)\sigma(y) \le e^{1/30}\eta\sigma(z) < \frac{11}{10}\eta\sigma(z)$, while $z\frac{\beta}{\gamma}(1 - \sigma(u)) \le u\frac{\beta}{\gamma}(1 - \sigma(u)) \le \frac{17}{10}\beta$ on $u \in [z, y]$ gives $z(\sigma(y) - \sigma(z)) \le \frac{17}{10}\cdot\frac{11}{10}\beta\eta\sigma(z)$. Since $\beta > 14$, their sum is at most $2\beta\eta\sigma(z)$. Multiplying by $\lbar(x, \pi_m(x))$ and taking $\E_x[\cdot]$ gives $[G(p_{m+1}; p_{m+1}) - G(p_m; p_m)]_+ \le 2\beta\eta G(p_m; \pi_m) \le 2\beta\eta G(p_m; p_m)$. First, by \eqref{eq:warmup_descent} this yields $[G(p_{m+1}; p_{m+1}) - G(p_m; p_m)]_+ \le \frac{200}{7}\beta\Delta\Phi_m < 30\beta\Delta\Phi_m$. Second, because $2\beta\eta = \frac{1}{120 K} \le \frac{1}{240}$, we have $G(p_{m+1}; p_{m+1}) \le \frac{241}{240} G(p_m; p_m) \le \frac{241}{240}\cdot\frac{101}{100}\tZ(p_m)$, so Lemma~\ref{lem:warmup_properties}(2) and Part~1 yield $\tZ(p_{m+1}) \le \frac{50}{37}\cdot\frac{241}{240}\cdot\frac{101}{100}\cdot 2\tZ(p_{m_0}) + \frac{50}{37\cdot 3000 T} < 3\tZ(p_{m_0})$.

\emph{Restart-block count.} Let $m_{\mathrm{end}} \le M$ be the total number of completed updates. Every completed non-halting restart block starts at some index $m_0$ with $\eta_{\mathrm{cum}} = 0$ and $\hG(p_{m_0}; p_{m_0}) \in [\frac{17}{20}, \frac{23}{20}]\hG(p_{m_0}; p_{m_0})$, executes at least one update, and exits at some index $m_1 > m_0$ either via $\eta_{\mathrm{cum}} \ge \eta_{\max}$, via $\hG(p_{m_1}; p_{m_1}) \notin [\frac{17}{20}, \frac{23}{20}]\hG(p_{m_0}; p_{m_0})$, or upon hitting $m_1 = M$. Set aside the single restart block containing $m = m_{\mathrm{end}} - 1$ when $m_{\mathrm{end}} \ge 1$ and at most one halting or terminated restart block:
\begin{itemize}[leftmargin=*,nosep]
  \item \emph{Step-budget exits, $\eta_{\mathrm{cum}} \ge \eta_{\max} = \frac{1}{80\beta}$:} Since $m_{\mathrm{end}} \le M = \lceil\frac{15}{\eta}\ln(10\beta T)\rceil$, we have $\sum_{m=0}^{m_{\mathrm{end}}-1}\eta \le 15\ln(10\beta T) + \eta = \order(\ln(KT))$, so at most $\order(\beta\ln(KT)) = \order((\ln(KT))^2)$ such exits occur.
  \item \emph{Calibration-drift exits, $\hG(p_{m_1}; p_{m_1}) \notin [\frac{17}{20}, \frac{23}{20}]\hG(p_{m_0}; p_{m_0})$:} For every non-excluded exit, $m_1 \le m_{\mathrm{end}} - 1$ and $m_{\mathrm{end}} \ge 2$. On $\cE$, Lemma~\ref{lem:warmup_conc}(2) and $\frac{T_0}{N} G(p_{m_0}; p_{m_0}) \ge \frac{7}{10}$ bound the estimation error of $\hG(p_m; p_m)$ by $\frac{1}{50}\frac{T_0}{N} G(p_m; p_m) + \frac{1}{35}\frac{T_0}{N} G(p_{m_0}; p_{m_0})$, forcing $G(p_{m_1}; p_{m_1}) / G(p_{m_0}; p_{m_0})$ outside $(\frac{98}{100}, \frac{102}{100})$. Meanwhile, every $m \le m_{\mathrm{end}} - 2$ satisfies $\Phi(p_{m+1}) \ge \Phi(p_{m_{\mathrm{end}}-1}) \ge \Delta\Phi_{m_{\mathrm{end}}-1} \ge \frac{7}{100}\eta\cdot\frac{1}{2}\cdot\frac{100}{T} = \frac{7}{480 K\beta T}$, so Part~3 and \eqref{eq:sp_potential_sandwich} give
  \begin{align*}
  \sum_{m=0}^{m_{\mathrm{end}}-2} \frac{\big[G(p_{m+1}; p_{m+1}) - G(p_m; p_m)\big]_+}{G(p_m; p_m)}
  &\;\le\;
  30\beta\sum_{m=0}^{m_{\mathrm{end}}-2} \frac{\Delta\Phi_m}{\Phi(p_m)} \\
  &\;\le\;
  30\beta\ln\!\left(\frac{\Phi(p_0)}{\Phi(p_{m_{\mathrm{end}}-1})}\right)
  \;=\;
  \order\big((\ln(K T))^2\big).
  \end{align*}
  Using $[\ln(G(p_{m+1}; p_{m+1}) / G(p_m; p_m))]_+ \le [G(p_{m+1}; p_{m+1}) - G(p_m; p_m)]_+ / G(p_m; p_m)$ and telescoping the negative log-changes via $G(p_0; p_0) \le 1$ and $G(p_{m_{\mathrm{end}}-1}; p_{m_{\mathrm{end}}-1}) \ge \frac{50}{T}$ bounds the total variation $\sum_{m=0}^{m_{\mathrm{end}}-2}|\ln G(p_{m+1}; p_{m+1}) - \ln G(p_m; p_m)|$ by $\order((\ln(KT))^2)$, capping drift exits at $\order((\ln(KT))^2)$.
\end{itemize}
Summing both exit types bounds the total number of restart blocks by $\order((\ln(KT))^2)$.
\end{proof}

\begin{proof}[Proof of Proposition~\ref{prop:warmup}]
Fix $K \ge 2$ and $T \ge 3$, and let $\cE, \cE_{t-1}$ be the events of Lemma~\ref{lem:warmup_conc} with $\P(\cE^c) \le T^{-3}$. Define the $(\cF_t)$-stopping time $\tau' \coloneqq \min(\tau,\, \inf\{t \ge 1 : \cE_t\text{ fails}\})$, so $\{t \le \tau'\} = \{t \le \tau\} \cap \cE_{t-1}$ is $\cF_{t-1}$-measurable. Writing $q_t$ for the $\cF_{t-1}$-measurable playing rule on round $t$, Optional Stopping yields $\E[\Reg_\tau] \le \E[\sum_{t=1}^{\tau'}(L(q_t) - L(\pi^*))] + T^{-2}$. Every claim in Lemma~\ref{lem:warmup_fw} uses Lemma~\ref{lem:warmup_conc} only on phases and checkpoints completed strictly before the current round, so all conclusions of Lemma~\ref{lem:warmup_fw} hold pathwise up to $\tau'$, with at most $J = \order((\ln(KT))^2)$ completed restart blocks and at most one final interrupted restart block, treating any phase completing on round $\tau'$ as the final interrupted phase. Let $m_{\mathrm{end}} \le M$ denote the total number of completed updates up to $\tau'$. Partition the rounds $t \le \tau'$ into three groups:
\begin{itemize}[leftmargin=*,nosep]
  \item \emph{Pass-A and Pass-B rounds:} Because the indicator of playing a Pass-A round at $t \le \tau'$ is $\cF_{t-1}$-measurable and each restart block observes at most $N$ mistakes in Pass~A deterministically, Optional Stopping bounds the expected excess regret from all Pass-A rounds up to $\tau'$ by $(J + 1) N$. Whenever Pass~B executes inside a restart block up to $\tau'$, its Pass~A completed strictly earlier, so Lemma~\ref{lem:warmup_conc}(1) holds pathwise and Pass~B plays $\pplay(p_{m_0})$ for at most $T_0 \le \frac{21}{20}\frac{N}{\tZ(p_{m_0})}$ rounds, contributing at most $T_0\tZ(p_{m_0}) \le \frac{21}{20} N$ pathwise per restart block. Summing over at most $J + 1$ restart blocks yields $\order(J N) = \order(K\Lambda(\ln(KT))^2)$.
  \item \emph{Incremental sample-update rounds:} Recalling $\Reg(q) = L(q) - L(\pi^*)$ from Section~\ref{subsec:warmup_motivation}, taking expected loss in \eqref{eq:qinc_warmup} and subtracting $L(\pi^*)$ gives $\alpha\,\Reg(q_{\mathrm{inc}, j}) = (\tZ(p_{j+1}) - \tZ(p_j)) + \alpha\,\Reg(p_j)$. Since $\alpha = 8\beta\eta$ and $0 \le T_{\mathrm{inc}} - \alpha T_0 < 1$, every completed update $j$ obeys $T_{\mathrm{inc}}\Reg(q_{\mathrm{inc}, j}) \le T_0(\tZ(p_{j+1}) - \tZ(p_j)) + 8\beta\eta T_0\Reg(p_j) + 1$. Any restart block with $m_1 = m_0$ has no completed incremental updates. For any restart block running from start index $m_0$ to exit index $m_1 > m_0$, summing across $j = m_0, \dots, m_1 - 1$ telescopes the first term to $T_0(\tZ(p_{m_1}) - \tZ(p_{m_0})) \le 2 T_0\tZ(p_{m_0})$ via Lemma~\ref{lem:warmup_fw}(3), while Lemma~\ref{lem:warmup_fw}(1) and $\sum_{j=m_0}^{m_1-1}\eta < \frac{7}{6}\eta_{\max} = \frac{7}{480\beta}$ bound the second term by $8\beta\cdot\frac{7}{480\beta}\cdot 2 T_0\tZ(p_{m_0}) < T_0\tZ(p_{m_0})$. Hence each restart block contributes at most $3 T_0\tZ(p_{m_0}) + (m_1 - m_0) \le 4 N + (m_1 - m_0)$ pathwise in incremental updates. A single final incremental update at index $m_{\mathrm{last}}$ interrupted after $T' \le T_{\mathrm{inc}}$ rounds similarly incurs at most $T_0[\tZ(p_{m_{\mathrm{last}} + 1}) - \tZ(p_{m_{\mathrm{last}}})]_+ + 8\beta\eta T_0[\Reg(p_{m_{\mathrm{last}}})]_+ + 1 \le 4 N + 1$. Summing over all restart blocks and using $m_{\mathrm{end}} \le M = \order(K(\ln(KT))^2)$ yields $\order(J N + M) = \order(K\Lambda(\ln(KT))^2)$.
  \item \emph{Halted rounds:} If Algorithm~\ref{alg:warmup} halts on Line~\ref{line:warmup_halt}, Lemma~\ref{lem:warmup_fw}(2) gives $L(q_t) - L(\pi^*) \le 2 L(\pi^*) + \frac{1}{2000 T}$. If instead all $M = \lceil\frac{15}{\eta}\ln(10\beta T)\rceil$ updates complete, Lemma~\ref{lem:warmup_fw}(3) and $\Phi(p_0) \le 1$ give $\Phi(p_M) \le (1 - \frac{\eta}{15})^M < \frac{1}{10\beta T}$, so Lemma~\ref{lem:warmup_properties}(3) yields $\tZ(p_M) < \frac{6}{10 T} + \frac{1}{2000 T} < \frac{1}{T}$. By Optional Stopping, all halted rounds contribute at most $2\,\E[\hat{L}^*_\tau] + 1$.
\end{itemize}
Summing these three bounds and noting $\Lambda = d + \ln(16 T^4 \ln T) = \order(d + \ln T)$ and $T^{-2} < 1$ proves the regret bound. Finally, because both \textbf{while} loops guard $m < M$ before Line~\ref{line:warmup_ocsc}, every call to $\Ocsc$ on Line~\ref{line:warmup_ocsc} either halts Algorithm~\ref{alg:warmup} forever, terminates during the subsequent incremental update, or increments $m \leftarrow m + 1$ from $0$ up to $M$, so at most $M = \order(K(\ln(KT))^2)$ nonnegative weighted calls to $\Ocsc$ occur deterministically.
\end{proof}

\section{Proof of Theorem~\ref{thm:fixed_gamma} and Corollary~\ref{cor:known_params}}
\label{sec:proof_fixed_gamma}

Fix $K \ge 2$, horizon $T \ge 3$, threshold $\gamma \in (0, \frac{1}{50 K}]$, and an $\cF_0$-measurable initial policy mixture $p_0 \in \Delta(\Pi)$, with the parameters of Table~\ref{tab:main_params}. Mirroring Appendix~\ref{app:warmup_proof}, we prove Theorem~\ref{thm:fixed_gamma} in four steps, invoking the analytic lemmas and high-probability hyperbolic-damping bounds of Appendix~\ref{sec:lemmas}:
\begin{enumerate}[leftmargin=*,nosep]
  \item \emph{Step~1, concentration in Lemma~\ref{lem:main_conc}:} establishes high-probability bounds across Pass~A, Pass~B, and the incremental martingales.
  \item \emph{Step~2, descent in Lemma~\ref{lem:main_layers_descent}:} proves monotone descent $\Delta\Phi_m \ge \frac{3}{25}\,\eta s_r\tZ(p_{m_0})$ for $\Delta\Phi_m = \Phi(p_m) - \Phi(p_{m+1})$, the positive gradient-jump bound $[G(p_{m+1}; p_{m+1}) - G(p_m; p_m)]_+ \le 49\beta\Delta\Phi_m$, and total step size $\order(\ln(2 K T / \gamma))$.
  \item \emph{Step~3, restart-block count in Lemma~\ref{lem:main_outer_steps}:} shows that a scale-$s_r$ stall forces the scale index $r$ to advance strictly and bounds the total number of restart blocks by $\order((\ln(2 K T / \gamma))^3)$.
  \item \emph{Step~4, Theorem~\ref{thm:fixed_gamma} assembly:} sums regret across halted, Pass-A/Pass-B, and incremental rounds via Optional Stopping and bounds expected calls to $\Ocsc$.
\end{enumerate}

First record the basic parameter inequalities from Table~\ref{tab:main_params} used throughout Appendices~\ref{sec:proof_fixed_gamma}--\ref{sec:lemmas}:
\begin{itemize}[leftmargin=*,nosep]
  \item Since $K \ge 2$, $T \ge 3$, and $\gamma \le \frac{1}{50 K} \le \frac{1}{100}$, we have $\ln(2 K T / \gamma) \ge \ln 1200 > 7$, $\beta = 2\ln(10 T / \gamma) + 6 \ge 2\ln 3000 + 6 > 22$, and $e^{-\beta / 2} = \frac{\gamma}{10 e^3 T} < \frac{\gamma}{200 T} \le \frac{1}{60000}$.
  \item Because $\frac{4}{3 K\gamma} \ge \frac{200}{3}$, the grid size $R = \lceil\log_{4/3}(\frac{4}{3 K\gamma})\rceil$ satisfies $R \ge 15$ and $\kappa_s = (\frac{4}{3 K\gamma})^{1/R} \in (\frac{5}{4}, \frac{4}{3}]$, so $s_{r-1} = \kappa_s s_r \le \frac{4}{3} s_r$ and $N(s_0) < N(s_1) < \dots < N(s_R)$ strictly.
  \item Because $\gamma \le \frac{1}{100}$, we have $\eta = \frac{\gamma}{50\beta} \le \frac{1}{5000\beta} < \frac{1}{16}\eta_{\max}$ for $\eta_{\max} = \frac{1}{300\beta}$, so $\eta_{\mathrm{cum}} < \eta_{\max} + \eta < \frac{17}{16}\eta_{\max} < 2\eta_{\max} = \frac{1}{150\beta}$ at every checkpoint inside a restart block.
\end{itemize}

\subsection{Step 1: High-Probability Concentration Event \texorpdfstring{$\cE$}{E}}

To state the concentration bounds compactly, write for any policy $\pi \in \Pi$
\begin{align*}
\widehat{U}_A(p_{m_0}; \pi) &\;\coloneqq\; \hG_A(p_{m_0}; \pi) + \lambda_A\widehat{Q}_A(p_{m_0}; \pi), &
U_A(p_{m_0}; \pi) &\;\coloneqq\; G(p_{m_0}; \pi) + \lambda_A Q(p_{m_0}; \pi), \\
\widehat{U}_B(p_m; \pi) &\;\coloneqq\; \hG(p_m; \pi) + \lambda_B\widehat{Q}(p_m; \pi), &
U_B(p_m; \pi) &\;\coloneqq\; G(p_m; \pi) + \lambda_B\overline{Q}(p_m; \pi).
\end{align*}

\begin{lemma}[High-Probability Concentration Event $\cE$]
\label{lem:main_conc}
For any $K \ge 2$, horizon $T \ge 3$, general agnostic i.i.d.\ instance, threshold $\gamma \in (0, \frac{1}{50 K}]$, $\cF_0$-measurable $p_0 \in \Delta(\Pi)$, and $(\cF_t)$-stopping time $\tau \in \{0, 1, \dots, T\}$, let $\cE$ be the event that the following three properties hold simultaneously across all completed Pass-A scales $s_r \in [K\gamma, \frac{4}{3}]$, all completed checkpoints $m \ge m_0$, covering Pass-B initialization at $m = m_0$ and each completed incremental update $m > m_0$, and all policies $\pi \in \Pi$ during Algorithm~\ref{alg:main_fixed_gamma}:
\begin{enumerate}[leftmargin=*,nosep]
  \item \emph{Pass-A estimators:}
  \begin{align*}
  \left|\widehat{U}_A(p_{m_0}; \pi) - \frac{U_A(p_{m_0}; \pi)}{\tZ(p_{m_0})}\right|
  &\;\le\; \frac{3}{50}\,\frac{Q(p_{m_0}; \pi)}{\tZ(p_{m_0})} + \frac{3}{200}\,s_r, \\
  \left|\hG_A(p_{m_0}; p_{m_0}) - \frac{G(p_{m_0}; p_{m_0})}{\tZ(p_{m_0})}\right|
  &\;\le\; \frac{1}{125}\,s_r, \\
  \left|\hfhyp(p_{m_0}) - \fhyp(p_{m_0})\right|
  &\;\le\; \frac{1}{20}\,\fhyp(p_{m_0}) + \frac{1}{1000}\,s_r.
  \end{align*}
  \item \emph{Pass-A duration:} Letting $T_0$ denote the elapsed Pass-A rounds upon completing scale $s_r$, $\frac{49}{50} \le \frac{T_0\tZ(p_{m_0})}{N(s_r)} \le \frac{51}{50}$, which forces $\tZ(p_{m_0}) \ge 1/T$ whenever $T_0 \le T$.
  \item \emph{Pass-B and incremental martingales:}
  \begin{align*}
  \left|\widehat{U}_B(p_m; \pi) - \frac{T_0}{N(s_r)}\,U_B(p_m; \pi)\right|
  &\;\le\; \frac{3}{50}\,\frac{T_0}{N(s_r)}\,\overline{Q}(p_m; \pi) + \frac{1}{100}\,s_r, \\
  \left|\hG(p_m; p_m) - \frac{T_0}{N(s_r)}\,G(p_m; p_m)\right|
  &\;\le\; \min\!\left(\frac{s_r}{70},\; \frac{1}{90}\right)\frac{T_0}{N(s_r)}\,G(p_m; p_m) + \min\!\left(\frac{2}{125}\,s_r,\; \frac{3}{500}\right).
  \end{align*}
\end{enumerate}
For each $t \ge 1$, let $\cE_{t-1}$ denote the $\cF_{t-1}$-measurable event that Properties~1--3 hold for every Pass-A scale and checkpoint completed strictly before round $t$. Then $\cE \subseteq \cE_{t-1}$ for all $t \ge 1$ and $\P(\cE) \ge 1 - T^{-3}$.
\end{lemma}

\begin{proof}
If $T < N(s_0)$, then because each round yields at most one mistake, no Pass-A scale can finish within $T$ rounds, zero Pass-B phases or updates execute, and $\cE$ holds deterministically. Assume henceforth that $T \ge N(s_0) \ge \frac{C_0\Lambda}{\gamma s_0} \ge 225000\Lambda$, where $C_0 = 3000$, $s_0 = \frac{4}{3}$, $\gamma \le \frac{1}{100}$, and $\Lambda = d + \ln(16 T^4 \ln T)$. Iterating $T \ge 225000\ln(16 T^4 \ln T)$ yields $T > 10^7$ and $\Lambda > 67$ for all $d \ge 0$. Consequently, whenever Pass~A finishes any scale $s_r \le s_0$ within horizon $T$, deterministically $N(s_r) \le T_0 \le T$ and $\alpha T_0 = \frac{3}{25}\gamma T_0 \ge \frac{3}{25}\cdot\frac{C_0\Lambda}{s_0} = 270\Lambda > 18000 \ge 1$, so $T_{\mathrm{inc}} = \lceil \alpha T_0 \rceil$ obeys $\frac{\alpha T_0}{T_{\mathrm{inc}}} \le 1$. We verify each part via Lemma~\ref{lem:freedman} and a union bound with $|\Pi| \le e^d$:
\begin{enumerate}[leftmargin=*,nosep]
  \item \emph{Pass~A:} Any restart block that completes at least one Pass-A scale must complete scale $r = 0$, consuming at least $N(s_0) \ge \frac{2250\Lambda}{\gamma}$ rounds, so deterministically at most $B_{\max} \coloneqq \lfloor T / N(s_0)\rfloor$ restart blocks can complete any Pass-A scale within $T$ rounds. Since $\gamma \le \frac{1}{100}$ and $\Lambda > 67$, the deterministic number of pairs $(b, r) \in \{1, \dots, B_{\max}\} \times \{0, \dots, R\}$ obeys $B_{\max}(R + 1) \le \frac{\gamma T}{2250\Lambda}(\lceil\log_{4/3}(\frac{2}{3\gamma})\rceil + 1) < T$. For each pair $(b, r)$, let $\tau_b$ be the stopping time immediately preceding restart block $b$'s first round, with $\tau_b \coloneqq \infty$ if block $b$ never initiates. On $\{\tau_b < \infty\} \cap \{\tZ(p_{m_0}) = 0\}$, no Pass-A scale completes almost surely and the claim holds vacuously; condition henceforth on $\cF_{\tau_b}$ with $\tau_b < \infty$ and $\tZ(p_{m_0}) > 0$, under which $p_{m_0}$ and $\tZ(p_{m_0})$ are fixed, and the first $N(s_r)$ observed mistakes along the Pass-A stream, extended by independent i.i.d.\ draws from $\tilde{\mu}_{p_{m_0}}$ if the phase terminates earlier, are i.i.d.\ draws from $\tilde{\mu}_{p_{m_0}}$. By Lemma~\ref{lem:denom}, $W_Q(a_i \mid x_i) \le W_G(a_i \mid x_i) < \frac{1}{\gamma}$, so each centered summand of $\widehat{U}_A(p_{m_0}; \pi)$ has magnitude at most $B_A \coloneqq \frac{3}{2\gamma N(s_r)}$, and under $\tilde{\mu}_{p_{m_0}}$ the identity $W_G(a \mid x)^2\pplay(p_{m_0})(a \mid x) \le \frac{1}{\gamma} v(q_{p_{m_0}}(a \mid x))$ bounds the predictable quadratic variation by $\frac{9}{4\gamma N(s_r)}\frac{Q(p_{m_0}; \pi)}{\tZ(p_{m_0})}$. Applying Lemma~\ref{lem:freedman} with $\theta = \frac{3/50}{9 / (4\gamma N(s_r))} = \frac{2\gamma N(s_r)}{75}$ and $\frac{\Lambda}{\gamma N(s_r)} \le \frac{s_r}{3000}$ bounds the $(\frac{1}{2\theta} + \frac{B_A}{3})\Lambda$ term in \eqref{eq:ville_bennett} by $(\frac{75}{4} + \frac{1}{2})\frac{s_r}{3000} < \frac{3}{200}\,s_r$, failing across all pairs $(b, r)$ and $\pi \in \Pi$ with probability at most $2 B_{\max}(R + 1) e^d e^{-\Lambda} < 2 T e^d e^{-\Lambda}$.

  For $\hG_A(p_{m_0}; p_{m_0})$, outside the failure event of Part~2 below, if $\tZ(p_{m_0}) < 1/T$ then Pass~A does not finish within $T$ rounds and the bound holds vacuously on completed scales. If $\tZ(p_{m_0}) \ge 1/T$, set $Y_i \coloneqq 1 - q_{p_{m_0}}(a_i \mid x_i) W_G(a_i \mid x_i) \in (0, 1]$; by Lemma~\ref{lem:bregman}(1), $\E[Y_i] = 1 - \frac{G(p_{m_0}; p_{m_0})}{\tZ(p_{m_0})} \le \frac{3}{50} + \frac{K\gamma}{4} T e^{-\beta/2} < \frac{601}{10000}$. Applying Lemma~\ref{lem:freedman} to $\frac{1}{N(s_r)}\sum_{i=1}^{N(s_r)}(Y_i - \E[Y_i])$ with $B_{A, p} \coloneqq \frac{1}{N(s_r)} \le \frac{\gamma s_r}{3000\Lambda}$, $V_{N(s_r)} \le B_{A, p}\,\E[Y_i]$, and $\theta = \frac{s_r}{25 B_{A, p}}$, using $\gamma \le \frac{s_r}{2}$ and $\gamma \le \frac{1}{100}$, yields error at most
  \[
  \frac{s_r}{25}\cdot\frac{601}{10000} + \left(\frac{25}{2 s_r} + \frac{1}{3}\right)\frac{\gamma s_r}{3000}
  \;\le\;
  \left(\frac{601}{250000} + \frac{\frac{25}{4} + \frac{1}{300}}{3000}\right) s_r
  \;<\; \frac{1}{125}\,s_r,
  \]
  failing across all pairs $(b, r)$ with probability at most $2 B_{\max}(R + 1) e^{-\Lambda} < 2 T e^{-\Lambda}$. For $\hfhyp(p_{m_0})$, each summand $\frac{\gamma}{\max(q_{p_{m_0}}(a_i \mid x_i), \gamma)}$ lies in $[0, 1]$ with mean $\fhyp(p_{m_0})$ and second moment at most $\fhyp(p_{m_0})$. Applying Lemma~\ref{lem:freedman} with $B_{\mathrm{hyp}} \coloneqq \frac{1}{N(s_r)}$, $V_{N(s_r)} \le B_{\mathrm{hyp}}\,\fhyp(p_{m_0})$, and $\theta = \frac{1}{20 B_{\mathrm{hyp}}}$ bounds the $(\frac{1}{2\theta} + \frac{B_{\mathrm{hyp}}}{3})\Lambda$ term in \eqref{eq:ville_bennett} by $(10 + \frac{1}{3})\frac{\gamma s_r}{3000} \le \frac{31}{900000} s_r < \frac{1}{1000} s_r$, failing across all pairs $(b, r)$ with probability at most $2 B_{\max}(R + 1) e^{-\Lambda} < 2 T e^{-\Lambda}$.

  \item \emph{Pass-A duration:} For each pair $(b, r) \in \{1, \dots, B_{\max}\} \times \{0, \dots, R\}$ on $\{\tau_b < \infty\}$, no Pass-A scale completes almost surely when $\tZ(p_{m_0}) = 0$; on $\{\tZ(p_{m_0}) > 0\}$, the coupled stopping time until $N(s_r)$ mistakes occur along the i.i.d.\ stream obeys $T_0 \sim \mathrm{NegBin}(N(s_r), \tZ(p_{m_0}))$ conditionally on $\cF_{\tau_b}$, with $N(s_r) \ge 225000\Lambda$. Standard Chernoff bounds give $\P(|\frac{T_0\tZ(p_{m_0})}{N(s_r)} - 1| > \frac{1}{50} \mid \cF_{\tau_b}) \le 2 e^{-N(s_r) / 5100} < 2 e^{-\Lambda}$ per pair, totaling at most $2 B_{\max}(R + 1) e^{-\Lambda} < 2 T e^{-\Lambda}$. Whenever $T_0 \le T$, this forces $\tZ(p_{m_0}) \ge \frac{49}{50} N(s_r) / T \ge 1/T$.

  \item \emph{Pass-B and incremental martingales:} Because the update loop checks $\eta_{\mathrm{cum}} < \eta_{\max} = \frac{1}{300\beta}$ before each update and $\eta < \frac{1}{16}\eta_{\max}$ deterministically, every checkpoint $m$ inside a restart block satisfies $\eta_{\mathrm{cum}} = (m - m_0)\eta < \frac{17}{16}\eta_{\max} = \frac{17}{4800\beta}$ deterministically. Hence for every update index $j \ge m_0$ in the block, the cumulative decay obeys $(1 - \alpha)^{j + 1 - m_0} = (1 - 6\beta\eta)^{j + 1 - m_0} \ge 1 - 6\beta\eta_{\mathrm{cum}} > 1 - \frac{17}{800} > \frac{24}{25}$ deterministically across the restart block.

  Fix any restart-block index $b \in [T]$ reaching Pass~B; at most $T$ restart blocks can reach Pass~B because each consumes $T_0 \ge 1$ rounds. Let $\tau_{b, A}$ be the stopping time on which Pass~A of restart block $b$ breaks to Pass~B, with $\tau_{b, A} \coloneqq \infty$ if block $b$ never reaches Pass~B, and condition on $\cF_{\tau_{b, A}}$ on the event $\{\tau_{b, A} < \infty\}$, under which $(p_{m_0}, s_r, T_0)$ are measurable. Early termination at $\tau \le T$ preserves predictability of $\{t \le \tau\} \in \cF_{t-1}$ and only shrinks the set of completed phases. Indexing the fresh rounds executed in Pass~B and the update loop of restart block $b$ sequentially by $k = 1, 2, \dots$ and setting martingale differences to $0$ after restart block $b$ exits or terminates, dividing \eqref{eq:inc_est_update} at each update $j \ge m_0$ by $(1 - \alpha)^{j + 1 - m_0}$ shows that the round-by-round partial sums of $\widehat{U}_B(p_m; \pi) / (1 - \alpha)^{m - m_0}$ and $\hG(p_m; p_m) / (1 - \alpha)^{m - m_0}$ minus their compensators form exact martingales under $(\cF_{\tau_{b, A} + k})_{k \ge 0}$. For every $n \ge 0$, define the cumulative predictable processes $A_{B, n}(\pi)$ and $A_{p, n}$ by adding $\frac{1}{N(s_r)}\overline{Q}(p_{m_0}; \pi)$ and $\frac{1}{N(s_r)} G(p_{m_0}; p_{m_0})$ on each Pass-B round, adding $\frac{1}{T_{\mathrm{inc}}}\frac{T_0}{N(s_r)}(\frac{\overline{Q}(p_{j+1}; \pi)}{(1 - \alpha)^{j + 1 - m_0}} - \frac{\overline{Q}(p_j; \pi)}{(1 - \alpha)^{j - m_0}}) \ge 0$ and $\frac{1}{T_{\mathrm{inc}}}\frac{T_0}{N(s_r)}(\frac{G(p_{j+1}; p_{j+1})}{(1 - \alpha)^{j + 1 - m_0}} - \frac{G(p_j; p_j)}{(1 - \alpha)^{j - m_0}}) \ge 0$ on each incremental-update round of update $j$, and adding $0$ after restart block $b$ exits or terminates, so that $A_{B, n}(\pi)$ and $A_{p, n}$ telescope identically to $\frac{T_0}{N(s_r)}\frac{\overline{Q}(p_m; \pi)}{(1 - \alpha)^{m - m_0}}$ and $\frac{T_0}{N(s_r)}\frac{G(p_m; p_m)}{(1 - \alpha)^{m - m_0}}$ at every checkpoint $m \ge m_0$.

  By Lemma~\ref{lem:denom}, Lemma~\ref{lem:inc_stall}(1), $\frac{\alpha T_0}{T_{\mathrm{inc}}} \le 1$, and $(1 - \alpha)^{j + 1 - m_0} > \frac{24}{25}$:
  \begin{itemize}[leftmargin=*,nosep]
    \item For $\widehat{U}_B(p_m; \pi) / (1 - \alpha)^{m - m_0}$: since $1 + \lambda_B = \frac{5}{4}$ and the incremental weight for $\hG$ in \eqref{eq:inc_est_update} is at most $\frac{2\alpha}{\max(q_{p_{j+1}}(a \mid x), \gamma)}$, each round's nonnegative increment is at most $B_U \coloneqq \frac{25}{24}\cdot\frac{5}{4}\cdot\frac{2}{\gamma N(s_r)} = \frac{125}{48\gamma N(s_r)}$, and its conditional second moment is at most $\frac{25}{24}\cdot(\frac{5}{4})^2\cdot\frac{2}{\gamma N(s_r)} = \frac{625}{192\gamma N(s_r)}$ times the round's increment of $A_{B, n}(\pi)$, giving $V_n \le \frac{625}{192\gamma N(s_r)} A_{B, n}(\pi)$ for all $n \ge 1$. Applying Lemma~\ref{lem:freedman} with $\theta = \frac{3/50}{625 / (192\gamma N(s_r))}$ and $\frac{\Lambda}{\gamma N(s_r)} \le \frac{s_r}{3000}$, and multiplying back by $(1 - \alpha)^{m - m_0} \le 1$ at checkpoint $m$, bounds the $(\frac{1}{2\theta} + \frac{B_U}{3})\Lambda$ term in \eqref{eq:ville_bennett} by $(\frac{625/192}{3/25} + \frac{125}{144})\frac{s_r}{3000} = \frac{16125}{1728000}\,s_r < \frac{1}{100}\,s_r$, failing with probability at most $2 T e^d e^{-\Lambda}$.
    \item For $\hG(p_m; p_m) / (1 - \alpha)^{m - m_0}$: Pass-B rounds have weights bounded by $D(q_{p_{m_0}}(\cdot \mid x)) < 1$ and incremental rounds have weights at most $2\alpha$ by Lemma~\ref{lem:inc_stall}(1), so each round's nonnegative increment is at most $B_p \coloneqq \frac{25}{24}\cdot\frac{2}{N(s_r)} = \frac{25}{12 N(s_r)} \le \frac{\gamma s_r}{1440\Lambda}$ and $V_n \le B_p A_{p, n}$ for all $n \ge 1$. Applying Lemma~\ref{lem:freedman} under $(\cF_{\tau_{b, A} + k})_{k \ge 0}$ with the $\cF_{\tau_{b, A}}$-measurable scalar $\theta = w_p / B_p$ where $w_p \coloneqq \min(\frac{s_r}{70}, \frac{1}{90})$, and multiplying back by $(1 - \alpha)^{m - m_0} \le 1$ at checkpoint $m$, bounds the $(\frac{1}{2\theta} + \frac{B_p}{3})\Lambda$ term in \eqref{eq:ville_bennett} by $(\frac{1}{2 w_p} + \frac{1}{3})\frac{\gamma s_r}{1440}$. Since $\gamma \le \min(\frac{s_r}{2}, \frac{1}{100})$ and $s_r \le \frac{4}{3}$, we have $\frac{\gamma s_r}{w_p} \le \min(35 s_r, \frac{6}{5})$, so this term is at most $\min((\frac{35}{2} + \frac{1}{300})\frac{s_r}{1440},\, (\frac{3}{5} + \frac{4}{900})\frac{1}{1440}) < \min(\frac{2}{125} s_r, \frac{3}{500})$, failing with probability at most $2 T e^{-\Lambda}$.
  \end{itemize}
\end{enumerate}
Summing all failure probabilities gives $(4 T e^d + 8 T) e^{-\Lambda} \le 12 T e^d e^{-\Lambda} < 16 T e^d (\ln T) e^{-\Lambda} = T^{-3}$ for all $T \ge 3$ and $d \ge 0$. Measurability of $\cE_{t-1}$ and $\cE \subseteq \cE_{t-1}$ follow immediately by definition.
\end{proof}

\subsection{Step 2: Descent and Contraction Across Updates}

Mirroring Lemma~\ref{lem:warmup_fw} of Appendix~\ref{app:warmup_proof}, the next lemma uses the fixed small step size $\eta = \frac{\gamma}{50\beta}$ to bound both Term~(II) and Term~(III) of \eqref{eq:fw_identity}, yielding monotone descent, the positive gradient-jump bound, and total step size $\order(\ln(2 K T / \gamma))$.

\begin{lemma}[Restart-Block Descent and Total Updates]
\label{lem:main_layers_descent}
Under the setting of Lemma~\ref{lem:main_conc}, condition on the event $\cE$. Consider any restart block starting at $p_{m_0}$ with active scale $s_r \in [K\gamma, \frac{4}{3}]$ for which Pass~A's hyperbolic-damping check on Line~\ref{line:passA_hyp_if} of Algorithm~\ref{alg:main_fixed_gamma} did not halt. For every iterate $p_m$ with $m \ge m_0$ entering the body of the \textbf{while} loop of this restart block:
\begin{enumerate}[leftmargin=*,nosep]
  \item The iterate satisfies $\frac{T_0}{N(s_r)} G(p_{m_0}; p_{m_0}) \in [\frac{921}{1000}, \frac{102}{100}]$, $\frac{T_0}{N(s_r)} G(p_m; p_m) \in [\frac{842}{1000}, \frac{1109}{1000}]$,
  \begin{align}
  \label{eq:macro_Z_bounds}
  \frac{82}{100}\,\tZ(p_{m_0}) &\;\le\; G(p_m; p_m) \;\le\; \tZ(p_m) \;\le\; \frac{121}{100}\,\tZ(p_{m_0}), \\
  \label{eq:macro_up_drift}
  G(p_m; p_m) - G(p_{m_0}; p_{m_0}) &\;\le\; \frac{3}{25}\,s_r G(p_{m_0}; p_{m_0}) + \frac{69}{1000}\,s_r\tZ(p_{m_0}),
  \end{align}
  and $\Reg(p_m) \le \frac{47}{10}\,s_r\tZ(p_{m_0})$.
  \item If update $m$ passes the stall check on Line~\ref{line:stall_if}, then $p_{m+1} = (1 - \eta) p_m + \eta e_{\pi_m}$ satisfies
  \begin{equation}
  \label{eq:monotone_descent}
  \Delta\Phi_m \;=\; \Phi(p_m) - \Phi(p_{m+1}) \;\ge\; \frac{3}{25}\,\eta\,s_r\tZ(p_{m_0}),
  \end{equation}
  the positive gradient-jump bound
  \begin{equation}
  \label{eq:G0_jump}
  \big[G(p_{m+1}; p_{m+1}) - G(p_m; p_m)\big]_+
  \;\le\;
  49\beta\,\Delta\Phi_m,
  \end{equation}
  and the contraction $\Phi(p_{m+1}) - \Phi^* \le (1 - \frac{3}{200}\,\eta)(\Phi(p_m) - \Phi^*) \le e^{-3\eta/200}(\Phi(p_m) - \Phi^*)$.
\end{enumerate}
Moreover, letting $m_{\mathrm{end}} \ge 0$ denote the total number of completed updates up to $\tau$,
\begin{equation}
\label{eq:sum_etam}
m_{\mathrm{end}}\eta \;=\; \order\!\big(\ln(2 K T / \gamma)\big),
\qquad\text{hence}\qquad
m_{\mathrm{end}} \;=\; \order\!\left(\frac{\big(\ln(2 K T / \gamma)\big)^2}{\gamma}\right).
\end{equation}
\end{lemma}

\begin{proof}
\emph{Part~1.} First record the range of $\hG(p_m; p_m)$ and $\tZ(p_m)$ inside the update loop on $\cE$. By Lemma~\ref{lem:bregman}(1) and Lemma~\ref{lem:main_conc}(2)--(3), at $m_0$ we have $\frac{T_0}{N(s_r)} G(p_{m_0}; p_{m_0}) \in [\frac{921}{1000}, \frac{102}{100}]$ and $\hG(p_{m_0}; p_{m_0}) \in [\frac{903}{1000}, \frac{1038}{1000}]$. Inside the \textbf{while} loop, $\hG(p_m; p_m)$ lies in $[\frac{19}{20}, \frac{21}{20}]\hG(p_{m_0}; p_{m_0}) \subseteq [\frac{8578}{10000}, \frac{109}{100}]$. Converting via Lemma~\ref{lem:main_conc}(2)--(3) gives $\frac{T_0}{N(s_r)} G(p_m; p_m) \in [\frac{842}{1000}, \frac{1109}{1000}]$, and Lemma~\ref{lem:bregman}(1) yields \eqref{eq:macro_Z_bounds}. In the upward-drift condition $\hG(p_m; p_m) - (1 + \frac{3}{25} s_r)\hG(p_{m_0}; p_{m_0}) < 0$, the scaled estimation errors from Lemma~\ref{lem:main_conc}(3) total at most $(\frac{1}{70}(\frac{1109}{1000} + \frac{29}{25}\cdot\frac{102}{100}) + \frac{54}{25}\cdot\frac{2}{125}) s_r < \frac{674}{10000} s_r$. Dividing by $\frac{T_0}{N(s_r)} \ge \frac{49}{50}\tZ(p_{m_0})^{-1}$ from Lemma~\ref{lem:main_conc}(2) yields \eqref{eq:macro_up_drift}. Combining $\Reg(p_m) = (\tZ(p_m) - G(p_m; p_m)) + (G(p_m; p_m) - G(p_{m_0}; p_{m_0})) + (G(p_{m_0}; p_{m_0}) - L(\pi^*))$ with $\tZ(p_m) - G(p_m; p_m) \le 3 K\gamma\tZ(p_m) + \frac{K\gamma}{4} e^{-\beta/2}$ from Lemma~\ref{lem:benchmark}, \eqref{eq:macro_Z_bounds}, \eqref{eq:macro_up_drift}, and $G(p_{m_0}; p_{m_0}) - L(\pi^*) \le (\frac{4}{5} + \frac{31}{1000}) s_r\tZ(p_{m_0})$ from Lemma~\ref{lem:clamping}(1) and Lemma~\ref{lem:benchmark} gives
\[
\Reg(p_m)
\;\le\;
\left(\frac{4}{5} + \frac{31}{1000} + \frac{3}{25} + \frac{69}{1000} + 3\cdot\frac{121}{100} + \frac{1}{1000}\right) s_r\tZ(p_{m_0})
\;<\; \frac{47}{10}\,s_r\tZ(p_{m_0}),
\]
proving Part~1.

\emph{Part~2.} Assume Line~\ref{line:stall_if} does not hold at update $m$. We bound Terms~(I)--(III) of \eqref{eq:fw_identity}.

\paragraph{Step A: Term~(I).}
Because $\pi_m$ satisfied $\hG(p_m; p_m) - \widehat{U}_B(p_m; \pi_m) \ge \frac{11}{50} s_r\hG(p_m; p_m)$, using $\hG(p_m; p_m) \ge \frac{857}{1000}$ from Part~1 on the right-hand side so that the concentration error of $\hG(p_m; p_m)$ enters only once yields
\[
\hG(p_m; p_m) - \widehat{U}_B(p_m; \pi_m) \;\ge\; \frac{11}{50}\cdot\frac{857}{1000}\,s_r.
\]
Converting both empirical estimators to population on $\cE$ via Lemma~\ref{lem:main_conc}(3), using $\frac{T_0}{N(s_r)} G(p_m; p_m) \le \frac{1109}{1000}$ and $\lambda_B - \frac{3}{50} = \frac{19}{100}$, gives
\begin{align*}
&\frac{T_0}{N(s_r)}\Big(G(p_m; p_m) - G(p_m; \pi_m) - \frac{19}{100}\,\overline{Q}(p_m; \pi_m)\Big) \\
&\qquad\ge\; \frac{11}{50}\cdot\frac{857}{1000}\,s_r - \left(\frac{1}{100} + \frac{1}{70}\cdot\frac{1109}{1000} + \frac{2}{125}\right) s_r
\;>\; \left(\frac{11}{50}\cdot\frac{857}{1000} - \frac{42}{1000}\right) s_r,
\end{align*}
where the three subtracted terms arise from the $\frac{1}{100} s_r$ deviation of $\widehat{U}_B(p_m; \pi_m)$ and the two terms $\frac{s_r}{70}\frac{T_0}{N(s_r)} G(p_m; p_m)$ and $\frac{2}{125} s_r$ in the bound on $\hG(p_m; p_m)$. Multiplying both sides by $\frac{N(s_r)}{T_0} \ge \frac{50}{51}\tZ(p_{m_0})$ via Lemma~\ref{lem:main_conc}(2), using $(\frac{11}{50}\cdot\frac{857}{1000} - \frac{42}{1000})\frac{50}{51} > \frac{7}{50}$, and multiplying by $\eta$ yields $\inner{\nabla\Phi(p_m)}{p_m - e_{\pi_m}} \ge 0$ and
\begin{equation}
\label{eq:main_stepA}
\eta\inner{\nabla\Phi(p_m)}{p_m - e_{\pi_m}}
\;\ge\;
\frac{7}{50}\,\eta s_r\tZ(p_{m_0}) + \frac{19}{100}\,\eta\overline{Q}(p_m; \pi_m).
\end{equation}

\paragraph{Step B: Terms~(II) and~(III).}
Split $D_{\Phi}(p_{m+1} \| p_m)$ into decreasing and increasing actions:
\begin{itemize}[leftmargin=*,nosep]
  \item \emph{Term~(II), actions with $q_{p_{m+1}}(a \mid x) \le q_{p_m}(a \mid x)$:} On every decreasing action, writing $z \coloneqq q_{p_m}(a \mid x)$, we have $q_{p_{m+1}}(a \mid x) = (1 - \tilde{\eta}) z$ for some $\tilde{\eta} \in [0, \eta] \subseteq [0, \eta_{\max}]$. By Lemma~\ref{lem:bregman}(3), $\gamma\phi(z) \le \zeta(z) \le \pplay(p_m)(a \mid x)$ since $D < 1$, $\eta = \frac{\gamma}{50\beta}$, $\gamma \le \frac{1}{2} K\gamma \le \frac{1}{2} s_r$, and \eqref{eq:macro_Z_bounds},
  \begin{align*}
  D_{\Phi}^{\mathrm{down}}(p_{m+1} \| p_m)
  &\;\le\; \frac{6}{5}\,\beta\eta^2\,\tZ(p_m)
  \;=\; \frac{3}{125}\,\gamma\,\eta\tZ(p_m) \\
  &\;\le\; \frac{3}{250}\cdot\frac{121}{100}\,\eta s_r\tZ(p_{m_0})
  \;<\; \frac{3}{200}\,\eta s_r\tZ(p_{m_0}).
  \end{align*}

  \item \emph{Term~(III), actions with $q_{p_{m+1}}(a \mid x) > q_{p_m}(a \mid x)$:} Only $a = \pi_m(x)$ can increase in probability, by at most $\eta$. Using the scalar residual $S(y, z) = \frac{1}{10}(y - z)\,v(z) - D_F(y \| z)$ defined in Lemma~\ref{lem:surplus}, rearranging $D_F(y \| z)$ at $(y, z) = (q_{p_{m+1}}(a \mid x), q_{p_m}(a \mid x))$, summing over $\{a : q_{p_{m+1}}(a \mid x) > q_{p_m}(a \mid x)\}$ weighted by $\lbar(x, a)$, taking $\E_x[\cdot]$, and applying $q_{p_{m+1}}(\pi_m(x) \mid x) - q_{p_m}(\pi_m(x) \mid x) \le \eta$ yields
  \begin{align*}
  D_{\Phi}^{\mathrm{up}}(p_{m+1} \| p_m)
  &\;\le\;
  \frac{1}{10}\,\eta Q(p_m; \pi_m) \\
  &\qquad-\; \E_x\!\left[\sum_{a :\, q_{p_{m+1}}(a \mid x) > q_{p_m}(a \mid x)} \lbar(x, a)\,S\big(q_{p_{m+1}}(a \mid x),\, q_{p_m}(a \mid x)\big)\right].
  \end{align*}
\end{itemize}

\paragraph{Step C: Cancellation, gradient-jump bound, and contraction.}
Substitute Steps~A and~B into \eqref{eq:fw_identity}. Lemma~\ref{lem:inc_stall}(2) gives $Q(p_m; \pi_m) \le \frac{1}{1 - 2\eta_{\max}}\overline{Q}(p_m; \pi_m)$, so the coefficient of $\eta\overline{Q}(p_m; \pi_m)$ is at least $\frac{19}{100} - \frac{1}{10(1 - 2\eta_{\max})} > \frac{2}{25} > 0$. Combining this with $\frac{7}{50} - \frac{3}{200} = \frac{1}{8}$ gives
\begin{equation}
\label{eq:master_surp_descent}
\begin{aligned}
\Delta\Phi_m
&\;\ge\;
\underbrace{\frac{1}{8}\,\eta s_r\tZ(p_{m_0}) + \frac{2}{25}\,\eta\overline{Q}(p_m; \pi_m)}_{\ge\; 0} \\
&\qquad+\; \E_x\!\left[\sum_{a :\, q_{p_{m+1}}(a \mid x) > q_{p_m}(a \mid x)} \lbar(x, a)\,S\big(q_{p_{m+1}}(a \mid x),\, q_{p_m}(a \mid x)\big)\right].
\end{aligned}
\end{equation}
We read two consequences directly from \eqref{eq:master_surp_descent}:
\begin{enumerate}[leftmargin=*,nosep]
  \item \emph{Monotone descent \eqref{eq:monotone_descent}:} By Lemma~\ref{lem:surplus}(1), $S(q_{p_{m+1}}(a \mid x), q_{p_m}(a \mid x)) \ge -(q_{p_{m+1}}(a \mid x) - q_{p_m}(a \mid x))\,e^{-\beta}$ everywhere, so the residual term in \eqref{eq:master_surp_descent} is at least $-\eta e^{-\beta} > -\frac{1}{200}\eta s_r\tZ(p_{m_0})$ since $e^{-\beta} = \frac{\gamma^2}{100 e^6 T^2} \ll \frac{K\gamma}{200 T}$. Hence $\Delta\Phi_m \ge (\frac{1}{8} - \frac{1}{200})\eta s_r\tZ(p_{m_0}) = \frac{3}{25}\eta s_r\tZ(p_{m_0})$, proving \eqref{eq:monotone_descent}.
  \item \emph{Positive gradient-jump bound \eqref{eq:G0_jump}:} Dropping the nonnegative braced terms of \eqref{eq:master_surp_descent} bounds the residual expectation by $\Delta\Phi_m$. Substituting into Lemma~\ref{lem:surplus}(2) and noting $\eta e^{-\beta/2} < \frac{\eta\gamma}{200 T} < \beta\Delta\Phi_m$, since $\Delta\Phi_m \ge \frac{3}{25}\eta K\gamma / T$, yields $[G(p_{m+1}; p_{m+1}) - G(p_m; p_m)]_+ \le 49\beta\Delta\Phi_m$, proving \eqref{eq:G0_jump}.
\end{enumerate}
Because $\Phi(p_0) \ge \Phi(p_1) \ge \dots \ge \Phi(p_m)$ across completed updates, Lemma~\ref{lem:clamping}(3) gives $\Phi(p_m) - \Phi^* \le \Phi(p_{m_0}) - \Phi^* \le 8 s_r\tZ(p_{m_0})$ at every update $m \ge m_0$ of the restart block. Dividing \eqref{eq:monotone_descent} by $\Phi(p_m) - \Phi^* \le 8 s_r\tZ(p_{m_0})$ yields $\Phi(p_{m+1}) - \Phi^* \le (1 - \frac{3}{200}\,\eta)(\Phi(p_m) - \Phi^*) \le e^{-3\eta/200}(\Phi(p_m) - \Phi^*)$. When $m_{\mathrm{end}} \ge 1$, since $\Phi(p_0) - \Phi^* \le \Phi(p_0) \le 1$ and the final completed update satisfies $\Phi(p_{m_{\mathrm{end}}-1}) - \Phi^* \ge \Delta\Phi_{m_{\mathrm{end}}-1} \ge \frac{3}{25}\eta\cdot K\gamma\cdot\frac{1}{T} = \frac{3 K\gamma^2}{1250\beta T} > 0$, telescoping across $m = 0, \dots, m_{\mathrm{end}} - 2$ and adding $\eta$ gives $m_{\mathrm{end}}\eta \le \eta + \frac{200}{3}\ln(\frac{1250\beta T}{3 K\gamma^2}) = \order(\ln(2 K T / \gamma))$ and hence $m_{\mathrm{end}} = \order(\frac{1}{\gamma}(\ln(2 K T / \gamma))^2)$, proving \eqref{eq:sum_etam}.
\end{proof}

\subsection{Step 3: Bounding the Total Number of Restart Blocks}

We now bound the total number of restart blocks up to $\tau$ by $\order((\ln(2 K T / \gamma))^3)$, with no dependence on $K$.

\begin{lemma}[Restart-Block Count and Stall Consequence]
\label{lem:main_outer_steps}
Under the setting of Lemma~\ref{lem:main_conc}, condition on the event $\cE$:
\begin{enumerate}[leftmargin=*,nosep]
  \item Whenever Line~\ref{line:stall_if} of Algorithm~\ref{alg:main_fixed_gamma} holds at iterate $p_m$ inside a restart block at active scale $s_r$, every policy $\pi \in \Pi$ satisfies
  \begin{equation}
  \label{eq:stall_pop_bound}
  G(p_m; p_m) - \Big(G(p_m; \pi) + \left(\lambda_A - \frac{3}{50}\right) Q(p_m; \pi)\Big)
  \;\le\;
  \frac{49}{100}\,s_r G(p_m; p_m) + \frac{76}{1000}\,s_r\tZ(p_m).
  \end{equation}
  In particular, if $r = R$ then Algorithm~\ref{alg:main_fixed_gamma} halts forever playing $\pplay(p_m)$ with $\Reg(p_m) \le 4\,K\gamma\,L(\pi^*) + \frac{1}{1000 T}$; if $r < R$ then the next restart block's Pass~A at $p_m$ either terminates at $\tau$, halts forever via hyperbolic damping or at scale $s_R$ playing $\pplay(p_m)$, or breaks at an active scale index $r_{\mathrm{next}} \ge r + 1$.
  \item Algorithm~\ref{alg:main_fixed_gamma} initiates at most $\order((\ln(2 K T / \gamma))^3)$ restart blocks before halting or reaching $\tau$.
\end{enumerate}
\end{lemma}

\begin{proof}
\emph{Part 1.} Suppose Line~\ref{line:stall_if} holds at iterate $p_m$ inside a restart block starting at $m_0$ at scale $s_r$, so $\hG(p_m; p_m) - \widehat{U}_B(p_m; \pi) < \frac{11}{50} s_r \hG(p_m; p_m)$ for every $\pi \in \Pi$, while the \textbf{while} conditions hold. Converting $\hG(p_m; p_m) \ge \frac{19}{20}\hG(p_{m_0}; p_{m_0})$ via Lemma~\ref{lem:main_conc}(3) and $\frac{T_0}{N(s_r)} G(p_{m_0}; p_{m_0}) \ge \frac{921}{1000}$ gives $G(p_{m_0}; p_{m_0}) < \frac{11}{10}\,G(p_m; p_m)$, and \eqref{eq:macro_up_drift} bounds $G(p_m; p_m) - G(p_{m_0}; p_{m_0})$ by $\frac{3}{25} s_r G(p_{m_0}; p_{m_0}) + \frac{69}{1000} s_r\tZ(p_{m_0})$. Rearranging the stall condition as $(1 - \frac{11}{50} s_r)\hG(p_m; p_m) < \widehat{U}_B(p_m; \pi)$ so the concentration error of $\hG(p_m; p_m)$ enters once, converting to population on $\cE$ via Lemma~\ref{lem:main_conc}(2)--(3) with $\frac{T_0}{N(s_r)} G(p_m; p_m) \le \frac{1109}{1000}$ and scaled error at most $(\frac{1}{100} + \frac{1109}{70000} + \frac{2}{125}) s_r < \frac{42}{1000} s_r$, and dividing by $\frac{49}{50}$ gives
\[
G(p_m; p_m) - \Big(G(p_m; \pi) + \left(\lambda_B + \frac{3}{50}\right)\overline{Q}(p_m; \pi)\Big)
\;\le\;
\frac{11}{50}\,s_r G(p_m; p_m) + \frac{43}{1000}\,s_r\tZ(p_{m_0}).
\]
Add $\frac{1}{2}$ times \eqref{eq:stage0_pop_bound} at $p_{m_0}$ from Lemma~\ref{lem:clamping}(1), add $\frac{1}{2}(G(p_m; p_m) - G(p_{m_0}; p_{m_0}))$ to both sides, and apply Lemma~\ref{lem:inc_stall}(3) pointwise inside $\E_x[\lbar(x, \pi(x))\cdot]$. Dividing by $\frac{3}{2}$ and substituting $G(p_{m_0}; p_{m_0}) < \frac{11}{10} G(p_m; p_m)$ and $\tZ(p_{m_0}) \le \frac{100}{82}\tZ(p_m)$ from \eqref{eq:macro_Z_bounds} yields
\begin{align*}
\text{LHS of \eqref{eq:stall_pop_bound}}
&\;\le\;
\frac{2}{3}\!\left(\frac{11}{50} + \frac{1}{2}\left(\frac{4}{5} + \frac{3}{25}\right)\frac{11}{10}\right) s_r G(p_m; p_m)
+ \frac{2}{3}\cdot\frac{100}{82}\!\left(\frac{43}{1000} + \frac{1}{2}\cdot\frac{100}{1000}\right) s_r\tZ(p_m) \\
&\;<\;
\frac{49}{100}\,s_r G(p_m; p_m) + \frac{76}{1000}\,s_r\tZ(p_m),
\end{align*}
proving \eqref{eq:stall_pop_bound}. If $r = R$, where $s_R = K\gamma$, evaluating \eqref{eq:stall_pop_bound} at $\pi = \pi^*$ inside Lemma~\ref{lem:benchmark}, using $G(p_m; p_m) \le \tZ(p_m)$ and $\lambda_A - \frac{3}{50} < \lambda_A + \frac{3}{50}$, gives $(1 - \frac{3566}{1000} K\gamma)\Reg(p_m) \le \frac{3566}{1000} K\gamma L(\pi^*) + \frac{K\gamma}{4} e^{-\beta/2}$, so $\Reg(p_m) \le 4\,K\gamma L(\pi^*) + \frac{1}{1000 T}$. If $r < R$, the next restart block runs fresh Pass~A at $p_m$. For every scale index $r' \le r$, where $s_{r'} \ge s_r$, that completes on $\cE$, Lemma~\ref{lem:main_conc}(2) gives $\tZ(p_m) \ge 1/T$, so Lemma~\ref{lem:bregman}(1) gives $\frac{G(p_m; p_m)}{\tZ(p_m)} \ge \frac{47}{50} - \frac{1}{10000} = \frac{9399}{10000}$. Converting \eqref{eq:stall_pop_bound} to the fresh Pass-A estimators via Lemma~\ref{lem:main_conc}(1) cancels the $-\frac{3}{50} Q(p_m; \pi)$ term and yields, for all $\pi \in \Pi$,
\begin{align*}
\hG_A(p_m; p_m) - \widehat{U}_A(p_m; \pi) - \frac{3}{5}\,s_{r'}\hG_A(p_m; p_m)
&\;\le\;
\left(\frac{49}{100} - \frac{3}{5}\right) s_{r'}\frac{G(p_m; p_m)}{\tZ(p_m)} \\
&\qquad+\; \left(\frac{76}{1000} + \frac{3}{200} + \frac{1}{125}\right) s_{r'}
\;<\; 0.
\end{align*}
Thus fresh Pass~A cannot break at any scale index $r' \le r$: it either terminates at $\tau$, halts forever via hyperbolic damping or at $r' = R$ playing $\pplay(p_m)$, or breaks at some $r_{\mathrm{next}} \ge r + 1$.

\emph{Part 2.} Let $m_{\mathrm{end}} \ge 0$ denote the total number of completed updates $m = 0, \dots, m_{\mathrm{end}} - 1$. First note that on $\cE$, at the starting index $m = m_0$ of any restart block reaching the update loop, we have $\eta_{\mathrm{cum}} = 0 < \eta_{\max}$ and $\hG(p_{m_0}; p_{m_0}) \ge \frac{903}{1000} > 0$, so all three \textbf{while} conditions pass; hence any completed non-halting restart block, running from start index $m_0$ to exit index $m_1$, that executes zero updates, $m_1 = m_0$, must exit via a stall on Line~\ref{line:stall_if}.

When $m_{\mathrm{end}} \ge 2$, every update $m \in \{0, \dots, m_{\mathrm{end}} - 2\}$ satisfies $\Phi(p_{m+1}) - \Phi^* \ge \Phi(p_{m_{\mathrm{end}}-1}) - \Phi^* \ge \frac{3 K\gamma^2}{1250\beta T} > 0$. Using $\Phi(p_m) - \Phi^* \le \Phi(p_m) \le G(p_m; p_m)$ from Lemma~\ref{lem:bregman}(1), \eqref{eq:G0_jump}, $[\ln\frac{G(p_{m+1}; p_{m+1})}{G(p_m; p_m)}]_+ \le \frac{[G(p_{m+1}; p_{m+1}) - G(p_m; p_m)]_+}{G(p_m; p_m)}$, and $\frac{\Delta\Phi_m}{\Phi(p_m) - \Phi^*} \le \ln\frac{\Phi(p_m) - \Phi^*}{\Phi(p_{m+1}) - \Phi^*}$ gives
\[
\sum_{m=0}^{m_{\mathrm{end}}-2} \left[\ln\!\left(\frac{G(p_{m+1}; p_{m+1})}{G(p_m; p_m)}\right)\right]_+
\;\le\;
49\beta\ln\!\left(\frac{\Phi(p_0) - \Phi^*}{\Phi(p_{m_{\mathrm{end}}-1}) - \Phi^*}\right)
\;=\;
\order\!\Big(\big(\ln(2 K T / \gamma)\big)^2\Big).
\]
Since $G(p_0; p_0) \le 1$ and $G(p_m; p_m) \ge \frac{82}{100 T}$ on every completed update, the log-ratio satisfies $\ln G(p_0; p_0) - \ln G(p_{m_{\mathrm{end}}-1}; p_{m_{\mathrm{end}}-1}) = \order(\ln(2 K T / \gamma))$, so the total variation of $\ln G(p_m; p_m)$ across $m = 0, \dots, m_{\mathrm{end}} - 1$ is $\order((\ln(2 K T / \gamma))^2)$.

Every completed non-halting restart block exits the update loop in one of four ways. Set aside the single restart block containing $m = m_{\mathrm{end}} - 1$ when $m_{\mathrm{end}} \ge 1$ and at most one halting or $\tau$-interrupted restart block:
\begin{enumerate}[leftmargin=*,nosep]
  \item \emph{Cumulative step-size limit, $\eta_{\mathrm{cum}} \ge \eta_{\max} = \frac{1}{300\beta}$:} By \eqref{eq:sum_etam}, this occurs at most $\order(\frac{1}{\eta_{\max}}\ln(2 K T / \gamma))$ times, which is $\order((\ln(2 K T / \gamma))^2)$.
  \item \emph{Relative estimate drift, $\hG(p_{m_1}; p_{m_1}) \notin [\frac{19}{20}, \frac{21}{20}]\hG(p_{m_0}; p_{m_0})$:} This requires $m_1 > m_0$, so $m_1 \le m_{\mathrm{end}} - 1$ for every non-excluded block. On $\cE$, Lemma~\ref{lem:main_conc}(3) bounds the estimation error of $\hG(p_m; p_m)$ by $\frac{1}{90}\frac{T_0}{N(s_r)} G(p_m; p_m) + \frac{3}{500}$, while $\frac{T_0}{N(s_r)} G(p_{m_0}; p_{m_0}) \ge \frac{921}{1000}$. Together these force $G(p_{m_1}; p_{m_1}) / G(p_{m_0}; p_{m_0})$ outside $(\frac{99}{100}, \frac{101}{100})$. By the $\order((\ln(2 K T / \gamma))^2)$ total variation of $\ln G(p_m; p_m)$, this exit occurs at most $\order((\ln(2 K T / \gamma))^2)$ times.
  \item \emph{Scale-$s_r$ upward drift:} Here $\hG(p_{m_1}; p_{m_1}) - \hG(p_{m_0}; p_{m_0}) \ge \frac{3}{25} s_r \hG(p_{m_0}; p_{m_0})$ with $\hG(p_{m_1}; p_{m_1}) \le \frac{21}{20}\hG(p_{m_0}; p_{m_0})$. For any such block $b$, write $m_0(b), m_1(b), r(b)$ for its start index, exit index, and active scale index. Again $m_1(b) > m_0(b)$. On $\cE$, Lemma~\ref{lem:main_layers_descent}(1) at $m_0(b)$ shows that $\frac{T_0}{N(s_{r(b)})} G(p_{m_0(b)}; p_{m_0(b)})$ lies in $[\frac{921}{1000}, \frac{102}{100}]$. Since $\hG(p_{m_1(b)}; p_{m_1(b)}) \le \frac{21}{20}\hG(p_{m_0(b)}; p_{m_0(b)})$ is at most $\frac{109}{100}$, Lemma~\ref{lem:main_conc}(3) also gives $\frac{T_0}{N(s_{r(b)})} G(p_{m_1(b)}; p_{m_1(b)}) \le \frac{1109}{1000}$. Converting via Lemma~\ref{lem:main_conc}(3), where the scaled estimation error is at most $(\frac{1}{70}(\frac{1109}{1000} + \frac{29}{25}\cdot\frac{102}{100}) + \frac{54}{25}\cdot\frac{2}{125}) s_{r(b)}$ and thus strictly less than $\frac{674}{10000} s_{r(b)}$, therefore forces
  \begin{align*}
  G(p_{m_1(b)}; p_{m_1(b)}) - G(p_{m_0(b)}; p_{m_0(b)})
  &\;\ge\; \left(\frac{3}{25} - \frac{674}{9210}\right) s_{r(b)} G(p_{m_0(b)}; p_{m_0(b)}) \\
  &\;>\; \frac{1}{25}\,s_{r(b)} G(p_{m_0(b)}; p_{m_0(b)})
  \;>\; \frac{3}{100}\,s_{r(b)}\tZ(p_{m_0(b)}).
  \end{align*}
  By Lemma~\ref{lem:clamping}(3) and monotone descent, every $m \in \{m_0(b), \dots, m_1(b) - 1\}$ obeys $\Phi(p_m) - \Phi^* \le \Phi(p_{m_0(b)}) - \Phi^* \le 8 s_{r(b)}\tZ(p_{m_0(b)})$. Upper-bounding $G(p_{m_1(b)}; p_{m_1(b)}) - G(p_{m_0(b)}; p_{m_0(b)})$ by $\sum_{m=m_0(b)}^{m_1(b) - 1} [G(p_{m+1}; p_{m+1}) - G(p_m; p_m)]_+$, dividing by $s_{r(b)}\tZ(p_{m_0(b)})$, and applying \eqref{eq:G0_jump} yields
  \[
  \frac{3}{100}
  \;\le\;
  \sum_{m=m_0(b)}^{m_1(b) - 1} \frac{49\beta\,\Delta\Phi_m}{s_{r(b)}\tZ(p_{m_0(b)})}
  \;\le\;
  392\beta\sum_{m=m_0(b)}^{m_1(b) - 1} \ln\!\left(\frac{\Phi(p_m) - \Phi^*}{\Phi(p_{m+1}) - \Phi^*}\right).
  \]
  The update intervals $\{m_0(b), \dots, m_1(b) - 1\}$ are pairwise disjoint subsets of $\{0, \dots, m_{\mathrm{end}} - 2\}$ across all upward-drift blocks $b$ regardless of scale, so summing over all non-excluded upward-drift exits telescopes directly to $392\beta\ln\frac{\Phi(p_0) - \Phi^*}{\Phi(p_{m_{\mathrm{end}}-1}) - \Phi^*} = \order((\ln(2 K T / \gamma))^2)$, bounding such exits by $\order((\ln(2 K T / \gamma))^2)$.
  \item \emph{Scale-$s_r$ stall at $r < R$, including any zero-update stall blocks:} By Part~1, each stall exit strictly increases $r \to r_{\mathrm{next}} \ge r + 1$. Because $r \in \{0, \dots, R\}$ can decrease only after one of the first three exit types or after the single excluded block containing $m = m_{\mathrm{end}} - 1$, at most $R$ consecutive stalls can occur between any two non-stall exits, and at most $R$ trailing stalls can occur after $m = m_{\mathrm{end}} - 1$ or when $m_{\mathrm{end}} = 0$, bounding stalls by $R\cdot\order((\ln(2 K T / \gamma))^2) = \order((\ln(2 K T / \gamma))^3)$.
\end{enumerate}
Summing all four exit types bounds the total number of restart blocks by $\order((\ln(2 K T / \gamma))^3)$ for all $m_{\mathrm{end}} \ge 0$.
\end{proof}

\subsection{Step 4: Proof of Theorem~\ref{thm:fixed_gamma}}

\begin{proof}[Proof of Theorem~\ref{thm:fixed_gamma}]
Let $\cE$ and $\cE_{t-1}$ be the events of Lemma~\ref{lem:main_conc} with $\P(\cE^c) \le T^{-3}$, and define the $(\cF_t)$-stopping time $\tau' \coloneqq \min(\tau,\, \inf\{t \ge 1 : \cE_t \text{ fails}\})$, so $\{t \le \tau'\} = \{t \le \tau\} \cap \cE_{t-1}$ is $\cF_{t-1}$-measurable. Writing $q_t$ for the $\cF_{t-1}$-measurable playing rule on round $t$, Optional Stopping yields
\[
\E\big[\Reg_\tau\big]
\;\le\;
\E\!\left[\sum_{t=1}^{\tau'} \big(L(q_t) - L(\pi^*)\big)\right] + T^{-2}.
\]
Because every claim in Lemmas~\ref{lem:clamping}, \ref{lem:main_layers_descent}, and~\ref{lem:main_outer_steps} invokes Lemma~\ref{lem:main_conc} only on Pass-A scales and checkpoints completed strictly before the current round, all of their conclusions hold pathwise across rounds $1, \dots, \tau'$ under the prefix events $\cE_{t-1}$, treating any phase completing on round $\tau'$ as the final interrupted phase. Let $m_{\mathrm{end}}$ denote the total number of completed updates before $\tau'$, grouped into at most $J = \order((\ln(2 K T / \gamma))^3)$ completed restart blocks by Lemma~\ref{lem:main_outer_steps}(2). By Lemma~\ref{lem:main_layers_descent}(1), every update $m$ inside a restart block starting at $m_0$ at scale $s_r$ satisfies
\begin{equation}
\label{eq:micro_reg_bound}
\Reg(p_m) \;\le\; \frac{47}{10}\,s_r\tZ(p_{m_0}).
\end{equation}
Partition the rounds $t \le \tau'$ into three groups:
\begin{enumerate}[leftmargin=*,nosep]
  \item \emph{Halted rounds:} If hyperbolic damping halts Pass~A, Lemma~\ref{lem:clamping}(2) gives $L(q_t) - L(\pi^*) \le -\frac{1}{10} s_r\tZ(p_{m_0}) < 0$. If the update loop halts on a stall at $r = R$, Lemma~\ref{lem:main_outer_steps}(1) gives $L(q_t) - L(\pi^*) \le 4 K\gamma L(\pi^*) + \frac{1}{1000 T}$. If Pass~A halts at $r = R$, where $s_R = K\gamma$, combining $\hG_A(p_{m_0}; p_{m_0}) - \widehat{U}_A(p_{m_0}; \pi^*) < \frac{3}{5} K\gamma\hG_A(p_{m_0}; p_{m_0})$ with Lemma~\ref{lem:main_conc}(1) and Lemma~\ref{lem:benchmark} gives $(1 - \frac{3623}{1000} K\gamma)\Reg(p_{m_0}) \le \frac{3623}{1000} K\gamma L(\pi^*) + \frac{K\gamma}{4} e^{-\beta/2}$, hence $L(q_t) - L(\pi^*) \le 4 K\gamma L(\pi^*) + \frac{1}{1000 T}$. Hence every halted round $t \le \tau'$ satisfies $L(q_t) - L(\pi^*) \le 4\,K\gamma L(\pi^*) + \frac{1}{1000 T}$; by Optional Stopping, any subset of rounds in $\{1, \dots, \tau'\}$ obeying this per-round bound contributes in total at most $4\,K\gamma\,\E[\hat{L}^*_\tau] + 1$.

  \item \emph{Pass-A and Pass-B rounds:} For each restart block $b \ge 1$, let $\tau_b$ be the stopping time immediately preceding its first round, with $\tau_b \coloneqq \infty$ if block $b$ never initiates, so that $\{\tau_b < \tau'\} \in \cF_{\tau_b}$. Given starting iterate $p_{m_0}$ at the beginning of restart block $b$, define $r_{\max}(p_{m_0})$ deterministically as the smallest $r \in \{0, \dots, R\}$ for which some $\pi \in \Pi$ satisfies
  \[
  G(p_{m_0}; p_{m_0}) - \Big(G(p_{m_0}; \pi) + \left(\lambda_A + \frac{3}{50}\right) Q(p_{m_0}; \pi)\Big)
  \;\ge\;
  \frac{63}{100}\,s_r\,G(p_{m_0}; p_{m_0}),
  \]
  or $r_{\max}(p_{m_0}) \coloneqq R + 1$ if no such $r \le R$ exists.
  \begin{itemize}[leftmargin=*,nosep]
    \item If $r_{\max}(p_{m_0}) = R + 1$, Lemma~\ref{lem:benchmark} at $r = R$ gives $(1 - \frac{363}{100} K\gamma)\Reg(p_{m_0}) \le \frac{363}{100} K\gamma L(\pi^*) + \frac{K\gamma}{4} e^{-\beta/2}$, hence $L(\pplay(p_{m_0})) - L(\pi^*) \le 4\,K\gamma L(\pi^*) + \frac{1}{1000 T}$ on every Pass-A and Pass-B round of this restart block; pooling these rounds with the disjoint halted rounds of Item~1 yields a single combined contribution of at most $4\,K\gamma\,\E[\hat{L}^*_\tau] + 1$ by Optional Stopping.
    \item If $\tZ(p_{m_0}) < 1/T$, then $L(\pplay(p_{m_0})) - L(\pi^*) \le \tZ(p_{m_0}) < 1/T$, contributing less than $1$ total regret across the entire run.
    \item Otherwise $r_{\max}(p_{m_0}) \le R$ and $\tZ(p_{m_0}) \ge 1/T$. Up to $\tau'$, Pass~A either terminates at $\tau'$, halts via hyperbolic damping, or breaks at some scale $s_r$ with $r \le r_{\max}(p_{m_0})$, since $(\frac{63}{100} - \frac{3}{5})\frac{9399}{10000} > \frac{3}{200} + \frac{1}{125}$. Because Pass~A runs along a single continuous sample stream, it observes at most $N(s_{r_{\max}(p_{m_0})})$ mistakes in total up to $\tau'$, so Optional Stopping bounds its expected duration conditionally on $\cF_{\tau_b}$ by $N(s_{r_{\max}(p_{m_0})}) / \tZ(p_{m_0})$. If $\Reg(p_{m_0}) \le 0$, Pass~A incurs nonpositive expected excess regret; otherwise, Lemma~\ref{lem:benchmark} at $r_{\max}(p_{m_0}) - 1$, using $s_{r_{\max} - 1} \le \frac{4}{3} s_{r_{\max}}$, or trivially when $r_{\max} = 0$, gives $\Reg(p_{m_0}) \le \frac{39}{10} s_{r_{\max}(p_{m_0})}\tZ(p_{m_0})$, incurring at most $4\frac{C_0\Lambda}{\gamma}$ expected excess regret in Pass~A. Pass~B runs for at most $T_0 \le \frac{51}{50}\frac{N(s_r)}{\tZ(p_{m_0})}$ rounds with $\Reg(p_{m_0}) \le \frac{39}{10} s_r\tZ(p_{m_0})$ by Lemma~\ref{lem:clamping}(1), contributing at most $4\frac{C_0\Lambda}{\gamma}$ pathwise even if $\tau'$ interrupts Pass~B early.
  \end{itemize}
  Because $\sum_{b \ge 1}\I\{\tau_b < \tau'\} \le J + 1$ pathwise, summing over all restart blocks up to $\tau'$ yields $\order(J C_0\Lambda / \gamma) = \order((\ln(2 K T / \gamma))^3\Lambda / \gamma)$.

  \item \emph{Incremental sample-update rounds:} Taking expected loss in \eqref{eq:qinc_warmup} and subtracting $L(\pi^*)$ yields $\alpha\,\Reg(q_{\mathrm{inc}, j}) = (\tZ(p_{j+1}) - \tZ(p_j)) + \alpha\,\Reg(p_j)$. Since $\alpha = 6\beta\eta$ and $0 \le T_{\mathrm{inc}} - \alpha T_0 < 1$, every completed incremental update $j$ obeys
  \[
  T_{\mathrm{inc}}\,\Reg(q_{\mathrm{inc}, j}) \;\le\; T_0\big(\tZ(p_{j+1}) - \tZ(p_j)\big) + 6\beta\eta T_0\,\Reg(p_j) + 1
  \]
  regardless of the sign of $\Reg(q_{\mathrm{inc}, j})$. For any restart block with start index $m_0$, let $m_1 \ge m_0$ denote the update index immediately after its last completed update before $\tau'$; any block with $m_1 = m_0$ has no completed incremental updates. For any restart block with $m_1 > m_0$, summing across $j = m_0, \dots, m_1 - 1$ telescopes the first term to $T_0(\tZ(p_{m_1}) - \tZ(p_{m_0}))$. Split $\tZ(p_{m_1}) - \tZ(p_{m_0}) = (\tZ(p_{m_1 - 1}) - \tZ(p_{m_0})) + (\tZ(p_{m_1}) - \tZ(p_{m_1 - 1}))$. Since update $m_1 - 1$ lay inside the \textbf{while} loop, \eqref{eq:macro_Z_bounds}, \eqref{eq:macro_up_drift}, and Lemma~\ref{lem:benchmark} give $\tZ(p_{m_1 - 1}) - \tZ(p_{m_0}) \le 4 s_r\tZ(p_{m_0})$, while Lemma~\ref{lem:bregman}(1) and \eqref{eq:G0_jump} yield $\tZ(p_{m_1}) - \tZ(p_{m_1 - 1}) \le (1 + \frac{16}{5} K\gamma)[G(p_{m_1}; p_{m_1}) - G(p_{m_1 - 1}; p_{m_1 - 1})]_+ + 4 s_r\tZ(p_{m_0}) \le 53\beta\Delta\Phi_{m_1 - 1} + 4 s_r\tZ(p_{m_0})$. Using $T_0 \le \frac{51}{50}\frac{N(s_r)}{\tZ(p_{m_0})}$, $N(s_r) \le \frac{1001}{1000}\frac{C_0\Lambda}{\gamma s_r}$, and \eqref{eq:micro_reg_bound}, we obtain
  \[
  \sum_{j=m_0}^{m_1 - 1} T_{\mathrm{inc}}\,\Reg(q_{\mathrm{inc}, j})
  \;\le\;
  \frac{55\beta C_0\Lambda}{\gamma}\cdot\frac{\Delta\Phi_{m_1 - 1}}{s_r\tZ(p_{m_0})} + \frac{9 C_0\Lambda}{\gamma} + \frac{29\beta C_0\Lambda}{\gamma}(m_1 - m_0)\eta + (m_1 - m_0).
  \]
  For a single final incremental update $m_{\mathrm{last}}$ interrupted by $\tau'$ after $T' \le T_{\mathrm{inc}}$ rounds,
  \[
  T'\,\Reg(q_{\mathrm{inc}, m_{\mathrm{last}}})
  \;\le\; T_0\big[\tZ(p_{m_{\mathrm{last}} + 1}) - \tZ(p_{m_{\mathrm{last}}})\big]_+ + 6\beta\eta T_0\big[\Reg(p_{m_{\mathrm{last}}})\big]_+ + 1
  \;=\; \order\!\left(\frac{\beta C_0\Lambda}{\gamma}\right).
  \]
  Using $\frac{\Delta\Phi_m}{s_r\tZ(p_{m_0})} \le 8\ln\frac{\Phi(p_m) - \Phi^*}{\Phi(p_{m+1}) - \Phi^*}$ for $m \le m_{\mathrm{end}} - 2$, $\frac{\Delta\Phi_{m_{\mathrm{end}}-1}}{s_r\tZ(p_{m_0})} \le 8$, and \eqref{eq:sum_etam}, summing over all restart blocks yields $\order(\frac{(\ln(2 K T / \gamma))^2\Lambda}{\gamma} + J\frac{C_0\Lambda}{\gamma} + \frac{(\ln(2 K T / \gamma))^2}{\gamma}) = \order((\ln(2 K T / \gamma))^3\Lambda / \gamma)$.
\end{enumerate}
Summing all three regret contributions and noting $\Lambda = d + \ln(16 T^4 \ln T) = \order(d + \ln T)$ and $T^{-2} < 1$ proves the claimed regret bound.

Finally, we bound nonnegative calls to $\Ocsc$. On $\cE$, Pass~A makes at most $(J + 1)(R + 1) = \order((\ln(2 K T / \gamma))^4)$ calls, while the update loop makes one call per completed update plus at most one stalling or interrupted call per restart block, totaling $m_{\mathrm{end}} + J + 1$ calls of order $\order((\ln(2 K T / \gamma))^3 + \frac{1}{\gamma}(\ln(2 K T / \gamma))^2)$. Deterministically, even when $\cE$ fails, every Pass-A scale strictly increases $N(s_r)$ and thus consumes at least $1$ round before querying $\Ocsc$, while every call on Line~\ref{line:stall_ocsc} follows Pass~B of length $T_0 \ge 1$ or a prior incremental update of length $T_{\mathrm{inc}} \ge 1$, so at most $2 T$ calls can ever occur. Combining both events with $\P(\cE^c) \le T^{-3}$ gives at most
\[
\order\!\left(\big(\ln(2 K T / \gamma)\big)^4 + \frac{\big(\ln(2 K T / \gamma)\big)^2}{\gamma}\right) + 2 T^{-2}
\;=\;
\order\!\left(\big(\ln(2 K T / \gamma)\big)^4 + \frac{\big(\ln(2 K T / \gamma)\big)^2}{\gamma}\right)
\]
expected calls.
\end{proof}

\subsection{Proof of Corollary~\ref{cor:known_params}}

\begin{proof}[Proof of Corollary~\ref{cor:known_params}]
When $L^* \le 2500 K A(T)$, Proposition~\ref{prop:warmup} uses $\order(K(\ln(KT))^2)$ deterministic calls and yields expected regret at most $2 L^* + \order(K(d + \ln(KT))(\ln(KT))^2)$. Because $2 L^* \le 2\sqrt{2500 K A(T) L^*} = 100\sqrt{K A(T) L^*}$, both claimed bounds hold. When $L^* > 2500 K A(T)$, we have $\gamma^* = \sqrt{A(T)/(K L^*)} < \frac{1}{50 K}$, and since $A(T) \ge (\ln 6)^3\ln 3 > 4$ and $L^* \le T$, we have $\gamma^* \ge \sqrt{4/(K T)}$ and hence $\ln(2 K T / \gamma^*) \le \ln(K^{3/2} T^{3/2}) < 2\ln(K T)$. Substituting $\gamma^*$ into Theorem~\ref{thm:fixed_gamma} gives $\E[\Reg_T] \le 5\sqrt{K A(T) L^*}$, while
\[
\big(\ln(2 K T / \gamma^*)\big)^{4} \;\le\; \big(2\ln(K T)\big)^{4}\sqrt{\frac{L^*}{2500 K A(T)}} \;=\; \order\!\left(\frac{(\ln(K T))^{5/2}}{\sqrt{K}}\sqrt{\frac{L^*}{d + \ln T}}\right)
\]
and
\[
\frac{\big(\ln(2 K T / \gamma^*)\big)^2}{\gamma^*} \;=\; \big(\ln(2 K T / \gamma^*)\big)^2\sqrt{\frac{K L^*}{A(T)}} \;=\; \order\!\left(\sqrt{K}\,(\ln(K T))^{1/2}\sqrt{\frac{L^*}{d + \ln T}}\right),
\]
establishing both claimed bounds.
\end{proof}

\section{Core Structural Lemmas for Section~\ref{sec:general_agnostic} and Appendix~\ref{sec:proof_fixed_gamma}}
\label{sec:lemmas}

This appendix collects the analytic properties of the modified link function $\phi(z) = \sigma(z)\frac{z}{z + 3\gamma}$, the denominator $D$, the hyperbolic-damped playing rule $\qhyp$, the scalar Bregman divergence $D_F$, and the incremental playing rule $q_{\mathrm{inc}, j}$, together with the on-$\cE$ hyperbolic-damping bounds in Lemma~\ref{lem:clamping}, invoked in Appendix~\ref{sec:proof_fixed_gamma}. Throughout, $K \ge 2$, $T \ge 3$, $\gamma \in (0, \frac{1}{50 K}]$, $\beta = 2\ln(10 T / \gamma) + 6 > 22$, $e^{-\beta / 2} = \frac{\gamma}{10 e^3 T} < \frac{\gamma}{200 T} \le \frac{1}{60000}$, and all parameters are from Table~\ref{tab:main_params}.

First we establish the denominator range and importance-weight bounds used in Steps~1--4 of Appendix~\ref{sec:proof_fixed_gamma}.

\begin{lemma}[Normalization Denominator and Weights]
\label{lem:denom}
For every $q \in \Delta_K$, the normalizing denominator $D(q) = \sum_{a=1}^K \max(q(a), \gamma)\phi(q(a))$ satisfies
\[
1 - 3 K\gamma \;\le\; D(q) \;<\; 1.
\]
Consequently, $D(q) \in [\frac{47}{50}, 1)$, and the weights in \eqref{eq:main_weights} satisfy $0 \le W_Q(a \mid x) \le W_G(a \mid x) < \frac{1}{\gamma}$.
\end{lemma}

\begin{proof}
For each $a \in [K]$, write $z \coloneqq q(a)$. On $z \in [0, \gamma]$, $\zeta(z) = \gamma\phi(z) \le \gamma\sigma(\gamma)\cdot\frac{1}{4} < \frac{\gamma}{4} e^{-\beta/2}$ while $z - \zeta(z) \le \gamma$. On $z \in (\gamma, 3\gamma]$, $z - \zeta(z) = z(1 - \phi(z)) < 3\gamma$ since $\phi(z) > 0$. On $z > 3\gamma$, $1 - \sigma(z) \le e^{-3\beta/2}$, so
\[
z - \zeta(z)
\;=\; z\left(1 - \sigma(z)\frac{z}{z + 3\gamma}\right)
\;\le\; \frac{3\gamma z}{z + 3\gamma} + z e^{-3\beta/2}
\;\le\; 3\gamma - \frac{9\gamma^2}{z + 3\gamma} + z e^{-3\beta/2}.
\]
Because $K\gamma \le \frac{1}{50}$ and $e^{-3\beta/2} < \frac{\gamma^2}{10^{10}} < \frac{9\gamma^2}{1 + 3\gamma}$, we have $z - \zeta(z) < 3\gamma$ for every $z \in [0, 1]$; summing over $a \in [K]$ gives $D(q) \ge 1 - 3 K\gamma \ge \frac{47}{50}$.

For the upper bound, since $\sum_{a=1}^K q(a) = 1$, at least one action $a^*$ satisfies $q(a^*) \ge \frac{1}{K} \ge 50\gamma$. On $z \ge \gamma$, $\zeta(z) - z = -z(1 - \phi(z)) \le -\frac{3\gamma z}{z + 3\gamma}$, so on $a^*$ we have $\zeta(q(a^*)) - q(a^*) \le -\frac{3\gamma\cdot 50\gamma}{53\gamma} = -\frac{150}{53}\gamma$. On every action with $q(a) < \gamma$, $\zeta(q(a)) - q(a) \le \frac{\gamma}{4} e^{-\beta/2}$. Summing over $a \in [K]$ yields $D(q) \le 1 - \frac{150}{53}\gamma + \frac{K\gamma}{4} e^{-\beta/2} < 1 - \frac{14}{5}\gamma < 1$. The weight bounds follow immediately from $D(q) < 1$ and $\frac{\gamma}{\max(z, \gamma)} \le 1$.
\end{proof}

Next we link the population penalized objective at $\pi^*$ to the true excess regret $\Reg(p)$, invoked in Steps~2--4 of Appendix~\ref{sec:proof_fixed_gamma} and in Lemma~\ref{lem:clamping} below.

\begin{lemma}[Relating Played Loss to the Penalized Objective and Regret]
\label{lem:benchmark}
For every $p \in \Delta(\Pi)$ and $\lambda_A = \frac{1}{2}$,
\[
G(p; \pi^*) + \left(\lambda_A + \frac{3}{50}\right) Q(p; \pi^*) \;\le\; L(\pi^*),
\qquad
(1 - 3 K\gamma)\,\tZ(p) \;\le\; G(p; p) + \frac{K\gamma}{4}\,e^{-\beta/2},
\]
and consequently
\[
G(p; p) - \Big(G(p; \pi^*) + \left(\lambda_A + \frac{3}{50}\right) Q(p; \pi^*)\Big)
\;\ge\;
(1 - 3 K\gamma)\,\Reg(p) - 3 K\gamma\,L(\pi^*) - \frac{K\gamma}{4}\,e^{-\beta/2}.
\]
\end{lemma}

\begin{proof}
Write $z \coloneqq q_p(\pi^*(x) \mid x)$ and note $\lambda_A + \frac{3}{50} = \frac{14}{25}$. On $z \ge \gamma$,
\[
\phi(z) + \frac{14}{25}\,v(z)
\;=\; \sigma(z)\,\frac{z + \frac{14}{25}\gamma}{z + 3\gamma}
\;<\; 1.
\]
On $z < \gamma$, $v(z) = \phi(z) \le \frac{1}{4} e^{-\beta/2}$, so $\phi(z) + \frac{14}{25} v(z) = \frac{39}{25}\phi(z) < 1$. Multiplying by $\lbar(x, \pi^*(x))$ and taking $\E_x[\cdot]$ proves the first inequality.

For the second inequality, on every $(x, a)$ with $z = q_p(a \mid x)$, $\zeta(z) - z\phi(z) = (\gamma - z)_+\phi(z) \le \frac{\gamma}{4} e^{-\beta/2}$. Applying Lemma~\ref{lem:denom},
\[
(1 - 3 K\gamma)\,\pplay(p)(a \mid x) \;\le\; \zeta\big(q_p(a \mid x)\big) \;\le\; q_p(a \mid x)\,\phi\big(q_p(a \mid x)\big) + \frac{\gamma}{4}\,e^{-\beta/2}.
\]
Multiplying by $\lbar(x, a)$, summing over $a \in [K]$, and taking $\E_x[\cdot]$ yields $(1 - 3 K\gamma)\tZ(p) \le G(p; p) + \frac{K\gamma}{4} e^{-\beta/2}$. Subtracting the first inequality and substituting $\tZ(p) = \Reg(p) + L(\pi^*)$ completes the proof.
\end{proof}

The next lemma collects the potential-to-played-loss comparisons and scalar Bregman-divergence bounds for $\phi$ and $F(z) = \int_0^z \phi(u)\,du$, invoked in Steps~1--4 of Appendix~\ref{sec:proof_fixed_gamma} and in Lemma~\ref{lem:clamping} below.

\begin{lemma}[Potential, Gradient, and Scalar Bregman Bounds]
\label{lem:bregman}
For every $p \in \Delta(\Pi)$, every $z \in [0, 1]$, and every $\tilde{\eta} \in [0, \eta_{\max}]$:
\begin{enumerate}[leftmargin=*,nosep]
  \item $\Phi(p) \le G(p; p) \le \tZ(p)$, $\frac{47}{50}\tZ(p) \le G(p; p) + \frac{K\gamma}{4} e^{-\beta/2}$, and $\tZ(p) \le (1 + \frac{16}{5} K\gamma) G(p; p) + \frac{K\gamma}{4} e^{-\beta/2}$.
  \item For every $\beta > 0$, every $y \in [0, 1]$, and every $\lambda \in (0, \frac{3}{5}]$, $\lambda\,y\,v(z) - D_F(y \| z) \le 2\lambda\,\gamma\phi(z) + y\,e^{-\beta}$.
  \item $D_F\big((1 - \tilde{\eta}) z \,\big\|\, z\big) \le \frac{6}{5}\,\beta\tilde{\eta}^2\,\gamma\phi(z)$.
\end{enumerate}
\end{lemma}

\begin{proof}
\emph{Part 1.} Since $\phi$ is increasing and $\phi(0) = 0$, $F(z) = \int_0^z \phi(u)\,du \le z\phi(z)$ for every $z \in [0, 1]$, giving $\Phi(p) \le G(p; p)$. For each context $x \in \cX$ and action $a \in [K]$, $D(q_p(\cdot \mid x)) < 1$ and $q_p(a \mid x)\phi(q_p(a \mid x)) \le \zeta(q_p(a \mid x))$ give $G(p; p) \le \tZ(p)$. Lemma~\ref{lem:benchmark} with $1 - 3 K\gamma \ge \frac{47}{50}$ immediately gives $\frac{47}{50}\tZ(p) \le G(p; p) + \frac{K\gamma}{4} e^{-\beta/2}$. For the third bound, on $z \in [0, \gamma)$ we have $(\gamma - z)\phi(z) = \sigma(z)\frac{z(\gamma - z)}{z + 3\gamma} \le e^{-\beta/2}\frac{\gamma^2 / 4}{3\gamma} = \frac{\gamma}{12} e^{-\beta/2}$. Dividing $\zeta(q_p(a \mid x)) = q_p(a \mid x)\phi(q_p(a \mid x)) + (\gamma - q_p(a \mid x))_+\phi(q_p(a \mid x))$ by $D(q_p(\cdot \mid x)) \ge 1 - 3 K\gamma \ge \frac{47}{50}$ from Lemma~\ref{lem:denom} and using $\frac{1}{1 - 3 K\gamma} \le 1 + \frac{16}{5} K\gamma$ and $\frac{50}{47 \cdot 12} = \frac{25}{282} < \frac{1}{4}$ gives $\pplay(p)(a \mid x) \le (1 + \frac{16}{5} K\gamma)\,q_p(a \mid x)\phi(q_p(a \mid x)) + \frac{\gamma}{4} e^{-\beta/2}$; multiplying by $\lbar(x, a)$, summing over $a \in [K]$, and taking $\E_x[\cdot]$ yields $\tZ(p) \le (1 + \frac{16}{5} K\gamma) G(p; p) + \frac{K\gamma}{4} e^{-\beta/2}$.

\emph{Part 2.} Let $h(z) \coloneqq \lambda v(z)$ and $g(y) \coloneqq y\,h(z) - D_F(y \| z)$; the following argument holds for any $\beta > 0$. Since $D_F \ge 0$, we always have $g(y) \le y\,h(z)$. On $z \le \frac{1}{2}\gamma$, $\sigma(z) \le (1 + e^{\beta})^{-1} < e^{-\beta}$ and $\frac{z}{z + 3\gamma} \le \frac{1}{7}$, so $h(z) = \lambda\phi(z) \le \frac{3}{5}\cdot\frac{1}{7} e^{-\beta} < e^{-\beta}$, giving $g(y) \le y\,e^{-\beta}$ for all $y \in [0, 1]$.

On $z \in (\frac{1}{2}\gamma, 1]$, since $g''(y) = -\phi'(y) < 0$ and $g'(z) = h(z) > 0$, $g$ attains its maximum on $[0, 1]$ at the unique $y^* \in [z, 1]$ where either $\phi(y^*) = \phi(z) + h(z)$ or $y^* = 1$ when $\phi(1) < \phi(z) + h(z)$. Set $y_1 \coloneqq \min(1,\, 2\max(z, \gamma))$. We claim $y^* \le y_1$. If $y_1 = 1$, this is immediate. Otherwise $y_1 = 2\max(z, \gamma) < 1$; since $y_1 > z$ and $\sigma$ is strictly increasing, $\sigma(y_1) > \sigma(z)$ and
\[
\phi(y_1) - \phi(z)
\;>\;
\sigma(z)\!\left(\frac{y_1}{y_1 + 3\gamma} - \frac{z}{z + 3\gamma}\right)
\;=\;
\frac{3\gamma(y_1 - z)}{z(y_1 + 3\gamma)}\,\phi(z),
\]
while $h(z) = \lambda\frac{\gamma}{\max(z, \gamma)}\phi(z)$. On $z \in [\gamma, \frac{1}{2})$, $\frac{3\gamma(y_1 - z)}{z(y_1 + 3\gamma)} = \frac{3\gamma}{2 z + 3\gamma} \ge \frac{3}{5}\frac{\gamma}{z} \ge \lambda\frac{\gamma}{z}$. On $z \in (\frac{1}{2}\gamma, \gamma)$, $y_1 = 2\gamma$, so $\frac{3\gamma(2\gamma - z)}{5\gamma z} > \frac{3}{5} \ge \lambda$. Thus $\phi(y_1) - \phi(z) > h(z)$ whenever $y_1 < 1$, proving $y^* \le y_1 \le 2\max(z, \gamma)$. Consequently,
\[
g(y^*) \;\le\; y^*\,h(z) \;\le\; 2\max(z, \gamma)\cdot\lambda\frac{\gamma}{\max(z, \gamma)}\,\phi(z) \;=\; 2\lambda\,\gamma\phi(z).
\]

\emph{Part 3.} At $z = 0$ or $\tilde{\eta} = 0$ both sides vanish, so assume $z > 0$ and $\tilde{\eta} > 0$. By Taylor's theorem,
\[
D_F\big((1 - \tilde{\eta}) z \,\big\|\, z\big)
\;=\; \int_{(1-\tilde{\eta})z}^z \big(u - (1-\tilde{\eta})z\big)\,\phi'(u)\,du
\;\le\; \frac{1}{2}\tilde{\eta}^2 z^2 \sup_{u \in [(1-\tilde{\eta})z,\, z]} \phi'(u).
\]
For $z \le \frac{5}{2}\gamma$, every $u \in [(1 - \tilde{\eta})z, z]$ satisfies
\begin{align*}
\phi'(u)
&\;=\; \left(\frac{\beta}{\gamma}\big(1 - \sigma(u)\big) + \frac{3\gamma}{u(u + 3\gamma)}\right)\phi(u) \\
&\;\le\; \left(\frac{\beta}{\gamma}\big(1 - \sigma((1 - \tilde{\eta}) z)\big) + \frac{3\gamma}{(1 - \tilde{\eta}) z\big((1 - \tilde{\eta}) z + 3\gamma\big)}\right)\phi(z),
\end{align*}
so
\[
\frac{D_F((1 - \tilde{\eta}) z \| z)}{\beta\tilde{\eta}^2\gamma\phi(z)}
\;\le\; \frac{z^2}{2\gamma^2}\big(1 - \sigma((1 - \tilde{\eta}) z)\big) + \frac{3 z / \gamma}{2(1 - \tilde{\eta})\beta\big((1 - \tilde{\eta}) z / \gamma + 3\big)}.
\]
Since $\beta > 22$, $\tilde{\eta} \le \eta_{\max} = \frac{1}{300\beta} < \frac{1}{6600}$, and $(1 - \tilde{\eta}) z / \gamma + 3 \ge (1 - \eta_{\max})(z / \gamma + 3)$, the rational term is maximized at $z = \frac{5}{2}\gamma$ and bounded by $\frac{15/2}{2(1 - \eta_{\max})^2 \cdot 22 \cdot (11/2)} < \frac{1}{30}$. For the first term:
\begin{itemize}[leftmargin=*,nosep]
  \item On $z \le \frac{3}{2}\gamma$: at most $\frac{9}{8}$, giving $\frac{9}{8} + \frac{1}{30} < \frac{6}{5}$.
  \item On $z \in (\frac{3}{2}\gamma, \frac{8}{5}\gamma]$: $(1 - \tilde{\eta})z/\gamma - \frac{3}{2} \ge -\frac{3}{2}\eta_{\max} = -\frac{1}{200\beta}$, so $1 - \sigma((1 - \tilde{\eta})z) \le \frac{1}{1 + e^{-1/200}} < \frac{51}{100}$ and $\frac{z^2}{2\gamma^2}(1 - \sigma((1-\tilde{\eta})z)) < \frac{32}{25}\cdot\frac{51}{100} < \frac{2}{3}$, giving $\frac{2}{3} + \frac{1}{30} < \frac{6}{5}$.
  \item On $z \in (\frac{8}{5}\gamma, \frac{5}{2}\gamma]$: $(1 - \tilde{\eta})z/\gamma - \frac{3}{2} > \frac{1}{20}$, so $1 - \sigma((1 - \tilde{\eta})z) \le e^{-\beta/20} < \frac{1}{3}$ and $\frac{z^2}{2\gamma^2}(1 - \sigma((1-\tilde{\eta})z)) < \frac{25}{24}$, giving $\frac{25}{24} + \frac{1}{30} < \frac{6}{5}$.
\end{itemize}
For $z > \frac{5}{2}\gamma$, writing $t \coloneqq z / \gamma > \frac{5}{2}$ and splitting $\phi'(u) = \frac{\beta}{\gamma}(1 - \sigma(u))\phi(u) + \sigma(u)\frac{3\gamma}{(u + 3\gamma)^2}$ gives
\[
\frac{D_F((1 - \tilde{\eta}) z \| z)}{\beta\tilde{\eta}^2\gamma\phi(z)}
\;\le\; \frac{t^2}{2}\,e^{-\beta((1 - \tilde{\eta}) t - 3/2)} + \frac{3 t^2}{2\beta\sigma(z)\big((1 - \tilde{\eta}) t + 3\big)^2\frac{t}{t + 3}}.
\]
Here the first term is at most $\frac{25}{8} e^{-\beta(1 - 5\eta_{\max}/2)} < 10^{-8}$, because $t \mapsto t^2 e^{-\beta(1 - \tilde{\eta}) t}$ decreases on $t \ge \frac{5}{2} > \frac{2}{\beta(1 - \tilde{\eta})}$ and $(1 - \tilde{\eta})\frac{5}{2} - \frac{3}{2} > \frac{99}{100}$, while the second term is at most $\frac{3}{2\cdot 22 \cdot (1 - \eta_{\max})^2 \cdot (1 - e^{-\beta})} \cdot \frac{t(t + 3)}{(t + 3)^2} < \frac{1}{10}$, giving sum less than $\frac{6}{5}$.
\end{proof}

Next we analyze the hyperbolic-damped playing rule $\qhyp(p)$ from \eqref{eq:qhyp_rule} on the event $\cE$ of Lemma~\ref{lem:main_conc}: Part~(1) supplies the starting-iterate bound \eqref{eq:stage0_pop_bound} and $\Reg(p_{m_0})$ bound used in Steps~2--4 of Appendix~\ref{sec:proof_fixed_gamma}, Part~(2) certifies negative excess regret upon Pass-A hyperbolic halting in Step~4, and Part~(3) yields $\Phi(p_{m_0}) - \Phi^* \le 8 s_r\tZ(p_{m_0})$ for Steps~2--4, where $\Phi^* = \min_{p' \in \Delta(\Pi)} \Phi(p')$.

\begin{lemma}[Hyperbolic-Damped Halting Rule and Starting-Iterate Gap Bound]
\label{lem:clamping}
For every $p \in \Delta(\Pi)$, \eqref{eq:qhyp_rule} defines a valid playing rule $\qhyp(p) : \cX \to \Delta_K$ that satisfies
\begin{equation}
\label{eq:qhyp_bound}
L\big(\qhyp(p)\big) \;\le\; L\big(\pplay(p)\big) - \left(\fhyp(p) - \frac{25}{23}\,K\gamma\right)\tZ(p).
\end{equation}
Moreover, at any restart-block starting iterate $p_{m_0}$ completing scale $s_r \in [K\gamma, \frac{4}{3}]$ in Pass~A of Algorithm~\ref{alg:main_fixed_gamma} on the event $\cE$ of Lemma~\ref{lem:main_conc}:
\begin{enumerate}[leftmargin=*,nosep]
  \item Because Pass~A reached scale $s_r$ without breaking at $s_{r-1}$ when $r \ge 1$, every policy $\pi \in \Pi$ satisfies
  \begin{equation}
  \label{eq:stage0_pop_bound}
  G(p_{m_0}; p_{m_0}) - \Big(G(p_{m_0}; \pi) + \left(\lambda_A + \frac{3}{50}\right) Q(p_{m_0}; \pi)\Big)
  \;\le\;
  \frac{4}{5}\,s_r\,G(p_{m_0}; p_{m_0}) + \frac{31}{1000}\,s_r\tZ(p_{m_0}),
  \end{equation}
  and $\Reg(p_{m_0}) \le \frac{39}{10}\,s_r\tZ(p_{m_0})$.
  \item If Pass~A's hyperbolic-damping check on Line~\ref{line:passA_hyp_if} holds, then $L(\qhyp(p_{m_0})) \le L(\pi^*) - \frac{1}{10}\,s_r\tZ(p_{m_0})$, giving strictly negative excess regret.
  \item If Pass~A's hyperbolic-damping check does not hold, then $\fhyp(p_{m_0}) < \frac{29}{5}\,s_r$ and $\Phi(p_{m_0}) - \Phi^* \le 8\,s_r\tZ(p_{m_0})$.
\end{enumerate}
\end{lemma}

\begin{proof}
Fix $x \in \cX$ and let $D_x \coloneqq D(q_p(\cdot \mid x)) \in [1 - 3 K\gamma, 1)$ by Lemma~\ref{lem:denom}. On every action $a \in [K]$, writing $z \coloneqq q_p(a \mid x)$, the weight removed by \eqref{eq:qhyp_rule} is $\rho(a) \coloneqq \zeta(z) - \zeta_{\mathrm{hyp}}(z) = \frac{\gamma}{\max(z, \gamma)}\zeta(z) = \gamma\phi(z) \in [0, \gamma)$. Summing over $a \in [K]$ bounds the total removed denominator mass by $R_{\mathrm{rem}} \coloneqq \sum_{a=1}^K \rho(a) < K\gamma$, so the remaining denominator satisfies $D_x - R_{\mathrm{rem}} \ge 1 - 4 K\gamma \ge \frac{23}{25} > 0$, confirming that $\qhyp(p)(\cdot \mid x) \in \Delta_K$ is well defined. Using the identity $\frac{\zeta(z) - \rho(a)}{D_x - R_{\mathrm{rem}}} - \frac{\zeta(z)}{D_x} = -\frac{\rho(a)}{D_x - R_{\mathrm{rem}}} + \frac{R_{\mathrm{rem}}}{D_x - R_{\mathrm{rem}}}\frac{\zeta(z)}{D_x}$ together with $0 < D_x - R_{\mathrm{rem}} \le D_x$ and $\frac{\rho(a)}{D_x} = \frac{\gamma}{\max(z, \gamma)}\pplay(p)(a \mid x)$ gives
\[
\qhyp(p)(a \mid x) - \pplay(p)(a \mid x)
\;\le\;
-\frac{\gamma}{\max(q_p(a \mid x), \gamma)}\,\pplay(p)(a \mid x) + \frac{25}{23}\,K\gamma\,\pplay(p)(a \mid x).
\]
Multiplying by $\lbar(x, a) \in [0, 1]$, summing over $a \in [K]$, and taking $\E_x[\cdot]$ proves \eqref{eq:qhyp_bound}.

\emph{Part 1.} When $r = 0$, $s_0 = \frac{4}{3}$ gives $G(p_{m_0}; p_{m_0}) = \frac{3}{4} s_0 G(p_{m_0}; p_{m_0}) \le \frac{4}{5} s_0 G(p_{m_0}; p_{m_0})$, so nonnegativity of $G(p_{m_0}; \pi)$ and $Q(p_{m_0}; \pi)$ yields \eqref{eq:stage0_pop_bound} deterministically. When $r \ge 1$, Pass~A did not break at scale $s_{r-1} = \kappa_s s_r \le \frac{4}{3} s_r$, so its scale-$s_{r-1}$ empirical estimators satisfy $(1 - \frac{3}{5} s_{r-1})\hG_A(p_{m_0}; p_{m_0}) < \widehat{U}_A(p_{m_0}; \pi)$ for every $\pi \in \Pi$. Converting to population via Lemma~\ref{lem:main_conc}(1), where the $s_{r-1}\tZ(p_{m_0})$ deviation terms sum to at most $(\frac{3}{200} + \frac{1}{125}) s_{r-1}\tZ(p_{m_0}) \le \frac{4}{3}\cdot\frac{23}{1000} s_r\tZ(p_{m_0}) < \frac{31}{1000} s_r\tZ(p_{m_0})$, and using $\frac{3}{5} s_{r-1} \le \frac{4}{5} s_r$ gives \eqref{eq:stage0_pop_bound}. Evaluating \eqref{eq:stage0_pop_bound} at $\pi = \pi^*$ inside Lemma~\ref{lem:benchmark}, using $G(p_{m_0}; p_{m_0}) \le \tZ(p_{m_0})$, substituting $L(\pi^*) = \tZ(p_{m_0}) - \Reg(p_{m_0})$ to cancel $\pm 3 K\gamma\Reg(p_{m_0})$ identically, and using $s_r \ge K\gamma$ and $\tZ(p_{m_0}) \ge 1/T$ from Lemma~\ref{lem:main_conc}(2) yields $\Reg(p_{m_0}) \le (\frac{4}{5} + \frac{31}{1000} + 3 + \frac{1}{1000}) s_r\tZ(p_{m_0}) < \frac{39}{10}\,s_r\tZ(p_{m_0})$.

\emph{Part 2.} If Line~\ref{line:passA_hyp_if} holds, then $\hfhyp(p_{m_0}) \ge \frac{11}{2} s_r$, so Lemma~\ref{lem:main_conc}(1) gives $\fhyp(p_{m_0}) \ge \frac{20}{21}(\frac{11}{2} - \frac{1}{1000}) s_r > (\frac{39}{10} + \frac{25}{23} + \frac{1}{10}) s_r$. Substituting into \eqref{eq:qhyp_bound} together with Part~1 and $K\gamma \le s_r$ gives $L(\qhyp(p_{m_0})) \le L(\pi^*) - \frac{1}{10}\,s_r\tZ(p_{m_0})$.

\emph{Part 3.} If Line~\ref{line:passA_hyp_if} does not hold, Lemma~\ref{lem:main_conc}(1) gives $\fhyp(p_{m_0}) \le \frac{20}{19}(\frac{11}{2} + \frac{1}{1000}) s_r < \frac{29}{5} s_r$. Using $G(p_{m_0}; p_{m_0}) \le \tZ(p_{m_0})$ from Lemma~\ref{lem:bregman}(1) in \eqref{eq:stage0_pop_bound} gives the hypothesis of Lemma~\ref{lem:subopt_gap} at $p = p_{m_0}$ with $\lambda = \lambda_A + \frac{3}{50} = \frac{14}{25} \le \frac{3}{5}$ and $\delta = \frac{831}{1000} s_r$. Applying Lemma~\ref{lem:subopt_gap} together with $e^{-\beta} = \frac{\gamma^2}{100 e^6 T^2} < \frac{1}{1000} s_r\tZ(p_{m_0})$, using $\tZ(p_{m_0}) \ge 1/T$ from Lemma~\ref{lem:main_conc}(2) and $s_r \ge K\gamma$, yields
\begin{align*}
\Phi(p_{m_0}) - \Phi^*
&\;\le\; \left(\frac{831}{1000}\,s_r + \frac{28}{25}\,\fhyp(p_{m_0})\right)\tZ(p_{m_0}) + e^{-\beta} \\
&\;<\; \left(\frac{831}{1000} + \frac{28}{25}\cdot\frac{29}{5} + \frac{1}{1000}\right) s_r\tZ(p_{m_0})
\;<\; 8\,s_r\tZ(p_{m_0}).
\end{align*}
\end{proof}

The next lemma is invoked in Lemma~\ref{lem:main_layers_descent} of Appendix~\ref{sec:proof_fixed_gamma} to control increasing-action Bregman divergence and bound positive increases in $G(p_m; p_m)$ by a multiple of $\Delta\Phi_m$ with no $K$-factor.

\begin{lemma}[Increasing-Action Bregman Divergence and Gradient-Jump Bound]
\label{lem:surplus}
For all $z, y \in [0, 1]$ with $0 < y - z \le \eta = \frac{\gamma}{50\beta}$, define $S(y, z) \coloneqq \frac{1}{10}(y - z)\,v(z) - D_F(y \| z)$. Then:
\begin{enumerate}[leftmargin=*,nosep]
  \item $S(y, z) \ge -(y - z)\,e^{-\beta}$ for all $z, y \in [0, 1]$ with $0 < y - z \le \eta$.
  \item For any update $p_{m+1} = (1 - \eta) p_m + \eta e_{\pi_m}$ with $\inner{\nabla\Phi(p_m)}{p_m - e_{\pi_m}} \ge 0$,
  \begin{align*}
  &\big[G(p_{m+1}; p_{m+1}) - G(p_m; p_m)\big]_+ \\
  &\quad\le\;
  48\beta\,\E_{x \sim \cDx}\!\left[\sum_{a :\, q_{p_{m+1}}(a \mid x) > q_{p_m}(a \mid x)} \lbar(x, a)\,S\big(q_{p_{m+1}}(a \mid x),\, q_{p_m}(a \mid x)\big)\right]
  \;+\; \eta\,e^{-\beta/2}.
  \end{align*}
\end{enumerate}
\end{lemma}

\begin{proof}
Write $u \coloneqq y - z \in (0, \min(1 - z, \frac{\gamma}{50\beta})]$, so that $\frac{S(y, z)}{u} = \frac{1}{10} v(z) - \frac{D_F(y \| z)}{u}$, and use $\beta > 22$ and $e^{-\beta} = \frac{\gamma^2}{100 e^6 T^2}$ throughout. We simultaneously verify $S(y, z) \ge -(y - z) e^{-\beta}$ and the scalar inequality $y(\phi(y) - \phi(z)) \le 48\beta\,S(y, z) + u\,e^{-\beta/2}$ across all $z \in [0, 1]$.

\emph{Region A: $z < 3\gamma$.}
\begin{itemize}[leftmargin=*,nosep]
  \item On $z < \frac{1}{2}\gamma$: $y < \frac{51}{100}\gamma$ and $\beta(\frac{y}{\gamma} - \frac{3}{2}) \le -\beta + \frac{1}{50}$, so $\frac{D_F(y \| z)}{u} \le \phi(y) \le \frac{51}{351} e^{1/50} e^{-\beta} < \frac{1}{6} e^{-\beta} < e^{-\beta}$, giving $\frac{S(y, z)}{u} \ge -e^{-\beta}$. For every $w \in [z, y]$, $y\phi'(w) \le (\frac{51}{100}\beta + 3)\phi(y) < \frac{7}{10}\beta\phi(y)$; hence $y\frac{\phi(y) - \phi(z)}{u} - 48\beta\frac{S(y, z)}{u} < 49\beta e^{-\beta} < e^{-\beta/2}$.
  \item On $z \in [\frac{1}{2}\gamma, \frac{3}{2}\gamma]$: $\frac{d}{dw}\ln\phi(w) \le \frac{\beta + 12/7}{\gamma} < \frac{11\beta}{10\gamma} \eqqcolon \kappa$, so $\kappa u \le \frac{11}{500}$ and $\frac{D_F(y \| z)}{u} \le (\frac{e^{\kappa u} - 1}{\kappa u} - 1)\phi(z) < \frac{1}{80}\phi(z)$, whereas $\frac{1}{10} v(z) \ge \frac{1}{15}\phi(z)$. Thus $\frac{S(y, z)}{u} \ge (\frac{1}{15} - \frac{1}{80})\phi(z) > \frac{1}{20}\phi(z) \ge 0$, while $y\frac{\phi(y) - \phi(z)}{u} \le y\kappa e^{\kappa u}\phi(z) < \frac{17}{10}\beta\phi(z) < 34\beta\frac{S(y, z)}{u} < 48\beta\frac{S(y, z)}{u}$.
  \item On $z \in (\frac{3}{2}\gamma, \frac{8}{5}\gamma]$: $1 - \sigma(w) \le \frac{1}{2}$ gives $\frac{d}{dw}\ln\phi(w) < \frac{11\beta}{20\gamma}$, yielding $\frac{D_F(y \| z)}{u} < \frac{1}{150}\phi(z)$ and $\frac{1}{10} v(z) \ge \frac{1}{16}\phi(z)$. Thus $\frac{S(y, z)}{u} \ge (\frac{1}{16} - \frac{1}{150})\phi(z) > \frac{1}{20}\phi(z) \ge 0$, while $y\frac{\phi(y) - \phi(z)}{u} < \frac{9}{10}\beta\phi(z) < 18\beta\frac{S(y, z)}{u} < 48\beta\frac{S(y, z)}{u}$.
  \item On $z \in (\frac{8}{5}\gamma, 3\gamma)$: $1 - \sigma(w) \le e^{-\beta/10} < \frac{1}{9}$ gives $\frac{d}{dw}\ln\phi(w) < \frac{3\beta}{20\gamma}$, yielding $\frac{D_F(y \| z)}{u} < \frac{1}{500}\phi(z)$ and $\frac{1}{10} v(z) > \frac{1}{30}\phi(z)$. Thus $\frac{S(y, z)}{u} \ge (\frac{1}{30} - \frac{1}{500})\phi(z) > \frac{3}{100}\phi(z) \ge 0$, while $y\frac{\phi(y) - \phi(z)}{u} < \frac{1}{2}\beta\phi(z) < 17\beta\frac{S(y, z)}{u} < 48\beta\frac{S(y, z)}{u}$.
\end{itemize}

\emph{Region B: $z \ge 3\gamma$.} Here $\sigma(z) \ge 1 - e^{-3\beta/2}$ and $u \le \frac{\gamma}{50\beta} \le \frac{z}{150\beta} < \frac{z}{3300}$. On every $w \in [z, y]$, we have $w \ge 3\gamma$ and $\phi'(w) \le \frac{3\gamma}{(w + 3\gamma)^2} + \frac{\beta}{\gamma} e^{-\beta(w/\gamma - 3/2)}$. Since $\frac{u}{2}\cdot\frac{\beta}{\gamma} e^{-3\beta/2} \le \frac{1}{100} e^{-3\beta/2} < e^{-\beta}$ and $e^{-\beta} = \frac{\gamma^2}{100 e^6 T^2} < \frac{1}{10^6} v(z)$ because $v(z) \ge \frac{\gamma\sigma(3\gamma)}{1 + 3\gamma}$, this gives $\frac{D_F(y \| z)}{u} \le \frac{3\gamma u}{2(z + 3\gamma)^2} + e^{-\beta} < \frac{1}{1000} v(z)$ and hence $\frac{S(y, z)}{u} > (\frac{1}{10} - \frac{1}{1000}) v(z) > \frac{9}{100} v(z) \ge 0$. Moreover, $y \le \frac{3301}{3300} z \le \frac{3301}{3300} w$ on $w \in [z, y]$ and $t \mapsto t e^{-\beta(t - 3/2)}$ decreases on $t \ge 3$ for $\beta > 22$, so $y\cdot\frac{\beta}{\gamma} e^{-\beta(w/\gamma - 3/2)} \le \frac{3301}{3300}\cdot 3\beta e^{-3\beta/2} < e^{-\beta}$. Integrating over $[z, y]$ gives $y\frac{\phi(y) - \phi(z)}{u} \le \frac{3301}{3300}\cdot\frac{3\gamma}{z + 3\gamma} + e^{-\beta} \le \frac{31}{10} v(z) < 35\frac{S(y, z)}{u} < 48\beta\frac{S(y, z)}{u}$.

This proves Part~1 and the scalar bound $y(\phi(y) - \phi(z)) \le 48\beta\,S(y, z) + (y - z)\,e^{-\beta/2}$. For Part~2, set $z \coloneqq q_{p_m}(a \mid x)$ and $y \coloneqq q_{p_{m+1}}(a \mid x)$, and decompose $G(p_{m+1}; p_{m+1}) - G(p_m; p_m)$ pointwise via $y\phi(y) - z\phi(z) = (y - z)\phi(z) + y(\phi(y) - \phi(z))$. Summing $(y - z)\phi(z)$ over all $a \in [K]$ weighted by $\lbar(x, a)$ and taking $\E_x[\cdot]$ equals $-\eta\inner{\nabla\Phi(p_m)}{p_m - e_{\pi_m}} \le 0$. On $\{a : y \le z\}$, $y(\phi(y) - \phi(z)) \le 0$ since $\phi$ is increasing. On $\{a : y > z\}$, which contains at most the single action $a = \pi_m(x)$ with $q_{p_{m+1}}(\pi_m(x) \mid x) - q_{p_m}(\pi_m(x) \mid x) \le \eta$, applying the scalar bound yields an upper bound on $G(p_{m+1}; p_{m+1}) - G(p_m; p_m)$; because the right-hand side is nonnegative by Part~1, since $48\beta S(y, z) + (y - z) e^{-\beta/2} \ge (y - z) e^{-\beta/2}(1 - 48\beta e^{-\beta/2}) > 0$ for $\beta > 22$, taking $[\cdot]_+$ on the left-hand side proves Part~2.
\end{proof}

Finally, we verify the incremental playing rule $q_{\mathrm{inc}, j}$, the recursive variance-dominance bound for $\overline{Q}(p_m; \pi)$, and the pointwise stall inequality used in Steps~1--3 of Appendix~\ref{sec:proof_fixed_gamma}.

\begin{lemma}[Incremental Playing Rule, Variance Dominance, and Stall Inequality]
\label{lem:inc_stall}
Consider any restart block of Algorithm~\ref{alg:main_fixed_gamma} starting at $p_{m_0}$, with updates $p_{j+1} = (1 - \eta) p_j + \eta e_{\pi_j}$ for $j \ge m_0$ and $\alpha = 6\beta\eta$. For every $(x, a) \in \cX \times [K]$ and every $\pi \in \Pi$:
\begin{enumerate}[leftmargin=*,nosep]
  \item \emph{Incremental playing rule and weights:} At every single update $j \ge m_0$, $q_{\mathrm{inc}, j}(\cdot \mid x) \in \Delta_K$ in \eqref{eq:qinc_warmup} is a valid playing rule with $q_{\mathrm{inc}, j}(a \mid x) = 0$ only when $q_{p_j}(a \mid x) = q_{p_{j+1}}(a \mid x) = 0$, and the incremental weights in \eqref{eq:inc_est_update} satisfy
  \begin{align*}
  0 &\;\le\; \frac{\phi\big(q_{p_{j+1}}(a \mid x)\big) - (1 - \alpha)\,\phi\big(q_{p_j}(a \mid x)\big)}{q_{\mathrm{inc}, j}(a \mid x)} \;\le\; \frac{2\alpha}{\max\big(q_{p_{j+1}}(a \mid x),\, \gamma\big)}, \\
  0 &\;\le\; \frac{q_{p_{j+1}}(a \mid x)\,\phi\big(q_{p_{j+1}}(a \mid x)\big) - (1 - \alpha)\,q_{p_j}(a \mid x)\,\phi\big(q_{p_j}(a \mid x)\big)}{q_{\mathrm{inc}, j}(a \mid x)} \;\le\; 2\alpha.
  \end{align*}
  \item \emph{Recursive variance dominance:} At every checkpoint $m \ge m_0$ with cumulative step size $\eta_{\mathrm{cum}} = (m - m_0)\eta < 2\eta_{\max}$, we have $(1 - 2\eta_{\max})\,Q(p_m; \pi) \le \overline{Q}(p_m; \pi)$.
  \item \emph{Stall pointwise inequality:} At every checkpoint $m \ge m_0$ with $\eta_{\mathrm{cum}} = (m - m_0)\eta < 2\eta_{\max}$, with $\lambda_A = \frac{1}{2}$ and $\lambda_B = \frac{1}{4}$,
  \begin{align*}
  &\left[\phi\big(q_{p_m}(a \mid x)\big) + \left(\lambda_B + \frac{3}{50}\right)\bar{v}_m(x, a)\right] \\
  &\qquad+\; \frac{1}{2}\!\left[\phi\big(q_{p_{m_0}}(a \mid x)\big) + \left(\lambda_A + \frac{3}{50}\right) v\big(q_{p_{m_0}}(a \mid x)\big)\right] \\
  &\quad\le\;
  \frac{3}{2}\!\left[\phi\big(q_{p_m}(a \mid x)\big) + \left(\lambda_A - \frac{3}{50}\right) v\big(q_{p_m}(a \mid x)\big)\right].
  \end{align*}
\end{enumerate}
\end{lemma}

\begin{proof}
\emph{Part 1.} Fix a scalar $u \in (0, 1]$ and write $t \coloneqq u / \gamma$. Then $u\frac{\phi'(u)}{\phi(u)} = \beta t(1 - \sigma(u)) + \frac{3}{t + 3}$. On $t \le \frac{16}{10}$ this is at most $\frac{16}{10}\beta + 1 < \frac{17}{10}\beta$ since $\beta > 22$; on $t > \frac{16}{10}$, $t(1 - \sigma(u)) \le t e^{-\beta(t - 3/2)} \le \frac{16}{10} e^{-\beta/10} < \frac{1}{5}$, giving less than $\frac{1}{5}\beta + 1 < \frac{17}{10}\beta$. Abbreviate $z \coloneqq q_{p_j}(a \mid x)$ and $y \coloneqq q_{p_{j+1}}(a \mid x) \ge (1 - \eta) z$. When $z = 0$ we trivially have $\phi(y) \ge 0 = (1 - 2\beta\eta)\phi(0)$; when $z > 0$, integrating over $[(1 - \eta) z, z]$ and using $\eta < \frac{1}{110000}$ gives $\ln(\phi(z)/\phi((1 - \eta) z)) \le \frac{17}{10}\beta\frac{\eta}{1 - \eta} < 2\beta\eta$, so $\phi(y) \ge e^{-2\beta\eta}\phi(z) \ge (1 - 2\beta\eta)\phi(z) \ge (1 - \frac{\alpha}{2})\phi(z)$. Because $\max(y, \gamma) \ge (1 - \eta)\max(z, \gamma)$ and $\eta < \frac{1}{22}\beta\eta$, we also have $\zeta(y) \ge (1 - \frac{21}{10}\beta\eta)\zeta(z)$ and $y\phi(y) \ge (1 - \frac{21}{10}\beta\eta) z\phi(z) \ge (1 - \frac{\alpha}{2}) z\phi(z)$.

Next bound $D(q_{p_{j+1}}(\cdot \mid x)) / D(q_{p_j}(\cdot \mid x))$. Because $\zeta$ is continuous and nondecreasing on $[0, 1]$, non-increasing actions cannot increase $D$; only the single action $a' = \pi_j(x)$ increases in probability, by at most $\eta$. Writing $t = u/\gamma$, on $(0, \gamma)$ we have $\zeta'(u) \le \gamma\phi'(u) \le \beta e^{-\beta/2} + 1$; on $(\gamma, 1]$ we have $\zeta'(u) = \phi(u) + \beta\frac{t^2}{t + 3}\sigma(u)(1 - \sigma(u)) + \frac{3 t}{(t + 3)^2}\sigma(u) \le \frac{5}{4} + \frac{1}{5}\beta < \frac{3}{10}\beta$, using $\frac{t^2}{t + 3}\sigma(u)(1 - \sigma(u)) \le \frac{1}{4}\cdot\frac{256/100}{46/10} < \frac{1}{5}$ on $t \le \frac{16}{10}$ and $\le t e^{-\beta(t - 3/2)} \le \frac{16}{10} e^{-\beta/10} < \frac{1}{5}$ on $t > \frac{16}{10}$, together with $\beta > 22$. Integrating the piecewise continuous derivative $\zeta'$ over $[q_{p_j}(\pi_j(x) \mid x), q_{p_{j+1}}(\pi_j(x) \mid x)]$ across any kink at $\gamma$ and using $D(q_{p_j}(\cdot \mid x)) \ge \frac{47}{50}$ from Lemma~\ref{lem:denom} gives
\[
\frac{D\big(q_{p_{j+1}}(\cdot \mid x)\big)}{D\big(q_{p_j}(\cdot \mid x)\big)}
\;\le\; 1 + \frac{50}{47}\cdot\frac{3}{10}\,\beta\eta
\;<\; 1 + \frac{1}{3}\,\beta\eta.
\]
Hence $(1 - \frac{\alpha}{2})\frac{D(q_{p_{j+1}}(\cdot \mid x))}{D(q_{p_j}(\cdot \mid x))} < (1 - 3\beta\eta)(1 + \frac{1}{3}\beta\eta) < 1 - \frac{21}{10}\beta\eta$, so $\pplay(p_{j+1})(a \mid x) \ge (1 - \frac{\alpha}{2})\pplay(p_j)(a \mid x)$, strictly whenever $z > 0$ or $y > 0$. Thus $q_{\mathrm{inc}, j}(\cdot \mid x) \in \Delta_K$ is a valid playing rule vanishing only when $z = y = 0$, where all three weights in \eqref{eq:inc_est_update} are $0$ by convention and all three numerators also vanish. Assume henceforth that $(z, y) \neq (0, 0)$. Since $D < 1$, we have two lower bounds on $\alpha\,q_{\mathrm{inc}, j}(a \mid x)$: first $\alpha\,q_{\mathrm{inc}, j}(a \mid x) > \frac{\alpha}{2}\pplay(p_j)(a \mid x) \ge \frac{\alpha}{2}\zeta(z)$, and second, using $(1 - \alpha)\frac{D(q_{p_{j+1}}(\cdot \mid x))}{D(q_{p_j}(\cdot \mid x))} < (1 - 6\beta\eta)(1 + \frac{1}{3}\beta\eta) < 1 - \frac{17}{3}\beta\eta$ and $D(q_{p_{j+1}}(\cdot \mid x)) < 1$,
\[
\alpha\,q_{\mathrm{inc}, j}(a \mid x)
\;>\;
\zeta(y) - \left(1 - \frac{17}{3}\beta\eta\right)\zeta(z).
\]
Both displayed numerators in Part~1 are nonnegative because $\frac{\alpha}{2} < \alpha$, and the third weight in \eqref{eq:inc_est_update} multiplies the first by $\frac{\gamma}{\max(y, \gamma)} \in (0, 1]$.
\begin{itemize}[leftmargin=*,nosep]
  \item For the first weight: if $y \le z$, then $\phi(y) - (1 - \alpha)\phi(z) \le \alpha\phi(z)$ and $q_{\mathrm{inc}, j}(a \mid x) > \frac{1}{2}\zeta(z) = \frac{1}{2}\max(z, \gamma)\phi(z) \ge \frac{1}{2}\max(y, \gamma)\phi(z)$ give ratio at most $\frac{2\alpha}{\max(y, \gamma)}$. If $y > z$, then $\max(y, \gamma) \ge \max(z, \gamma)$ yields $\alpha\,q_{\mathrm{inc}, j}(a \mid x) > \max(z, \gamma)[(\phi(y) - \phi(z)) + \frac{17}{3}\beta\eta\phi(z)]$, while $\phi(y) - (1 - \alpha)\phi(z) \le \frac{18}{17}[(\phi(y) - \phi(z)) + \frac{17}{3}\beta\eta\phi(z)]$. Because $y - z \le \eta = \frac{\gamma}{50\beta} < \frac{\gamma}{1100}$, we have $\max(y, \gamma) \le (1 + \frac{1}{1100})\max(z, \gamma)$, so the ratio is at most $\frac{18}{17}\cdot\frac{1101}{1100}\frac{\alpha}{\max(y, \gamma)} < \frac{2\alpha}{\max(y, \gamma)}$.
  \item For the second weight: if $y \le z$, then $y\phi(y) - (1 - \alpha) z\phi(z) \le \alpha\zeta(z)$ and $q_{\mathrm{inc}, j}(a \mid x) > \frac{1}{2}\zeta(z)$ give ratio at most $2\alpha$. If $y > z$ and $z \ge \gamma$, then $y\phi(y) - (1 - \alpha) z\phi(z) \le \frac{18}{17}[\zeta(y) - (1 - \frac{17}{3}\beta\eta)\zeta(z)]$, giving ratio at most $\frac{18}{17}\alpha < 2\alpha$. If $z < \gamma$ and $y > z$, set $y_0 \coloneqq \min(y, \gamma)$; on $u \in [z, y_0]$ we have $1 - \sigma(u) > \frac{99}{100}$ and $\phi'(u) \ge \frac{99\beta}{100\gamma}\phi(z)$, so $(y_0 - z)\phi(z) \le \frac{100}{99\beta}\gamma(\phi(y_0) - \phi(z)) \le \frac{100}{99\beta}(\zeta(y) - \zeta(z))$. Writing $y\phi(y) - (1 - \alpha)z\phi(z) = (y\phi(y) - y_0\phi(z)) + (y_0 - z)\phi(z) + 6\beta\eta z\phi(z)$ and noting $y\phi(y) - y_0\phi(z) \le \zeta(y) - \zeta(z)$ in both cases $y \le \gamma$ and $y > \gamma$ yields $y\phi(y) - (1 - \alpha)z\phi(z) \le (\frac{18}{17} + \frac{100}{99\beta})[\zeta(y) - (1 - \frac{17}{3}\beta\eta)\zeta(z)]$, hence ratio at most $(\frac{18}{17} + \frac{100}{99 \cdot 22})\alpha < 2\alpha$.
\end{itemize}

\emph{Part 2.} Let $\omega(u) \coloneqq \frac{\gamma}{\max(u, \gamma)}$. Repeatedly applying $q_{p_{i+1}}(a \mid x) \ge (1 - \eta) q_{p_i}(a \mid x)$ gives $q_{p_m}(a \mid x) \ge (1 - \eta_{\mathrm{cum}}) q_{p_{m_0}}(a \mid x)$. Since $\omega$ is nonincreasing and $q_{p_{j+1}}(a \mid x) \ge (1 - \eta) q_{p_j}(a \mid x)$ implies $\max(q_{p_{j+1}}(a \mid x), \gamma) \ge (1 - \eta)\max(q_{p_j}(a \mid x), \gamma)$, we have $\omega(q_{p_j}(a \mid x)) \ge (1 - \eta)\,\omega(q_{p_{j+1}}(a \mid x))$. Starting from $\bar{v}_{m_0}(x, a) = \varsigma_{m_0}\,v(q_{p_{m_0}}(a \mid x))$ and inducting over $j = m_0, \dots, m - 1$ with $\varsigma_j \coloneqq 1 - (j - m_0)\eta \ge 1 - \eta_{\mathrm{cum}} > 0$, using $\varsigma_j(1 - \eta) \ge \varsigma_{j+1}$ and $\phi(q_{p_{j+1}}(a \mid x)) \ge (1 - \alpha)\phi(q_{p_j}(a \mid x))$, gives
\begin{align*}
\bar{v}_{j+1}(x, a)
&\;\ge\; \omega\big(q_{p_{j+1}}(a \mid x)\big)\Big[\phi\big(q_{p_{j+1}}(a \mid x)\big) - (1 - \varsigma_{j+1})(1 - \alpha)\phi\big(q_{p_j}(a \mid x)\big)\Big] \\
&\;\ge\; \varsigma_{j+1}\,v\big(q_{p_{j+1}}(a \mid x)\big).
\end{align*}
Since $\eta_{\mathrm{cum}} < 2\eta_{\max}$, multiplying by $\lbar(x, \pi(x))$ and taking $\E_x[\cdot]$ yields $(1 - 2\eta_{\max}) Q(p_m; \pi) \le \overline{Q}(p_m; \pi)$.

For Part~3 we also record the pointwise upper bound on $\bar{v}_m(x, a)$. Unrolling \eqref{eq:dom_weights} yields
\begin{align*}
\bar{v}_m(x, a)
&\;=\; (1 - \alpha)^{m - m_0}\,v\big(q_{p_{m_0}}(a \mid x)\big) \\
&\qquad+\; \sum_{j=m_0}^{m-1} (1 - \alpha)^{m - j - 1}\,\omega\big(q_{p_{j+1}}(a \mid x)\big)\Big(\phi\big(q_{p_{j+1}}(a \mid x)\big) - (1 - \alpha)\,\phi\big(q_{p_j}(a \mid x)\big)\Big).
\end{align*}
Pulling $\omega(q_{p_{j+1}}(a \mid x)) \le \omega((1 - \eta_{\mathrm{cum}}) q_{p_{m_0}}(a \mid x))$ out of the sum and telescoping gives
\begin{equation}
\label{eq:vbar_ub}
\begin{aligned}
\bar{v}_m(x, a)
&\;\le\; (1 - \alpha)^{m - m_0}\,v\big(q_{p_{m_0}}(a \mid x)\big) \\
&\qquad+\; \omega\big((1 - \eta_{\mathrm{cum}}) q_{p_{m_0}}(a \mid x)\big)\Big(\phi\big(q_{p_m}(a \mid x)\big) - (1 - \alpha)^{m - m_0}\phi\big(q_{p_{m_0}}(a \mid x)\big)\Big).
\end{aligned}
\end{equation}

\emph{Part 3.} Denote the left-hand side minus the right-hand side by $E_{\mathrm{stall}}$, set $z \coloneqq q_{p_{m_0}}(a \mid x)$, $y \coloneqq q_{p_m}(a \mid x) \ge (1 - \eta_{\mathrm{cum}}) z$, and $\Gamma \coloneqq (1 - \alpha)^{m - m_0}$, and substitute \eqref{eq:vbar_ub}. Writing $\phi(y) - \Gamma\phi(z) = (\phi(y) - \phi(z)) + (1 - \Gamma)\phi(z)$, notice that
\begin{align*}
\Gamma v(z) + \omega\big((1 - \eta_{\mathrm{cum}}) z\big)\big(\phi(y) - \Gamma\phi(z)\big)
&\;\le\; v(z) + \omega\big((1 - \eta_{\mathrm{cum}}) z\big)\big(\phi(y) - \phi(z)\big) \\
&\qquad+\; 2\eta_{\mathrm{cum}}(1 - \Gamma)\,v(z),
\end{align*}
since $\omega((1 - \eta_{\mathrm{cum}}) z) - \omega(z) \le \frac{\eta_{\mathrm{cum}}}{1 - \eta_{\mathrm{cum}}} \omega(z) \le 2\eta_{\mathrm{cum}} \omega(z)$. Comparing the static $v(z)$ weights gives
\[
\left(\lambda_B + \frac{3}{50}\right) + \frac{1}{2}\!\left(\lambda_A + \frac{3}{50}\right) - \frac{3}{2}\!\left(\lambda_A - \frac{3}{50}\right)
\;=\;
-\frac{7}{100},
\]
while the positive contribution from the $(1 - \Gamma)$ term above obeys $1 - \Gamma = 1 - (1 - 6\beta\eta)^{m - m_0} \le 6\beta\eta_{\mathrm{cum}}$ and is therefore at most $12(\lambda_B + \frac{3}{50})\beta\eta_{\mathrm{cum}}^2 v(z) < \frac{1}{5000} v(z)$, using $\eta_{\mathrm{cum}} < 2\eta_{\max} = \frac{1}{150\beta}$ and $\beta > 22$. Note that $v$ is strictly increasing on $[0, \frac{3}{2}\gamma]$: on $[0, \gamma]$ this is immediate, and on $[\gamma, \frac{3}{2}\gamma]$ we have $\frac{d}{du}\ln v(u) = \frac{\beta}{\gamma}(1 - \sigma(u)) - \frac{1}{u + 3\gamma} \ge (\frac{\beta}{2} - \frac{1}{4})\frac{1}{\gamma} > 0$.
\begin{itemize}[leftmargin=*,nosep]
  \item \emph{Case 1a, $y \ge z$ and $z \le \frac{7}{5}\gamma$:} If $y \le \frac{3}{2}\gamma$, then $v(z) - v(y) \le 0$. If $y > \frac{3}{2}\gamma$, then $\phi(z) \le \phi(\frac{7}{5}\gamma) = \frac{7}{22(1 + e^{\beta/10})} < \frac{1}{31}$ and $\phi(y) \ge \frac{1}{6}$, so $\phi(y) - \phi(z) > \frac{1}{8}$. By monotonicity on $[0, \frac{3}{2}\gamma]$, $v(z) - v(y) \le v(\frac{7}{5}\gamma) = \frac{5}{7}\phi(\frac{7}{5}\gamma) < \frac{5}{217} < \frac{1}{40} < \frac{1}{5}(\phi(y) - \phi(z))$. Using $\omega \le 1$, the net coefficient of $\phi(y) - \phi(z) \ge 0$ in $E_{\mathrm{stall}}$ is at most
  \[
  -\frac{1}{2} + \frac{31}{100} + \frac{3}{2}\cdot\frac{22}{50}\cdot\frac{1}{5}
  \;<\; -\frac{1}{20} \;<\; 0,
  \]
  while the $v(z)$ coefficient is at most $-\frac{7}{100} + \frac{1}{5000} < 0$. Hence $E_{\mathrm{stall}} \le 0$.

  \item \emph{Case 1b, $y \ge z$ and $z > \frac{7}{5}\gamma$:} On $u \ge \gamma$, $\phi(u) + 3 v(u) = \sigma(u)$ is strictly increasing, so $v(z) - v(y) \le \frac{1}{3}(\phi(y) - \phi(z))$. Moreover, $z > \frac{7}{5}\gamma$ gives $\omega((1 - \eta_{\mathrm{cum}}) z) \le \frac{5}{7}(1 - \eta_{\mathrm{cum}})^{-1} < \frac{18}{25}$. Thus the net coefficient of $\phi(y) - \phi(z) \ge 0$ is at most
  \[
  -\frac{1}{2} + \frac{31}{100}\cdot\frac{18}{25} + \frac{3}{2}\cdot\frac{22}{50}\cdot\frac{1}{3}
  \;<\; -\frac{1}{20} \;<\; 0,
  \]
  while the $v(z)$ coefficient is negative. Hence $E_{\mathrm{stall}} \le 0$.

  \item \emph{Case 2, $(1 - \eta_{\mathrm{cum}}) z \le y < z$:} Dropping the nonpositive $(\phi(y) - \phi(z))$ term inside \eqref{eq:vbar_ub} leaves $\frac{1}{2}(\phi(z) - \phi(y)) + \frac{3}{2}(\lambda_A - \frac{3}{50})(v(z) - v(y)) + (-\frac{7}{100} + \frac{1}{5000}) v(z)$. On $z < 2\gamma$, integrating $\frac{\phi'(u)}{\phi(u)} < \frac{17\beta}{10 u}$ from Part~1 over $[y, z]$ and applying Bernoulli's inequality yields $\phi(y) \ge (1 - \eta_{\mathrm{cum}})^{17\beta/10}\phi(z) \ge (1 - \frac{17}{10}\beta\eta_{\mathrm{cum}})\phi(z)$, so $\phi(z) \le 2 v(z)$ gives $\phi(z) - \phi(y) \le \frac{17}{5}\beta\eta_{\mathrm{cum}} v(z)$. On $z \ge 2\gamma$, every $u \in [y, z]$ has $\phi'(u) \le \frac{3\gamma}{(u + 3\gamma)^2} + \frac{\beta}{\gamma} e^{-\beta(u/\gamma - 3/2)}$, and integrating over $[y, z]$ of length at most $\eta_{\mathrm{cum}} z$ gives $\phi(z) - \phi(y) \le 4\eta_{\mathrm{cum}} v(z) \ll \frac{17}{5}\beta\eta_{\mathrm{cum}} v(z)$. Moreover, $\phi(u) - v(u) = (1 - \omega(u))\phi(u)$ is a product of two nonnegative nondecreasing functions on $[0, 1]$, so $v(z) - v(y) \le \phi(z) - \phi(y)$ directly. Using $\beta\eta_{\mathrm{cum}} < \frac{1}{150}$, the total positive contribution is at most
  \[
  \left(\frac{1}{2} + \frac{3}{2}\cdot\frac{22}{50}\right)\frac{17}{5}\cdot\frac{1}{150}\,v(z) + \frac{1}{5000}\,v(z)
  \;<\; \frac{3}{100}\,v(z) \;<\; \frac{7}{100}\,v(z),
  \]
  giving $E_{\mathrm{stall}} \le 0$.
\end{itemize}
\end{proof}

\section{Proof of Corollary~\ref{cor:main_unconditional}}
\label{app:epoch_schedule}

\begin{proof}[Proof of Corollary~\ref{cor:main_unconditional}]
Consider any horizon $T \ge 3$. Since $e_0 = \lceil\log_{3/2}\log_2(\max(4, K))\rceil \ge 2$, the first epoch length $T_{e_0} = \lceil 2^{(3/2)^{e_0}}\rceil$ satisfies $\max(5, K) \le T_{e_0} \le \lceil(\max(4, K))^{3/2}\rceil$. If $T \le K$, then trivially $\E[\Reg_T] \le T \le K$; because $T \le K \le T_{e_0}$ and $M_{e_0} > K \ge T$, Algorithm~\ref{alg:schedule} stays inside Regime~1 of the first epoch $e_0$ and makes at most $\order(K(\ln K)^2)$ calls to $\Ocsc$ by Proposition~\ref{prop:warmup}. Assume henceforth that $T > K$. Since $T_e \ge T_{e_0} \ge K$, we have $\ln(K T_e) \le 2\ln T_e$ for every epoch $e \ge e_0$.

\paragraph{Step 1: Single-epoch regret bound.}
Fix any epoch $e \ge e_0$ reached by horizon $T$, of realized length $\tilde{T}_e \in \{1, \dots, T_e\}$ where $T_e = \lceil 2^{(3/2)^e}\rceil$, which is deterministic given $T$. Let $\hat{L}_e$ denote the cumulative realized loss of Algorithm~\ref{alg:schedule} in epoch $e$, $L^*_e \coloneqq \tilde{T}_e L(\pi^*)$, and $\Reg_e$ the total excess regret in epoch $e$, so $\E[\Reg_e] = \E[\hat{L}_e] - L^*_e$. Split $\Reg_e = \Reg_e^{(1)} + \Reg_e^{(2)}$ into Regime~1 and Regime~2, let $\hat{L}_e^{*,(1)}$ be the realized benchmark loss during Regime~1, and let $\Reg_{e, j}, \hat{L}^*_{e, j}$ be the excess regret and realized benchmark loss during Regime-2 phase $j \ge 0$ of epoch $e$. Phase $j$ begins on the event $\cA_{e, j}$ that cumulative mistakes in epoch $e$ reach $M_e + \sum_{i=0}^{j-1} 2^i M_e = 2^j M_e$ strictly before epoch $e$ ends.

\begin{enumerate}[leftmargin=*,nosep]
  \item \emph{Regime~1.} Applying Proposition~\ref{prop:warmup} directly yields $\E[\Reg_e^{(1)}] \le 2\,\E[\hat{L}_e^{*,(1)}] + C_e$, where
  \[
  C_e \;=\; \order\!\Big(K\big(d + \ln(K T_e)\big)\big(\ln(K T_e)\big)^2\Big).
  \]
  Because Regime~1 stops as soon as binary $\{0, 1\}$ mistakes reach the integer threshold $M_e$, we have $\Reg_e^{(1)} \le M_e - \hat{L}_e^{*,(1)}$ deterministically. For every $u \ge 0$, checking $2 u \le M_e$ and $2 u > M_e$ separately gives $\min\{2 u,\, M_e - u\} \le \min\{2 u,\, \sqrt{2 M_e u}\}$; setting $u = \E[\hat{L}_e^{*,(1)}] \le L^*_e$ yields
  \[
  \E\big[\Reg_e^{(1)}\big]
  \;\le\;
  \min\!\left\{2\,L^*_e,\; \sqrt{2\,M_e\,L^*_e}\right\} + C_e,
  \]
  which holds even when $\E[\Reg_e^{(1)}] < 0$.

  \item \emph{Regime~2.} For any phase $j \ge 0$ with $\P(\cA_{e, j}) > 0$, we must have $2^j M_e \le T_e$, so $\gamma_j = \sqrt{A_e / (2^j K M_e)} \ge \sqrt{A_e / (K T_e)}$ satisfies $\ln(2 K T_e / \gamma_j) \le 2\ln(K T_e)$ because $A_e \ge 4$. Let $\nu_{e, j}$ be the stopping time immediately preceding the first round of phase $j$ of epoch $e$ on $\cA_{e, j}$, with $\nu_{e, j} \coloneqq \infty$ on $\cA_{e, j}^c$, so $\cA_{e, j} \in \cF_{\nu_{e, j}}$. Conditionally on $\cF_{\nu_{e, j}}$ on $\cA_{e, j}$, both the initial mixture $p_{\mathrm{cur}}$ and the remaining epoch length $T_{e, j} \le \tilde{T}_e \le T_e$ are measurable, so by the strong Markov property of i.i.d.\ draws Theorem~\ref{thm:fixed_gamma} applies to the phase-ending stopping time $\tau \le T_{e, j} \le T_e$; taking $\E[\cdot \mid \cA_{e, j}]$ yields
  \[
  \E\big[\Reg_{e, j} \mid \cA_{e, j}\big] \;\le\; 4\,K\gamma_j\,\E\big[\hat{L}^*_{e, j} \mid \cA_{e, j}\big] + \frac{A_e}{\gamma_j}.
  \]
  Since phase $j$ stops once realized mistakes in phase $j$ reach $2^j M_e$, we also have $\Reg_{e, j} \le 2^j M_e - \hat{L}^*_{e, j}$ deterministically. Taking $\frac{1}{1 + 4 K\gamma_j}$ times Theorem~\ref{thm:fixed_gamma} plus $\frac{4 K\gamma_j}{1 + 4 K\gamma_j}$ times $\E[\Reg_{e, j} \mid \cA_{e, j}] \le 2^j M_e - \E[\hat{L}^*_{e, j} \mid \cA_{e, j}]$ cancels $\E[\hat{L}^*_{e, j} \mid \cA_{e, j}]$ identically regardless of the sign of $\E[\Reg_{e, j} \mid \cA_{e, j}]$ and yields
  \[
  \E\big[\Reg_{e, j} \mid \cA_{e, j}\big] \;\le\; 4\,K\gamma_j\cdot 2^j M_e + \frac{A_e}{\gamma_j} \;=\; 5\sqrt{2^j K A_e M_e}.
  \]
  Multiply by $\P(\cA_{e, j})$ and sum over all $j \ge 0$ with $\P(\cA_{e, j}) > 0$. On the event $\cA_{e, 0} \subseteq \{\hat{L}_e \ge M_e\}$, the largest active phase $j^* \ge 0$ satisfies $2^{j^*} M_e \le \hat{L}_e$, so $\sum_{j=0}^{j^*} \sqrt{2^j M_e} < \frac{\sqrt{2}}{\sqrt{2} - 1}\sqrt{\hat{L}_e}$ and $5\cdot\frac{\sqrt{2}}{\sqrt{2} - 1} < \frac{35}{2}$, while zero Regime-2 phases execute on $\cA_{e, 0}^c$. Hence
  \[
  \E\big[\Reg_e^{(2)}\big]
  \;=\;
  \sum_{j \ge 0 :\, \P(\cA_{e, j}) > 0} \P(\cA_{e, j})\,\E\big[\Reg_{e, j} \mid \cA_{e, j}\big]
  \;\le\;
  \frac{35}{2}\,\E\!\Big[\sqrt{K A_e \hat{L}_e}\,\I\{\hat{L}_e \ge M_e\}\Big].
  \]

  \item \emph{Combining Regime~1 and Regime~2.} We consider two cases for $L^*_e$:
  \begin{itemize}[leftmargin=*,nosep]
    \item \emph{Case A, $L^*_e \le M_e$:} Since $M_e \ge 2500 K A_e$, whenever $\hat{L}_e \ge M_e$ we have $\frac{35}{2}\sqrt{K A_e \hat{L}_e} \le \frac{7}{20}\,\hat{L}_e$. Adding the Regime~1 and Regime~2 bounds gives
    \[
    \E[\hat{L}_e] - L^*_e \;\le\; \min\big\{2 L^*_e,\; \sqrt{2 M_e L^*_e}\big\} + C_e + \frac{7}{20}\,\E[\hat{L}_e].
    \]
    Subtracting $\frac{7}{20}\,\E[\hat{L}_e]$ from both sides yields
    \[
    \frac{13}{20}\big(\E[\hat{L}_e] - L^*_e\big) \;\le\; \frac{7}{20} L^*_e + \min\!\big\{2 L^*_e,\, \sqrt{2 M_e L^*_e}\big\} + C_e.
    \]
    Using $\frac{7}{20} L^*_e \le \frac{7}{20}\sqrt{M_e L^*_e}$ and dividing by $\frac{13}{20}$ gives
    \[
    \E\big[\Reg_e\big] \;\le\; 3\sqrt{M_e L^*_e} + 2\,C_e.
    \]
    In particular, when $L^*_e = 0$, this yields $\E[\Reg_e] \le 2\,C_e$, with no additive dependence on $M_e$.
    \item \emph{Case B, $L^*_e > M_e$:} By Jensen's inequality, $\E[\hat{L}_e] \le L^*_e + (\E[\hat{L}_e] - L^*_e)_+$, subadditivity of $\sqrt{\cdot}$, and AM--GM,
    \[
    \frac{35}{2}\,\E\!\big[\sqrt{K A_e \hat{L}_e}\big] \;\le\; \frac{35}{2}\sqrt{K A_e\,\E[\hat{L}_e]} \;\le\; \frac{35}{2}\sqrt{K A_e L^*_e} + \frac{1}{2}\big(\E[\hat{L}_e] - L^*_e\big)_+ + 154 K A_e.
    \]
    If $\E[\hat{L}_e] - L^*_e \le 0$, the target bound holds trivially. Otherwise $(\E[\hat{L}_e] - L^*_e)_+ = \E[\Reg_e]$, and since $\frac{35}{2}\sqrt{K A_e L^*_e} \le \frac{7}{20}\sqrt{M_e L^*_e}$ and $154 K A_e < \frac{154}{2500} M_e < \frac{154}{2500}\sqrt{M_e L^*_e}$, rearranging gives
    \[
    \E\big[\Reg_e\big] \;\le\; 4\sqrt{M_e L^*_e} + 2\,C_e.
    \]
  \end{itemize}
  Combining both cases yields $\E[\Reg_e] \le 4\sqrt{M_e L^*_e} + 2\,C_e$ for every reached epoch $e \ge e_0$.
\end{enumerate}

\paragraph{Step 2: Geometric summation across base-$\frac{3}{2}$ doubly-exponential epochs.}
Let $e_{\max}$ be the final epoch reached by horizon $T$, so $T_{e_{\max} - 1} < T \le \sum_{e=e_0}^{e_{\max}} T_e$ when $e_{\max} > e_0$, and $\ln T_{e_{\max}} \le 2\ln(\max(4, T))$ in all cases. Because $\ln T_e = \Theta((\frac{3}{2})^e)$ grows geometrically and $\ln(K T_e) \le 2\ln T_e$ for every $e \ge e_0$:
\begin{itemize}[leftmargin=*,nosep]
  \item \emph{Expected regret:} Since $\sqrt{M_e} = \order((\ln T_e)^{3/2}\sqrt{K(d + \ln T_e)})$, Cauchy--Schwarz and $\sum_{e=e_0}^{e_{\max}} L^*_e = L^*$ give
  \[
  \sum_{e=e_0}^{e_{\max}} \sqrt{M_e L^*_e}
  \;\le\;
  \sqrt{\left(\sum_{e=e_0}^{e_{\max}} M_e\right) L^*}
  \;=\;
  \order\!\left((\ln(K T))^{3/2}\sqrt{K(d + \ln T)\, L^*}\right),
  \]
  while $\sum_{e=e_0}^{e_{\max}} C_e = \order(K(d + \ln(KT))(\ln(KT))^2)$.

  \item \emph{Expected $\Ocsc$ calls:} In epoch $e$, Regime~1 uses $\order(K(\ln T_e)^2)$ calls deterministically, which sums geometrically over $e_0 \le e \le e_{\max}$ to $\order(K(\ln(KT))^2)$. In Regime~2, Theorem~\ref{thm:fixed_gamma} shows that phase $j$ uses $\order((\ln T_e)^{4} + (\ln T_e)^2/\gamma_j)$ expected calls conditioned on $\cA_{e, j}$. On $\cA_{e, 0} \subseteq \{\hat{L}_e \ge M_e\}$, the active phases $j = 0, \dots, j^*$ satisfy $j^* + 1 \le 1 + \log_2(\hat{L}_e / M_e) \le 2\sqrt{\hat{L}_e / M_e}$ and $\sum_{j=0}^{j^*} \gamma_j^{-1} \le \frac{7}{2}\sqrt{K\hat{L}_e / A_e}$, while zero Regime-2 phases execute on $\cA_{e, 0}^c$. Summing over all $j \ge 0$ therefore bounds expected Regime-2 calls in epoch $e$ by
  \[
  \order\!\left(\left(\frac{(\ln T_e)^{5/2}}{\sqrt{K}} + \sqrt{K}\,(\ln T_e)^{1/2}\right)\frac{1}{\sqrt{d + \ln T_e}}\,\E\!\Big[\sqrt{\hat{L}_e}\,\I\{\hat{L}_e \ge M_e\}\Big]\right).
  \]
  We bound $\E[\sqrt{\hat{L}_e}\,\I\{\hat{L}_e \ge M_e\}]$ in both cases from Step~1:
  \begin{itemize}[leftmargin=*,nosep]
    \item If $L^*_e \le M_e$, Case~A: $\sqrt{\hat{L}_e}\,\I\{\hat{L}_e \ge M_e\} \le \hat{L}_e / \sqrt{M_e}$, so $\E[\sqrt{\hat{L}_e}\,\I\{\hat{L}_e \ge M_e\}] \le \E[\hat{L}_e] / \sqrt{M_e} = \order(\sqrt{L^*_e} + C_e / \sqrt{M_e})$. Since $\frac{C_e}{\sqrt{M_e}\sqrt{d + \ln T_e}} = \order(\sqrt{K}(\ln T_e)^{1/2})$, multiplying by the remaining factor $\frac{(\ln T_e)^{5/2}}{\sqrt{K}} + \sqrt{K}\,(\ln T_e)^{1/2}$ bounds the $C_e$ term's contribution by $\order((\ln T_e)^3 + K\ln T_e)$.
    \item If $L^*_e > M_e$, Case~B: $\E[\hat{L}_e] \le L^*_e + \order(\sqrt{M_e L^*_e} + C_e) = \order(L^*_e)$, so Jensen's inequality yields $\E[\sqrt{\hat{L}_e}\,\I\{\hat{L}_e \ge M_e\}] \le \sqrt{\E[\hat{L}_e]} = \order(\sqrt{L^*_e})$.
  \end{itemize}
  Combining both cases bounds expected Regime-2 calls in epoch $e$ by
  \[
  \order\!\left(\left(\frac{(\ln T_e)^{5/2}}{\sqrt{K}} + \sqrt{K}\,(\ln T_e)^{1/2}\right)\sqrt{\frac{L^*_e}{d + \ln T_e}} + K\ln T_e + (\ln T_e)^3\right).
  \]
  Combining Regime~1 with the additive Regime-2 terms gives a geometric sum over $e_0 \le e \le e_{\max}$ of order $\order(K(\ln(KT))^2 + (\ln(KT))^3)$. Because the environment is i.i.d., we have the exact identity $L^*_e = \frac{\tilde{T}_e}{T}\,L^*$. Substituting this into the $\sqrt{L^*_e}$ term yields $\sqrt{L^* / T}\sum_{e=e_0}^{e_{\max}} g_e$, where
  \[
  g_e \;\coloneqq\; \left(\frac{(\ln T_e)^{5/2}}{\sqrt{K}} + \sqrt{K}\,(\ln T_e)^{1/2}\right)\frac{\sqrt{\tilde{T}_e}}{\sqrt{d + \ln T_e}}.
  \]
  Because $u \mapsto \frac{u^\xi}{\sqrt{d + u}}$ is nondecreasing on $u > 0$ for $\xi \in \{\frac{1}{2}, \frac{5}{2}\}$ and every $d \ge 0$, every full epoch $e$ with $e_0 \le e \le e_{\max} - 2$ when $e_{\max} > e_0$ has $e \ge 2$, $\tilde{T}_e = T_e \ge 5$, and $g_{e+1} / g_e \ge \sqrt{T_{e+1} / T_e} \ge \sqrt{11 / 5} > \frac{4}{3}$, whence $\sum_{e=e_0}^{e_{\max} - 1} g_e \le 4\,g_{e_{\max} - 1}$; here $T_{e_{\max} - 1} < T$ ensures $\ln T_{e_{\max} - 1} \le \ln T$ and $\sqrt{T_{e_{\max} - 1}} < \sqrt{T}$. In all cases, the final epoch satisfies $\tilde{T}_{e_{\max}} \le T$ and $\ln T_{e_{\max}} \le 2\ln(\max(4, T))$. Thus $\sum_{e=e_0}^{e_{\max}} g_e = \order\big((\frac{(\ln(K T))^{5/2}}{\sqrt{K}} + \sqrt{K}(\ln(K T))^{1/2})\frac{\sqrt{T}}{\sqrt{d + \ln T}}\big)$, establishing the expected call bound.
\end{itemize}
\end{proof}

\end{document}